\documentclass[11pt]{article}
\usepackage[utf8]{inputenc}
\usepackage[T1]{fontenc}
\usepackage{geometry}
\usepackage{setspace}
\usepackage{amsmath, amssymb, amsfonts, bm, mathtools, mathrsfs}
\usepackage{amsthm}
\usepackage[dvipsnames]{xcolor}
\definecolor{darkblue}{rgb}{0,0,.5}
\usepackage{graphicx}
\usepackage[numbers]{natbib}
\usepackage{url}            
\usepackage{xurl}
\usepackage{booktabs}       
\usepackage{amsfonts}       
\usepackage{nicefrac}       
\usepackage{microtype}      

\allowdisplaybreaks

\usepackage{nicefrac}

\usepackage{dsfont}
\usepackage[colorlinks=true,allcolors=darkblue]{hyperref}
\usepackage[capitalize]{cleveref}

\makeatletter
\newcommand*{\rom}[1]{\expandafter\@slowromancap\romannumeral #1@}
\makeatother

\newcommand{\ind}{\mathds{1}}

\newcommand{\E}{\mathbb{E}}

\newcommand{\brc}[1]{\left\{{#1}\right\}}
\newcommand{\prn}[1]{\left({#1}\right)} 
\newcommand{\brk}[1]{\left[{#1}\right]} 
\newcommand{\norm}[1]{\left\|{#1}\right\|} 
\newcommand{\abs}[1]{\left|{#1}\right|} 

\newcommand{\rd}{\mathrm{d}}

\def\gA{{\mathcal{A}}}
\def\gB{{\mathcal{B}}}

\def\gE{{\mathcal{E}}}
\def\gF{{\mathcal{F}}}

\def\gM{{\mathcal{M}}}

\def\gP{{\mathcal{P}}}

\def\gS{{\mathcal{S}}}
\def\gT{{\mathcal{T}}}

\def\sP{{\mathscr{P}}}

\def\be{{\bm{e}}}

\def\bPi{{\bm{\Pi}}}

\def\bPhi{{\bm{\Phi}}}

\def\btheta{{\bm{\theta}}}

\def\btheta{{\bm{\theta}}}

\def\bz{{\bm{z}}}

\def\esssup{{\operatorname{ess\ sup}}}

\def\RB{{\mathbb R}}
\def\EB{{\mathbb E}}

\def\PB{{\mathbb P}}

\makeatletter
\long\def\@makecaption#1#2{
  \vskip 0.8ex
  \setbox\@tempboxa\hbox{\small {\bf #1:} #2}
  \parindent 1.5em  
  \dimen0=\hsize
  \advance\dimen0 by -3em
  \ifdim \wd\@tempboxa >\dimen0
  \hbox to \hsize{
    \parindent 0em
    \hfil 
    \parbox{\dimen0}{\def\baselinestretch{0.96}\small
      {\bf #1.} #2
    } 
    \hfil}
  \else \hbox to \hsize{\hfil \box\@tempboxa \hfil}
  \fi
}
\makeatother

\newcommand{\Beta}{\boldsymbol{\eta}}

\newcommand{\Bnu}{\boldsymbol{\nu}}

\usepackage{enumitem}
\setlist{itemsep=2pt,topsep=4pt}
\newtheorem{theorem}{Theorem}[section]
\newtheorem{lemma}{Lemma}[section]

\newtheorem{assumption}{Assumption}

\theoremstyle{remark}

\newcommand{\pnorm}[1]{\ell_{m,p}\!\left(#1\right)}
\newcommand{\snorm}[1]{\norm{#1}_{\infty}}
\newcommand{\Wbar}{\overline W}

\DeclareMathOperator{\Var}{Var}

\usepackage{lmodern}
\usepackage{needspace}
\hypersetup{pdftitle={Is Quantile Temporal-Difference Learning Minimax Optimal in Wasserstein Distances?}}
\title{Is Quantile Temporal-Difference Learning Minimax Optimal in Wasserstein Distances?}
\author{Zijie Cheng\thanks{School of Mathematical Sciences, Peking University; email:
\texttt{xmwsbsj@stu.pku.edu.cn}.}
\and Xiang Li\thanks{Department of Statistics, Rutgers University;
email: \texttt{xl1218@stat.rutgers.edu}.}
\and Yang Peng\thanks{Yau Mathematical Sciences Center, Tsinghua University;
email: \texttt{yang-peng@mail.tsinghua.edu.cn}.}
\and Zhihua Zhang\thanks{School of Mathematical Sciences, Peking University;
email: \texttt{zhzhang@math.pku.edu.cn}.}
}

\begin{document}
\maketitle

\begin{abstract}
In distributional reinforcement learning, quantile temporal-difference learning (QTD) is a model-free method for approximating the distribution of the discounted return under a given policy using $m$ quantiles per state. 
In this paper, we investigate whether its last iterate can attain minimax rates for estimating the fixed point of the quantile-projected distributional Bellman operator. We propose rank-dependent QTD, which assigns larger step sizes to more extreme quantiles. Under synchronous sampling, we establish non-asymptotic error bounds in $p$-Wasserstein distance simultaneously for all $1\le p\le\infty$.
When reward densities are bounded away from zero, the statistical error after $T$ iterations is of order $T^{-1/2}$ up to logarithmic factors in $T$, independently of $m$. When reward densities vanish monotonically at both endpoints, the same rate holds for $p\le2$. For $p>2$, the bound contains an additional factor of $m^{1/2-1/p}$. These bounds match the powers of $T$ and $m$ in the local asymptotic minimax rates. We also study vanilla QTD with step sizes shared across quantiles and chosen without knowledge of $T$. In each setting, we construct a fixed model in which no deterministic positive nonincreasing step size sequence guarantees the corresponding rate uniformly in $m$. This holds for every $1\le p<\infty$ and, in the first setting, also for $p=\infty$.
Finally, for a single trajectory of an irreducible Markov chain, rank-dependent QTD achieves the same statistical error rates with an effective sample size of $d_{\min}T$, where $d_{\min}$ is the smallest stationary probability.
\end{abstract}

\clearpage
\begingroup
\linespread{1.16}\selectfont
\tableofcontents
\endgroup
\clearpage
\section{Introduction}\label{intro:paper}

In reinforcement learning, policy evaluation is concerned with assessing the performance of a given policy in a stochastic environment. In the classical formulation, a policy is evaluated in terms of its expected return, where the return is the discounted sum of rewards \citep{sutton2018}. The expected return alone, however, provides little information about the variability of returns and the associated tail risks, both of which are important in many real-world applications.

Distributional reinforcement learning \citep{morimura2010,bellemare2017} extends the classical framework by modeling the entire distribution of the return. The return distribution provides a richer characterization of the uncertainty arising from randomness in both the environment and the policy. Since return distributions are generally infinite-dimensional, finite-dimensional approximations are commonly employed in practice, among which categorical and quantile representations are two popular choices \citep{bdr2022}. The quantile representation proposed by \citet{dabney2018quantile} offers a flexible and computationally convenient way to approximate a return distribution using a finite collection of its quantiles. This idea has led to a variety of algorithms in distributional reinforcement learning, including the quantile regression deep Q-network (QR-DQN) \citep{dabney2018quantile}, the implicit quantile network (IQN) \citep{dabney2018implicit}, and the fully parameterized quantile function (FQF) \citep{yang2019fully}.

Quantile temporal-difference learning (QTD) \citep{dabney2018quantile,rowland2024} is a fundamental model-free algorithm for learning such a quantile representation. It extends classical temporal-difference learning \citep{sutton2018} from estimating the expected return to estimating a collection of quantiles. Specifically, QTD combines the observed reward with the discounted quantile estimates at the successor state to construct targets for quantile regression, through which it updates the quantile estimates at the current state. In the tabular setting considered in this paper, the target of QTD is the unique fixed point of the quantile-projected distributional Bellman operator. Following the convergence analysis of \citet{rowland2024}, recent studies have established finite-sample bounds on the maximum error in estimating this fixed point \citep{finitesample} and on the expected $1$-Wasserstein distance to the return distribution \citep{wang2026qtd}.

One motivation for using a large number of quantiles $m$ is to obtain a more accurate approximation of the return distribution. Indeed, for bounded rewards and a fixed discount factor, the $1$-Wasserstein distance between the fixed point and the return distribution is bounded by a constant multiple of $1/m$ \citep[Proposition~19]{rowland2024}. A natural question is whether increasing $m$ also increases the number of observations required by QTD to estimate the fixed point to a given accuracy.

As $m$ increases, the quantile representation involves increasingly extreme quantile levels. The corresponding quantiles can be difficult to estimate when the density of the Bellman target is small in the tails. The impact of these estimation errors on the $p$-Wasserstein distance depends on $p$. The $1$-Wasserstein distance between the QTD estimate and the fixed point averages the absolute errors in the ordered atoms. As $p$ increases, the $p$-Wasserstein distance places greater weight on large individual errors and reduces to the maximum absolute error for $p=\infty$.

Recently, \citet{modelbased} characterized the local asymptotic minimax risk of estimating the quantile Bellman fixed point in $p$-Wasserstein distance. Their results show that, under suitable regularity conditions, the parametric rate can be attained independently of $m$ for $1\le p\le2$. For $p>2$, the same conclusion holds when reward densities are bounded away from zero, while a dependence on $m$ can be unavoidable when reward densities vanish at the endpoints of their support. These results provide a statistical benchmark for assessing the performance of QTD. It is therefore natural to ask whether the last iterate of QTD can attain the corresponding minimax rates across different Wasserstein distances.

A key issue in addressing this question is the choice of step sizes. In the standard QTD algorithm, all quantile estimates are updated with a common step size at each iteration. However, the expected QTD update can be much less sensitive to estimation errors at extreme quantile levels than at central ones, owing to the small density of the Bellman target near the corresponding quantiles. Consequently, a common step size large enough to ensure a rapid decay of the initialization error at extreme quantile levels may lead to excessive sampling fluctuations at central quantile levels. This raises the question of whether a common step size sequence can achieve the minimax rates and, if not, whether we can design rank-dependent step sizes to attain them.

In this paper, we propose rank-dependent quantile temporal-difference learning (RD-QTD). To compensate for the reduced sensitivity of the expected update at extreme quantile levels, RD-QTD scales a common base step size by $1/[\tau_i(1-\tau_i)]$ at quantile level $\tau_i=(2i-1)/(2m)$, assigning larger step sizes to quantile levels closer to zero or one.


\subsection{Our Contributions}

We study quantile distributional policy evaluation in a $\gamma$-discounted infinite-horizon Markov decision process (MDP) with a finite state space $\gS$ and a finite action space $\gA$. Given a policy $\pi$ and a quantile resolution $m$, let $\Beta_m=(\eta_m(s))_{s\in\gS}$ be the unique fixed point of the projected distributional Bellman equation $\Beta=\bPi_m\gT^\pi\Beta$, where $\bPi_m$ is the quantile projection operator and $\gT^\pi$ is the distributional Bellman operator. We denote by $\btheta_m=(\theta_m(s,i))_{s\in\gS,i\in[m]}$ the corresponding quantile parameters, where $\theta_m(s,i)$ is the $i$th smallest atom of $\eta_m(s)$. Our goal is to estimate $\Beta_m$ when the underlying MDP is unknown.

In rank-dependent quantile temporal-difference learning (RD-QTD), the step size at quantile level $\tau_i=(2i-1)/(2m)$ is obtained by multiplying a common base step size by $1/[\tau_i(1-\tau_i)]$. The step sizes depend only on $m$, the quantile level and the number of updates at the current state. In particular, the same choice of step sizes applies to all $p$-Wasserstein distances, and requires no prior knowledge of the reward densities or the number of iterations.

We first consider synchronous sampling, where one transition is observed at each state in every iteration. Denoting by $\btheta^{(T)}$ the last iterate of RD-QTD after $T$ iterations, we measure the estimation error by the normalized $p$-norm $\ell_{m,p}(\btheta^{(T)}-\btheta_m)=m^{-1/p}\max_{s\in\gS}\|\btheta^{(T)}(s,\cdot)-\btheta_m(s,\cdot)\|_p$ for $1\le p<\infty$ with $\ell_{m,\infty}(\btheta^{(T)}-\btheta_m)=\|\btheta^{(T)}-\btheta_m\|_\infty$. These norms control the corresponding Wasserstein distances between the estimated distributions and $\Beta_m$.

Theorem~\ref{gen:main} establishes a non-asymptotic high-probability bound on the estimation error simultaneously for all $1\le p\le\infty$. The bound separates the effect of initialization from the statistical error. At a fixed confidence level, up to logarithmic factors in $T$, the statistical error bound is of order $T^{-1/2}$ for every $p$ when the reward densities are bounded away from zero. When the reward densities vanish monotonically at both endpoints of their support, the same rate holds for $1\le p\le2$, while for $p>2$ we obtain a bound of order $m^{1/2-1/p}T^{-1/2}$. In both cases, the powers of $T$ and $m$ agree with those in the local asymptotic minimax rates of \citet{modelbased}.

We next investigate whether standard QTD with a common step size across quantile levels can achieve the same rates when the number of iterations is not specified in advance. In Theorem~\ref{sc:impossibility}, we construct a fixed two-state, one-action MDP under each of the two reward density conditions. For any prescribed polynomial burn-in in $m$ and any constants $C>0$ and $b\ge0$, our counterexample applies to each $1\le p\le\infty$ and all sufficiently large $m$ when the reward densities are bounded away from zero, and to each $1\le p<\infty$ along a sequence of $m$ tending to infinity when the reward densities vanish at the endpoints. Specifically, for any deterministic positive nonincreasing sequence of common step sizes, there exist an admissible initialization and a deterministic time $T$ beyond the burn-in at which the supremum $p$-Wasserstein error exceeds the corresponding rate above multiplied by $C\log^b(emT)$ with probability at least $0.1$. These results reveal a fundamental limitation of standard QTD in attaining the minimax rates, even when the common step size sequence is tailored to the underlying MDP, the number of quantiles and the choice of Wasserstein distance.

Finally, we consider observations collected along a single trajectory under the policy $\pi$. When the induced Markov chain is irreducible, Theorem~\ref{mk:main} establishes a last-iterate bound for RD-QTD with step sizes indexed by the number of visits to each state. The statistical error has the same dependence on $m$ and $p$ as under synchronous sampling, with an effective sample size of $d_{\min}T$, where $d_{\min}$ is the smallest stationary probability.

From a theoretical perspective, the coordinate with the largest estimation error may change at every iteration. To overcome this difficulty, we analyze the cumulative updates of each coordinate over successive time intervals before taking the maximum over coordinates. When the reward densities are bounded away from zero, we compare the updates at extreme quantile levels with truncated scores that retain only a subset of the atoms at the successor state. The proportion of atoms retained enters both the drift and variance bounds and cancels in the resulting statistical error bound, leading to an upper bound independent of $m$. When the reward densities vanish at the endpoints, we construct two comparison arrays from the largest upward and downward deviations of each coordinate along the sample path. These arrays bound the iterates from above and below up to a decaying initialization error. A concentration inequality for QTD scores that holds uniformly over all arrays allows us to control the one-sided Bellman residuals of these data-dependent comparison arrays. The local contraction of the quantile Bellman operator in the normalized $2$-norm then translates the residual bounds into bounds on the distances of both arrays to the fixed point, thereby controlling the average squared error across quantile levels.

\subsection{Related Work}\label{intro:related}

\noindent\textbf{Distributional Reinforcement Learning.}
\citet{morimura2010} developed a nonparametric approach to estimating return distributions. \citet{bellemare2017} established contraction properties of the distributional Bellman operator for policy evaluation and proposed a categorical representation of the return distribution. For categorical representations, \citet{rowland2018categorical} analyzed the convergence of categorical temporal-difference learning, and \citet{peng2024} established finite-sample bounds for nonparametric and categorical temporal-difference learning. \citet{peng2025linear} further studied distributional temporal-difference learning with linear function approximation.

Quantile-based methods learn the locations of the atoms in a discrete approximation to the return distribution. \citet{dabney2018quantile} proposed to estimate the locations at prescribed quantile levels through quantile regression. \citet{dabney2018implicit} developed implicit quantile networks to approximate the quantile function, and \citet{yang2019fully} further proposed to learn both the quantile levels and the corresponding locations.

\noindent\textbf{Statistical Optimality in Policy Evaluation.}
For classical policy evaluation, \citet{pananjady2021instance} established instance-dependent bounds for estimating the value function in the maximum norm. \citet{khamaru2021is} derived local minimax lower bounds and studied the optimality of temporal-difference learning. For distributional policy evaluation, \citet{rowland2024minimax} established near-minimax sample complexity bounds for a model-based categorical estimator under the supremum $W_1$ metric. \citet{zhang2025} developed estimation and inference theory for return distributions under a generative model. For quantile representations, \citet{statistical} studied the statistical efficiency of the empirical quantile Bellman fixed point. \citet{modelbased} established non-asymptotic error bounds for this model-based estimator and characterized the local asymptotic minimax risk under the supremum $W_p$ metrics. We study whether a model-free algorithm can attain the same dependence on the sample size and the quantile resolution.

\noindent\textbf{Quantile Temporal-Difference Learning.}
\citet{rowland2023value} investigated the statistical benefits of QTD for estimating the expected return. Using the theory of differential inclusions, \citet{rowland2024} established almost sure convergence of tabular QTD. \citet{online} established functional central limit theorems for QTD
under synchronous, asynchronous and Markovian sampling and developed online inference procedures for the quantile Bellman fixed point.

Two finite-sample analyses of QTD with a common step size across quantile levels are particularly relevant to our work. \citet{wang2026qtd} established bounds on the expected squared $\ell_\infty$ distance between the last iterate of QTD and the quantiles of the return distribution under both synchronous and Markovian sampling. These results further yield sample complexity guarantees for estimating the return distribution in expected $W_1$ distance, with the number of quantiles chosen according to the desired accuracy and the behavior of the return densities near the endpoints.

\citet{finitesample} studied convergence to the quantile Bellman fixed point under synchronous sampling. For a suitably chosen harmonic step size, they established a high-probability bound on the maximum norm error of the last iterate of order $\sqrt{m/T}$ up to logarithmic factors. Applying this bound directly to the supremum $W_p$ metrics gives the same dependence on $m$ for all $1\le p\le\infty$. In this paper, we investigate whether QTD with a common step size sequence can attain the minimax rates under different Wasserstein metrics. We show that a single choice of rank-dependent step sizes matches the powers of $T$ and $m$ in the local asymptotic minimax rates simultaneously for all $1\le p\le\infty$.

The remainder of this paper is organized as follows. In Section~\ref{setup:section}, we introduce some basic concepts of distributional reinforcement learning, including the QTD algorithms. Section~\ref{sec:main-results} presents our main results. We prove these results in Section~\ref{roadmap:section} and conclude the paper in Section~\ref{disc:section}. The proofs of the supporting lemmas are given in the appendices.

\section{Preliminaries}\label{setup:section}
In this section, we review the distributional Bellman equation and
its quantile approximation. We then introduce QTD and RD-QTD under
the two sampling schemes and present the assumptions used in our
analysis.

\subsection{Problem Setup}

We consider a discounted Markov decision process (MDP)
$\gM=\langle\gS,\gA,\gP_R,P,\gamma\rangle$, where $\gS$ and $\gA$
are finite state and action spaces and $\gamma\in(0,1)$ is the
discount factor. Let $\Delta(\mathcal X)$ denote the set of probability
distributions on $\mathcal X$. For each $(s,a)\in\gS\times\gA$,
$\gP_R(\cdot\mid s,a)\in\Delta([0,1])$ and
$P(\cdot\mid s,a)\in\Delta(\gS)$ are the reward distribution and
transition probability, respectively. We write
\[
 Q_{s,a}\coloneqq\gP_R(\cdot\mid s,a)\otimes P(\cdot\mid s,a)
\]
for the joint distribution of the reward and the successor state.

Given a policy $\pi\colon\gS\to\Delta(\gA)$ and an initial state
$S_0=s$, a trajectory is generated according to
\[
 A_t\mid S_t\sim\pi(\cdot\mid S_t),\qquad
 (R_t,S_{t+1})\mid(S_t,A_t)\sim Q_{S_t,A_t},\qquad t\ge0.
\]
The discounted return $G^\pi(s)\coloneqq\sum_{t=0}^\infty\gamma^t R_t$
lies in $[0,B]$ almost surely, where $B\coloneqq(1-\gamma)^{-1}$.
We denote its distribution by $\eta^\pi(s)$ and write
$\Beta^\pi=(\eta^\pi(s))_{s\in\gS}$. In distributional policy
evaluation, we aim to estimate $\Beta^\pi$ from observations generated
under $\pi$ when both $\gP_R$ and $P$ are unknown.

\subsection{Metrics on the Space of Measures}
Let $\sP$ be the space of probability distributions on $\RB$. For $\mu\in\sP$, write $F_\mu(x)=\mu((-\infty,x])$ for its cumulative distribution function (CDF) and $F_\mu^{-1}(u)=\inf\{x\in\RB:F_\mu(x)\ge u\}$, $0<u<1$, for its quantile function. The extended Wasserstein metrics on $\sP$ are given by
\[
 \begin{aligned}
 W_p(\mu,\nu)&=\left(\int_0^1|F_\mu^{-1}(u)-F_\nu^{-1}(u)|^p\,\rd u\right)^{1/p},&&1\le p<\infty,\\
 W_\infty(\mu,\nu)&=\esssup_{0<u<1}|F_\mu^{-1}(u)-F_\nu^{-1}(u)|.
 \end{aligned}
\]
For $\Beta=(\eta(s))_{s\in\gS}$ and $\Bnu=(\nu(s))_{s\in\gS}$ in $\sP^{\gS}$, we use the maximum over states,
\[
 \Wbar_p(\Beta,\Bnu)\coloneqq\max_{s\in\gS} W_p(\eta(s),\nu(s)),\qquad 1\le p\le\infty .
\]

\subsection{Distributional Bellman Operator and Quantile Projection Operator}
The return distributions satisfy the distributional Bellman equation $\Beta^\pi=\gT^\pi\Beta^\pi$. For $\Beta\in\sP^{\gS}$ and $s\in\gS$, the distributional Bellman operator is given by
\[
 [\gT^\pi\Beta](s)=\sum_{a\in\gA,\,s'\in\gS}\pi(a\mid s)P(s'\mid s,a)\int_0^1(b_{r,\gamma})_\#\eta(s')\,\gP_R(\rd r\mid s,a),
\]
where $b_{r,\gamma}(x)=r+\gamma x$ and $(b_{r,\gamma})_\#\mu$ is the law of $r+\gamma X$ for $X\sim\mu$.

For a positive integer $m$, let $[m]=\{1,\ldots,m\}$, $\tau_i=(2i-1)/(2m)$ and $w_i=\tau_i(1-\tau_i)$ for $i\in[m]$. We approximate the return distribution at each state by an element of
\[
 \sP_m\coloneqq\left\{\frac1m\sum_{i=1}^m\delta_{x_i}:x_1\le\cdots\le x_m,\ x_i\in\RB\right\}.
\]
The quantile projection $\Pi_m\colon\sP\to\sP_m$ and its extension to collections of distributions are defined by
\[
 \Pi_m\nu\coloneqq\frac1m\sum_{i=1}^m\delta_{F_\nu^{-1}(\tau_i)},
 \qquad [\bPi_m\Beta](s)\coloneqq\Pi_m\eta(s).
\]
The distributional Bellman operator $\gT^\pi$ is a $\gamma$-contraction
in $\Wbar_p$ for $1\le p\le\infty$, and $\bPi_m$ is nonexpansive
in $\Wbar_\infty$ \citep{bdr2022}. Thus the projected distributional
Bellman equation has a unique solution
\[
 \Beta_m=\bPi_m\gT^\pi\Beta_m,\qquad
 \Beta_m=(\eta_m(s))_{s\in\gS}\in\sP_m^{\gS}.
\]
We denote the corresponding quantile parameter by
$\btheta_m\in\RB^{\gS\times[m]}$, where for each $s\in\gS$,
\[
 \eta_m(s)=\frac1m\sum_{i=1}^m\delta_{\theta_m(s,i)},\qquad
 0\le\theta_m(s,1)\le\cdots\le\theta_m(s,m)\le B.
\]
For a given $m$, our estimation target is $\Beta_m$. Its approximation
error relative to $\Beta^\pi$ in $\Wbar_1$ is bounded by
$B/[2m(1-\gamma)]$ \citep[Proposition~19]{rowland2024}.

For any array $\bz\in\RB^{\gS\times[m]}$, let
$\eta_{\bz}(s)=m^{-1}\sum_{i=1}^m\delta_{z(s,i)}$ and
$\Beta_{\bz}=(\eta_{\bz}(s))_{s\in\gS}$. We write $F_{s,\bz}$
for the CDF of $[\gT^\pi\Beta_{\bz}](s)$ and define
\[
 [\bPhi_m(\bz)](s,i)\coloneqq F_{s,\bz}^{-1}(\tau_i),\qquad
 s\in\gS,\quad i\in[m].
\]
In particular, $\bPhi_m(\btheta_m)=\btheta_m$.

To measure the error in estimating $\btheta_m$, we use the normalized
$p$-norms
\[
 \begin{aligned}
 \pnorm{\bz}&\coloneqq\max_{s\in\gS}\left(\frac1m\sum_{i=1}^m|z(s,i)|^p\right)^{1/p},&&1\le p<\infty,\\
 \ell_{m,\infty}(\bz)&\coloneqq\max_{s\in\gS,\,i\in[m]}|z(s,i)|=\snorm{\bz}.
 \end{aligned}
\]
For $\btheta,\btheta^\prime\in\RB^{\gS\times[m]}$, pairing atoms with
the same index at each state gives
\begin{equation}\label{setup:labeled-coupling}
 \Wbar_p(\Beta_{\btheta},\Beta_{\btheta^\prime})\le\pnorm{\btheta-\btheta^\prime},\qquad 1\le p\le\infty.
\end{equation}
Equality holds if the entries of each row of both arrays are in
nondecreasing order.

\subsection{Quantile Temporal-Difference Learning}
We initialize QTD at a fixed $\btheta^{(0)}\in[0,B]^{\gS\times[m]}$.
We refer to any such initialization as admissible. Under independent
synchronous sampling, at iteration $t+1$ we draw
\[
 a^{(t+1,s)}\sim\pi(\cdot\mid s),\qquad
 (r^{(t+1,s)},s^{\prime(t+1,s)})\mid a^{(t+1,s)}
 \sim Q_{s,a^{(t+1,s)}}
\]
independently across states and iterations. At state $s$, the observed
reward and the $m$ atoms at the successor state give $m$ possible
values of the Bellman target. Let $X^{(t+1)}(s,i)$ be the fraction
of these values below $\theta^{(t)}(s,i)$. With step size $\alpha_t(i)$
at level $\tau_i$, the QTD update is given by
\begin{align}
 X^{(t+1)}(s,i)&\coloneqq\frac1m\sum_{j=1}^m\ind\{r^{(t+1,s)}+\gamma\theta^{(t)}(s^{\prime(t+1,s)},j)<\theta^{(t)}(s,i)\},\label{gen:score}\\
 \theta^{(t+1)}(s,i)&=\theta^{(t)}(s,i)+\alpha_t(i)\{\tau_i-X^{(t+1)}(s,i)\}.\label{gen:algorithm}
\end{align}
Thus all $m$ coordinates at a state use the same transition. The index
$i$ refers to the prescribed level $\tau_i$ throughout the recursion,
even if two estimates cross. In particular, the inequality in
\eqref{setup:labeled-coupling} may be strict for the QTD iterates.

The original QTD algorithm uses $\alpha_t(i)=\alpha_t$ for all
$i\in[m]$ \citep{rowland2024}. For rank-dependent QTD (RD-QTD), we choose the
step sizes according to
\begin{equation}\label{setup:gain}
 \alpha_t(i)=\frac{a(t)}{\tau_i(1-\tau_i)},\qquad a(t)\coloneqq\min\left\{\frac{2m-1}{4m^2}, \frac{\log^2(t+e^2)}{t+e^2}\right\},\quad t\ge0 .
\end{equation}
Since $a(0)=\min_i w_i=(2m-1)/(4m^2)$ and $a(t)$ is nonincreasing,
\[
 \alpha_t(i)\le\alpha_t(1)=\alpha_t(m)\le1.
\]
At the first iteration the step size is one at both extreme quantile
levels and of order $1/m$ at levels near the median. The factor $1/w_i$
compensates for the smaller changes in the expected QTD score at
extreme quantiles, as we show in Section~\ref{geo:section}.

Under Markovian sampling, we observe a single trajectory generated
under $\pi$. For $s\in\gS$, let
$N_t(s)\coloneqq\sum_{k=0}^{t-1}\ind\{S_k=s\}$ denote the number
of visits to $s$ before time $t$. At time $t$, RD-QTD uses the
transition $(R_t,S_{t+1})$ to update the row at $s=S_t$ according to
\begin{align}
 X^{(t+1)}(s,i) &\coloneqq \frac1m\sum_{j=1}^m\ind\{R_t+\gamma\theta^{(t)}(S_{t+1},j)<\theta^{(t)}(s,i)\},\label{mk:score}\\
 \theta^{(t+1)}(s,i)&=\theta^{(t)}(s,i)+\frac{a(N_t(s))}{w_i}\{\tau_i-X^{(t+1)}(s,i)\}. \label{mk:algorithm}
\end{align}
For $s\ne S_t$, we set $\theta^{(t+1)}(s,i)=\theta^{(t)}(s,i)$
for all $i\in[m]$.

\subsection{Main Assumptions}
Write $F_{s,a}$ for the CDF of $\gP_R(\cdot\mid s,a)$.

\begin{assumption}\label{setup:density}
For each $(s,a)\in\gS\times\gA$, the reward distribution has a Lebesgue density $p_{s,a}$ that is continuous on $[0,1]$ and satisfies $0<p_{s,a}(x)\le C_0$ for every $x\in(0,1)$, with a common constant $C_0<\infty$.
\end{assumption}

Since the state and action spaces are finite, Assumption~\ref{setup:density}
implies that all reward densities are bounded away from zero on
any compact subinterval of $(0,1)$. We consider two cases according
to their behavior near the endpoints.

\begin{assumption}\label{setup:alternative}
    One of the following conditions holds.
    \begin{enumerate}
    \item[\textnormal{(P)}] There is $c_0>0$ such that $p_{s,a}(x)\ge c_0$ for every $(s,a)$ and every $x\in(0,1)$.
    \item[\textnormal{(V)}] $p_{s,a}(0)=p_{s,a}(1)=0$ for every $(s,a)$. Moreover, there exists $\kappa>0$ such that for every $(s,a)$, $p_{s,a}$ is nondecreasing on $(0,\kappa)$ and nonincreasing on $(1-\kappa,1)$.
    \end{enumerate}
\end{assumption}

Under (V), the densities may vanish at an arbitrary rate at either
endpoint. We extend each density by zero outside
$[0,1]$ and denote the density of $[\gT^\pi\Beta_{\bz}](s)$ by
$f_{s,\bz}$. By the definition of $\gT^\pi$,
\[
 F_{s,\bz}(y)=\sum_{a,s^\prime}\pi(a\mid s)P(s^\prime\mid s,a)
   \frac1m\sum_{j=1}^m F_{s,a}\prn{y-\gamma z(s^\prime,j)}.
\]
In particular, $F_{s,\btheta_m}$ is continuous and
$F_{s,\btheta_m}(\theta_m(s,i))=\tau_i$. We make the following
assumption on the arguments of $F_{s,a}$ in these quantile equations.

\begin{assumption}\label{setup:boundary}
For every $m\ge1$, and every $s,s^\prime\in\gS$ satisfying
\begin{equation*}
    P^\pi(s^\prime\mid s)\coloneqq \sum_{a\in\gA}\pi(a\mid s)P(s^\prime\mid s,a)>0, 
\end{equation*}
we have
\[
\theta_m(s,i)-\gamma\theta_m(s^\prime,j)\notin\{0,1\}
\]
for every $i,j\in[m]$. 
\end{assumption}

We assume that Assumptions~\ref{setup:density} and~\ref{setup:boundary}
hold throughout the paper. For Markovian sampling, we make the
following additional assumption.

\begin{assumption}\label{assump:recurrence}
    Consider the Markov chain with state space $\gS$ and transition dynamics $P^\pi$. We suppose that this Markov chain is irreducible. Therefore, it has a unique stationary distribution $d^\pi$ satisfying $\min_sd^\pi(s)>0$. 
\end{assumption}

\section{Main Results}\label{sec:main-results}

In this section, we first establish non-asymptotic convergence rates
for RD-QTD under independent synchronous sampling. We then show that
QTD with a common step size cannot in general attain these rates.
Finally, we extend the convergence analysis of RD-QTD to Markovian
sampling.

Throughout the paper, we use $1/\infty=0$ and $x_+=\max\{x,0\}$.
In the upper bounds, $C,c>0$ denote constants that may depend on the
MDP and the policy and are independent of $m,p,T,\delta$ and the
initialization. Their values may change from line to line.

\subsection{RD-QTD under Independent Synchronous Sampling}\label{gen:section}

After $T$ synchronous updates, RD-QTD has used $T$ independent
transitions at each state to estimate all $m$ quantiles. The following
theorem bounds the estimation error in the normalized $p$-norms
introduced in Section~\ref{setup:section}.

\begin{theorem}\label{gen:main}
Suppose that Assumptions~\ref{setup:density}--\ref{setup:boundary} hold.
There exist constants $C,c>0$ such that for any positive integers
$m,T$, any $\delta\in(0,1)$, and any
$\btheta^{(0)}\in[0,B]^{\gS\times[m]}$, the last iterate
of \eqref{gen:algorithm} with the step sizes in \eqref{setup:gain}
satisfies the following bounds with probability at least $1-\delta$,
simultaneously for all $1\le p\le\infty$.
\begin{subequations}\label{gen:main-bound}
\par\smallskip\noindent\textup{(i)} If the reward densities are bounded
below as in \textup{(P)}, then
\begin{equation}\label{gen:positive-bound}
 \pnorm{\btheta^{(T)}-\btheta_m}
 \le C\brk{\sqrt{a(T)\log\frac{e|\gS|(T+1)}{\delta}}
    +\snorm{\btheta^{(0)}-\btheta_m}\,e^{-c\sum_{t=0}^{T-1}a(t)}}.
\end{equation}
\par\noindent\textup{(ii)} If the reward densities vanish at their
endpoints as in \textup{(V)}, then
\begin{equation}\label{gen:vanishing-bound}
 \pnorm{\btheta^{(T)}-\btheta_m}
 \le C\brk{
    m^{\prn{\frac{1}{2}-\frac{1}{p}}_+}\sqrt{a(T)\log\frac{e|\gS|(T+1)}{\delta}}
    +\snorm{\btheta^{(0)}-\btheta_m}\,e^{-c\sum_{t=0}^{T-1}a(t)}}.
\end{equation}
\end{subequations}
\end{theorem}

The first term in each bound accounts for the sampling error.
Since $a(T)\le \log^2(T+e^2)/(T+e^2)$, under (P) the sampling
error in the maximum norm is bounded uniformly in $m$ by
\[
 C\frac{\log(T+e^2)}{\sqrt{T+e^2}}\sqrt{\log\frac{e|\gS|(T+1)}{\delta}} .
\]
Under (V), the same bound holds in the normalized $2$-norm, whereas
the maximum norm bound contains an additional factor of $\sqrt m$.
The distinction between $p\le2$ and
$p>2$ in \eqref{gen:vanishing-bound} follows from
$\pnorm{\bz}\le m^{(1/2-1/p)_+}\ell_{m,2}(\bz)$.

The second term describes the effect of initialization. Since $a(t)$
is nonincreasing, \eqref{setup:gain} gives
\[
 \sum_{t=0}^{T-1}a(t)\ge T a(T)
 \ge c\min\brc{\frac{T}{m},\log^2(T+e^2)}.
\]
In particular, whenever $T\ge m^2$, we have
$T/m\ge\sqrt T\ge c\log^2(T+e^2)$, so that
\[
 \snorm{\btheta^{(0)}-\btheta_m}\,e^{-c\sum_{t=0}^{T-1}a(t)}
 \le B\exp\brc{-c'\log^2(T+e^2)}\le C/\sqrt T.
\]
Hence, for any $T\ge m^2$, by \eqref{setup:labeled-coupling} and
Theorem~\ref{gen:main}, with probability at least $1-\delta$,
simultaneously for all $1\le p\le\infty$,
\[
 \Wbar_p\prn{\Beta_{\btheta^{(T)}},\Beta_m}
 \le C\frac{\log(T+e^2)}{\sqrt{T}}
 \sqrt{\log\frac{e|\gS|(T+1)}{\delta}}
 \begin{cases}
  1,&\text{under \textup{(P)}},\\
  m^{(1/2-1/p)_+},&\text{under \textup{(V)}}.
 \end{cases}
\]

For estimation of $\Beta_m$ under a generative model, \citet{modelbased}
characterized the local asymptotic minimax risk in expected $\Wbar_p$
distance at each fixed $m$. Under (P), the local asymptotic minimax
risk constants are bounded uniformly in $m$ for every $p$. Under (V),
they are bounded uniformly in $m$ for $p\le2$, and for $p>2$ they can
grow as $m^{1/2-1/p}$ up to logarithmic factors along a sequence of
resolutions of a fixed MDP. Thus RD-QTD attains the same powers of
the sample size and the quantile resolution for all Wasserstein orders.

\subsection{QTD with a Common Step Size}\label{sc:section}

We now consider the original QTD recursion under the same sampling
scheme,
\begin{equation}\label{sc:scalar-update}
 \theta^{(t+1)}(s,i)=\theta^{(t)}(s,i)
   +\alpha_t\brc{\tau_i-X^{(t+1)}(s,i)}.
\end{equation}
Can a suitable choice of $(\alpha_t)_{t\ge0}$ yield the same dependence
on $m$ and $T$ as in Theorem~\ref{gen:main}? We allow the sequence
to depend on the MDP, $m$ and $p$. As in \eqref{setup:gain}, the
same sequence is used at all evaluation times. The following theorem
gives a negative answer even at a fixed confidence level of $90\%$
and after an arbitrary polynomial burn-in in $m$.

\begin{theorem}\label{sc:impossibility}
In each of \textup{(P)} and \textup{(V)}, there exist a fixed two-state,
one-action MDP satisfying Assumptions~\ref{setup:density}--\ref{setup:boundary}
and a strictly increasing sequence of positive integers $(m_j)_{j\ge1}$
with the following property.
Under \textup{(P)}, fix $1\le p\le\infty$ and set $\rho=0$.
In this case we may take $m_j=j$.
Under \textup{(V)}, fix $1\le p<\infty$ and set $\rho=(1/2-1/p)_+$.
For every $C_1>0$ and $b,K\ge0$, the following assertion holds
with $m=m_j$ for all sufficiently large $j$.

For every deterministic positive nonincreasing sequence $(\alpha_t)_{t\ge0}$, there exist $\btheta^{(0)}\in[0,B]^{\gS\times[m]}$ and a deterministic integer $T\ge(1+m)^K$ such that
\begin{equation}\label{sc:failure}
 \PB\brc{\Wbar_p\prn{\Beta_{\btheta^{(T)}},\Beta_m}> C_1\frac{m^\rho\log^b\prn{emT}}{\sqrt{T}}}>0.1.
\end{equation}
\end{theorem}

In the construction in Section~\ref{sec:outline-lower}, both states
have the same deterministic successor. At the successor state, all
$m$ updates share one reward, so increasing $m$ does not eliminate
the fluctuation in the mean of the $m$ atoms. Controlling this
fluctuation restricts the common step size. At the other state, the
CDF of the Bellman target varies very little near its first quantile.
The resulting step sizes are too small to remove the effect of
initialization at this quantile. In particular, the conclusion of
Theorem~\ref{sc:impossibility} holds even for $p=1$ in both cases.

Theorem~\ref{sc:impossibility} also gives a lower bound in expectation.
Applying \eqref{sc:failure} with $10C_1$ in place of $C_1$, we obtain
an admissible initialization and a deterministic $T\ge(1+m)^K$ such
that
\[
 \E\,\Wbar_p\prn{\Beta_{\btheta^{(T)}},\Beta_m}
   > C_1\frac{m^\rho\log^b\prn{emT}}{\sqrt{T}}.
\]

\subsection{RD-QTD under Markovian Sampling}\label{mk:section}

We next consider RD-QTD with observations collected along a single
trajectory. Under Assumption~\ref{assump:recurrence}, the proportion
of visits to state $s$ converges almost surely to $d^\pi(s)$.
Since the error is measured by the maximum over states, we write
$d_{\min}\coloneqq\min_{s\in\gS}d^\pi(s)$. To quantify the time
needed to reach each state, let
\begin{equation}\label{mk:hitting}
 \mathsf H\coloneqq 1+\max_{s,s^\prime\in\gS}\E_s\bigl[\inf\{t\ge0:S_t=s^\prime\}\bigr],
\end{equation}
where $\E_s$ denotes expectation under policy $\pi$ with $S_0=s$.
For $T\ge1$ and $\delta\in(0,1)$, define
\begin{equation}\label{mk:decay}
 b_T\coloneqq\min\left\{d_{\min}T\,a(d_{\min}T),\
       \frac{T}{\mathsf H\log\prn{\frac{e|\gS|(T+1)}{\delta}}}\right\}.
\end{equation}

\begin{theorem}\label{mk:main}
Suppose that Assumptions~\ref{setup:density}--\ref{assump:recurrence} hold. There exist constants $C,c>0$ such that for any positive integers $m,T$, any $\delta\in(0,1)$, any $\btheta^{(0)}\in[0,B]^{\gS\times[m]}$, and any initial state distribution, the iterate in \eqref{mk:algorithm} satisfies the following bounds with probability at least $1-\delta$, simultaneously for all $1\le p\le\infty$.
\begin{subequations}\label{mk:mainbound}
\par\smallskip\noindent\textup{(i)} If the reward densities are bounded
below as in \textup{(P)}, then
\begin{equation}\label{mk:positive-bound}
 \pnorm{\btheta^{(T)}-\btheta_m}\le C\brc{\sqrt{a(d_{\min}T)\log\frac{e|\gS|(T+1)}{\delta}}+\snorm{\btheta^{(0)}-\btheta_m}\,e^{-c b_T}}.
\end{equation}
\par\noindent\textup{(ii)} If the reward densities vanish at their
endpoints as in \textup{(V)}, then
\begin{equation}\label{mk:vanishing-bound}
 \pnorm{\btheta^{(T)}-\btheta_m}\le C\brc{m^{\prn{\frac{1}{2}-\frac{1}{p}}_+}\sqrt{a(d_{\min}T)\log\frac{e|\gS|(T+1)}{\delta}}+\snorm{\btheta^{(0)}-\btheta_m}\,e^{-c b_T}}.
\end{equation}
\end{subequations}
\end{theorem}

Compared with Theorem~\ref{gen:main}, the sampling error in
Theorem~\ref{mk:main} has the same dependence on $m$ and $p$, with
$a(T)$ replaced by $a(d_{\min}T)$. Thus the effective sample size is
determined by the stationary probability of the least frequently
visited state.

The decay of the initial error also depends on the hitting times of
the chain through $\mathsf H$ in \eqref{mk:decay}. In
Section~\ref{sec:outline-occupation}, we use hitting times to bound the
number of successive intervals on which the cumulative base step size
at every state exceeds a fixed constant. This argument applies to
both periodic and aperiodic irreducible chains.

\section{Proof Outlines}\label{roadmap:section}
In this section, we prove the results in Section~\ref{sec:main-results}.
The proofs of the supporting lemmas are given in Appendix~\ref{app:supporting}.

\subsection{Convergence under Independent Sampling}\label{geo:section}

To prove Theorem~\ref{gen:main}, we first show that the iterates enter
a fixed neighborhood of $\btheta_m$. We then determine how accurately
each quantile can be estimated within this neighborhood.

Write $\be_q=\btheta^{(q)}-\btheta_m$. By \eqref{setup:gain},
$a(t)\le\min_i w_i$ for all $t\ge0$. Thus, under either sampling
scheme, $\snorm{\be_{q+1}-\be_q}\le1$. If all coordinates lie in
$[-B,2B]$, every sampled Bellman target lies in
$[-\gamma B,1+2\gamma B]=[-B+1,2B-1]$. The score is zero below
this interval and one above it. Hence, by induction,
\begin{equation}\label{geo:box}
 \btheta^{(q)}\in[-B,2B]^{\gS\times[m]},\qquad
 \snorm{\be_q}\le 2B,\qquad q\ge0.
\end{equation}

For synchronous sampling, let
\[
 \gF_q=\sigma\!\left(\btheta^{(0)},
 (a^{(t,s)},r^{(t,s)},s^{\prime(t,s)})_{1\le t\le q,\,s\in\gS}\right).
\]
Let $\eta=(1-\gamma)/12$ and $\nu=(1+\gamma)/2$. For $0<\varrho\le 2B$,
if $\snorm{\be_q}\le(1+\eta)\varrho$ and $e_q(s,i)\ge\nu\varrho$,
then for every $s^\prime\in\gS$ and $j\in[m]$,
\begin{align*}
 &\theta^{(q)}(s,i)-\gamma\theta^{(q)}(s^\prime,j)\\
 &\ge\theta_m(s,i)-\gamma\theta_m(s^\prime,j)
       +\brk{\nu-\gamma(1+\eta)}\varrho\\
 &\ge\theta_m(s,i)-\gamma\theta_m(s^\prime,j)+\eta\varrho .
\end{align*}
It follows from \eqref{gen:score} and \citet[Lemma~B.1]{statistical}
that
\begin{align*}
 \E\brk{X^{(q+1)}(s,i)\mid\gF_q}
 &=F_{s,\btheta^{(q)}}\prn{\theta^{(q)}(s,i)}\\
 &\ge F_{s,\btheta_m}\prn{\theta_m(s,i)+\eta\varrho}
 \ge\tau_i+cw_i\varrho,\\
 \E\brk{e_{q+1}(s,i)-e_q(s,i)\mid\gF_q}
 &\le-\frac{a(q)}{w_i}\,cw_i\varrho=-c a(q)\varrho.
\end{align*}
The factor $1/w_i$ in \eqref{setup:gain} compensates for the smaller
CDF increments at extreme quantiles. The same bound on the mean
increment holds for $-e_q(s,i)$ when $-e_q(s,i)\ge\nu\varrho$.

The coordinate attaining $\snorm{\be_q}$ may change at every iteration.
We therefore follow each coordinate over an interval $[v,t]$ and
take the maximum only at the end. Fix $s,i$ and $\sigma\in\{-1,1\}$
and write $u_q=\sigma e_q(s,i)$. Suppose that for some $J,E\ge0$,
\begin{align*}
 u_{q+1}-u_q&\le J, && v\le q<t,\\
 u_t-u_l&\le-c\varrho\sum_{q=l}^{t-1}a(q)+E,
 &&v\le l<t,\quad\min_{l\le q<t}u_q\ge\nu\varrho .
\end{align*}
If $\min_{v\le q<t}u_q\ge\nu\varrho$, take $l=v$ in the second
bound. Otherwise, let $q_0=\max\{v\le q<t:u_q<\nu\varrho\}$.
The first bound gives $u_{q_0+1}\le\nu\varrho+J$. If $q_0+1<t$,
then $\min_{q_0+1\le q<t}u_q\ge\nu\varrho$, so taking $l=q_0+1$
gives $u_t-u_{q_0+1}\le E$. Thus
\begin{equation}\label{geo:last-crossing}
 u_t\le\max\brc{u_v-c\varrho\sum_{q=v}^{t-1}a(q),\ \nu\varrho+J}+E .
\end{equation}
In particular, if $u_v\le(1+\eta)\varrho$ and
$c\sum_{q=v}^{t-1}a(q)\ge1$, then $u_t\le\nu\varrho+J+E$.
If these bounds hold for both signs of every coordinate and
$J+E\le\eta\varrho$, then
$\snorm{\be_t}\le(\nu+\eta)\varrho<\varrho$.

The main difficulty in applying this argument from an arbitrary
initialization is that the step size at an extreme quantile can equal
one. By \eqref{gen:algorithm} and \eqref{setup:gain},
\[
 -\frac{a(q)}{\tau_i}\le e_{q+1}(s,i)-e_q(s,i)
 \le\frac{a(q)}{1-\tau_i}.
\]
Fix a sufficiently small $r>0$ and consider an interval on which
$a(q)\le\beta\le a(0)$, with $\beta$ sufficiently small depending
on $r$. We first exclude the $b$ highest ranks for upper deviations and the $b$ lowest ranks for lower deviations, where
\[
 b=\abs{\brc{i:\tau_i<4\beta/(\eta r)}}\le\frac{8m\beta}{\eta r}
 \le\frac4{\eta r}.
\]
For the remaining signed errors we can take $J=\eta r/4$.

To see why we can use the same $b$ throughout, consider an upper
deviation at rank $i\le m-b$ and a radius $\varrho\ge r/2$.
If $e_q(s,i)\ge\nu\varrho$ and $e_q(s^\prime,j)\le(1+\eta)\varrho$
for all $s^\prime$ and $j\le m-b$, then
\[
 \theta^{(q)}(s,i)-\gamma\theta^{(q)}(s^\prime,j)
 \ge\theta_m(s,i)+\eta r-\gamma\theta_m(s^\prime,j),
 \qquad j\le m-b .
\]
The omitted atoms contribute at most $b/m$ to the score.
For a fixed displacement $\eta r$, there exists $\xi>0$ independent
of $m$ such that
\[
 \abs{F_{s,\btheta_m}(\theta_m(s,i)\pm\eta r)-\tau_i}\ge\xi
 \quad\text{whenever }\theta_m(s,i)\pm\eta r\in[0,B].
\]
This follows for large $m$ from uniform convergence of $F_{s,\btheta_m}$
to the strictly increasing return CDF, and for the remaining $m$ from
\citet[Lemma~B.1]{statistical}. For $\theta_m(s,i)+\eta r\le B$
and $\beta$ sufficiently small,
\[
 \E\brk{X^{(q+1)}(s,i)\mid\gF_q}-\tau_i
 \ge F_{s,\btheta_m}(\theta_m(s,i)+\eta r)-\tau_i-b/m
 \ge \xi-\frac{8\beta}{\eta r}\ge\frac{3\xi}{4}.
\]

If $\theta_m(s,i)+\eta r>B$, each of the first $m-b$ indicators
equals one. Hence $X^{(q+1)}(s,i)\ge1-b/m$.
Even at the highest remaining rank, $1-\tau_{m-b}=(b+1/2)/m$.
Consequently,
\[
 e_{q+1}(s,i)-e_q(s,i)
 \le-a(q)\frac{1-\tau_i-b/m}{w_i}
 \le-\frac{a(q)}{2b+1}.
\]
The same argument applies to lower deviations at ranks $i>b$.

Once the remaining signed errors are bounded by $r/2$, they also
control the increments at the excluded ranks. For $i\le b$, the
lower bound on the CDF increment and $\tau_i\le b/m<\xi$ give
$\theta_m(s,i)<\eta r$, so $\theta^{(q)}(s,i)\le\theta_m(s,i)+r/2<2r$.
For the observed successor $s^\prime$,
\begin{align*}
 e_q(s,i)-e_{q+1}(s,i)
 &\le X^{(q+1)}(s,i)
 \le\frac1m\abs{\brc{j:\theta^{(q)}(s^\prime,j)<2r/\gamma}}\\
 &\le\frac bm+\eta_m(s^\prime)\prn{[0,2r/\gamma+r]}\le Cr^2 .
\end{align*}
Here $\theta^{(q)}(s^\prime,j)\ge\theta_m(s^\prime,j)-r/2$ for $j>b$.
The last inequality follows from $\eta_m(s^\prime)([0,x])\le C(x^2+1/m)$
and $1/m\le b/m\le r^2$ for sufficiently small $\beta$.
The same argument near $B$ bounds upward increments for $i>m-b$.
We can now apply \eqref{geo:last-crossing} to all coordinates.
The following lemma gives a sufficient condition for the iterates
to enter the neighborhood of $\btheta_m$.

\begin{lemma}\label{win:entry}
Under the assumptions of Theorem~\ref{gen:main}, write
\[
 D_t=\lVert\btheta^{(t)}-\btheta_m\rVert_\infty,\qquad
 A_{l,t}=\sum_{q=l}^{t-1}a(q),\qquad
 \ell=\log\frac{e|\gS|(T+1)}{\delta}.
\]
Set $u=\lfloor T/2\rfloor$ and take $j_0=0$ if $a(u)=a(0)$ and $j_0=u$
otherwise. There are constants $r,h_0,G>0$, depending only on the MDP and the policy, with the
following property. If $T$ satisfies $a(u)\ell\le h_0$ and $A_{j_0,T}\ge G$,
then at the unique integer $t_*\in(j_0,T]$ satisfying $A_{j_0,t_*-1}<G\le A_{j_0,t_*}$,
\[
 \PB\brc{D_{t_*}\le \frac r2}\ge 1-\frac\delta2 .
\]
\end{lemma}

By \eqref{setup:gain}, $a(q)$ is nonincreasing and $(q+e^2)a(q)$
is nondecreasing. Hence
\[
 a(T)\le a(q)\le a(j_0)=a(u)\le 2a(T),\qquad j_0\le q\le T.
\]
If $a(u)\ell>h_0$, then $\sqrt{a(T)\ell}\ge\sqrt{h_0/2}$ and the
theorem follows from \eqref{geo:box}. Suppose that $a(u)\ell\le h_0$.

Fix an integer $l\in[j_0,T]$. We next determine the accuracy
attainable on $\{D_l\le r/2\}$. For an independent draw
$(R,S^\prime)\sim\sum_a\pi(a\mid s)Q_{s,a}$, let
\[
 Y=\frac1m\sum_{j=1}^K\ind\brc{R+\gamma z(S^\prime,j)<y},
 \qquad M=\frac Km,\qquad \mu=\E Y,
\]
where $\bz,y,K$ are held fixed in the expectation. Write $Y_{q+1}$
for the value of $Y$ at the transition observed at $s$ in iteration
$q+1$. On an event $\mathcal E$ of probability at least $1-\delta/4$,
we have
\begin{equation}\label{geo:score}
 \abs{\sum_{q=v}^{t-1}a(q)(Y_{q+1}-\mu)}
 \le C\prn{\sqrt{M\mu(1-\mu)a(l)\ell A_{v,t}}+Ma(l)\ell}
\end{equation}
simultaneously for all $l\le v<t\le T$, $s,\bz,y$ and $K\in[m]$.

The uniformity in $\bz,y,K$ allows us to choose the comparison
array, threshold and truncation level after observing the iterates.
For each $s^\prime$, the $j$th indicator on $\{S^\prime=s^\prime\}$
depends on $\bz$ and $y$ only through
the threshold $y-\gamma z(s^\prime,j)$. For each $s$, we divide
the reward distribution into $T$ intervals of equal probability.
At each grid point $x$, we apply Freedman's inequality to the
weighted sum in \eqref{geo:score} with $Y=\ind\{S^\prime=s^\prime,R<x\}$.
Monotonicity extends the bound to all $x$. Summing over $s^\prime$
and $j\le K$, and applying the same argument to $M-Y$, gives
\eqref{geo:score}. Thus the number of events in the union bound
does not depend on $m$.

Consider an upper deviation and suppose $X^{(q+1)}(s,i)\ge Y_{q+1}$
for $v\le q<t$. Let $g=\mu-\tau_i>0$, $\tau_*=(\mu+\tau_i)/2$
and $w_*=\tau_*(1-\tau_*)$. By monotonicity of
$(z-X)/[z(1-z)]$ in $z\in(0,1)$ for $0\le X\le1$,
\begin{align}
 e_t(s,i)-e_v(s,i)
 &\le\frac1{w_*}\sum_{q=v}^{t-1}a(q)(\tau_*-Y_{q+1})\notag\\
 &\le-\frac{g}{2w_*}A_{v,t}
       +\frac{C}{w_*}\prn{\sqrt{Mw_*a(l)\ell A_{v,t}}+Ma(l)\ell}\notag\\
 &\le-\frac{g}{4w_*}A_{v,t}+\frac{CMa(l)\ell}{g},
 \label{geo:interval}
\end{align}
where we used $\mu(1-\mu)\le2w_*$ and $w_*\ge g/4$.

For $0<\varrho\le r$, take $\bz=\btheta_m$, $x=\theta_m(s,i)$
and $y=x+\eta\varrho$. Whenever $D_q\le(1+\eta)\varrho$ and
$e_q(s,i)\ge\nu\varrho$, the comparison at the beginning of this
section gives $X^{(q+1)}(s,i)\ge Y_{q+1}$ for every $K$.
With $K=m$, we have
\[
 g=F_{s,\btheta_m}(y)-\tau_i\ge cw_i\varrho,\qquad w_*\le w_i+g/2 .
\]
Thus, on intervals where these conditions hold,
\[
 e_t(s,i)-e_v(s,i)\le-c\varrho A_{v,t}+\frac{Ca(l)\ell}{w_i\varrho}.
\]
Since $\min_i w_i=(2m-1)/(4m^2)$, requiring the second term to be
bounded by $\eta\varrho$ at every rank leads to the restriction
$\varrho\ge C\sqrt{ma(l)\ell}$.

To obtain a sharper bound, we first separate the effect of $D_l$.
Fix a sufficiently large constant $g_0$. Let $n_l(t)$ be the
largest $n\ge0$ for which there exist
$l=t_0<\cdots<t_n\le t$ with $A_{t_{j-1},t_j}\ge g_0$ for
$1\le j\le n$. Put
\[
 \lambda=(1+\eta)^{-1},\qquad d_{l,t}=2D_l\lambda^{n_l(t)} .
\]
Since $a(q)\le1$, we have $n_l(t)\ge A_{l,t}/(g_0+1)-1$ and
$d_{l,t}\le CD_l e^{-c A_{l,t}}$. For $t>l$ with $n_l(t)\ge1$,
take $v=t_{n_l(t)-1}$ in a sequence attaining $n_l(t)$. Then
\[
 A_{v,t}\ge g_0,\qquad d_{l,q}\le(1+\eta)d_{l,t},\quad v\le q\le t .
\]
If $n_l(t)=0$, take $v=l$, so $D_v=d_{l,t}/2$.
In either case, \eqref{geo:last-crossing} gives
\begin{equation}\label{geo:peak}
 u_t\le(1-5\eta)\varrho+J+E
\end{equation}
whenever $u_v\le(1+\eta)\varrho$ in the first case and
$u_v\le\varrho/2$ in the second, provided $cg_0\ge1$.

Fix a sample path in $\mathcal E\cap\{D_l\le r/2\}$.
The argument for entrance gives $\max_{l\le q\le T}D_q\le r$
on this path.

Under (P), let
\[
 L=\max_{l\le q\le T}(D_q-d_{l,q})_+ .
\]
If $L>0$, it is attained at some $t>l$ since $d_{l,l}=2D_l$.
Consider first the case $D_t=e_t(s,i)$. With $\varrho=L+d_{l,t}$,
we have
\[
 D_q\le L+d_{l,q}\le(1+\eta)\varrho,\qquad v\le q\le t .
\]
If $n_l(t)=0$, we also have $e_v(s,i)\le D_l=d_{l,t}/2$.
Since $e_t(s,i)=\varrho$, it suffices to bound $J$ and $E$ in
\eqref{geo:peak}.

For $x=\theta_m(s,i)$ close to zero, take $\bz=\btheta_m$,
$y=x+\eta\varrho$ and $K=N(x)$, where
\[
 N(z)=\max_{s^\prime:P^\pi(s^\prime\mid s)>0}
 \abs{\brc{j:\gamma\theta_m(s^\prime,j)<z}}.
\]
Since $R\ge0$, all omitted indicators vanish at $x$, so the mean
of the truncated score at $x$ is $\tau_i\le N(x)/m$. For a successor
$s^\prime$ attaining the maximum and sufficiently small $x$ and $r$,
\[
 0<x-\gamma\theta_m(s^\prime,j)<y-\gamma\theta_m(s^\prime,j)<1,
 \qquad 1\le j\le K .
\]
Thus (P) gives $g\ge c_0P^\pi(s^\prime\mid s)\eta\varrho M$.
Since $w_*\le\mu\le M$, \eqref{geo:interval} yields
\[
 e_t(s,i)-e_{v^\prime}(s,i)
 \le-c\varrho A_{v^\prime,t}+\frac{Ca(l)\ell}{\varrho}
\]
for every $v\le v^\prime<t$ with
$\min_{v^\prime\le q<t}e_q(s,i)\ge\nu\varrho$. The same factor
$M$ occurs in the fluctuation bound and in the lower bound on $g$.
It follows that we can take $E=Ca(l)\ell/\varrho$.

For a single update in $[v,t)$, the spacing of the atoms of
$\eta_m$ and the linear upper bound on the return density near zero
give
\[
 X^{(q+1)}(s,i)\le\frac{N(x+(1+\gamma)(1+\eta)\varrho)}m
 \le C\sqrt{w_i}+\eta\varrho/4 .
\]
Since $a(q)\le\min\{a(l),w_i\}$, we can take
$J=C\sqrt{a(l)}+\eta\varrho/4$. For lower deviations near zero,
take $y=x-\eta\varrho$ and $K=1\vee N(y)$ so that the omitted
indicators vanish at $y$. In this case $g=\tau_i-\mu\ge c\varrho M$
and $w_*\le M+g/2$, giving the same bounds on $J$ and $E$.
Near $B$ we use reflection, and in the interior we take $K=m$
since $w_i\ge c>0$ there. Thus \eqref{geo:peak} gives
\[
 5\eta\varrho\le C\sqrt{a(l)}+\frac{\eta\varrho}{4}
 +\frac{Ca(l)\ell}{\varrho},\qquad L\le\varrho\le C\sqrt{a(l)\ell} .
\]
Under (P) we can therefore take
$\bz^\pm=\btheta_m\pm C\sqrt{a(l)\ell}\mathbf1$, where $\mathbf1$ denotes
the array of all ones.

Under (V), the density lower bound used in the choice of $K$ may
fail. Allowing a different radius $\varrho_i$ at each rank in the
original comparison gives a lower bound
$\nu\varrho_i-\gamma(1+\eta)\varrho_j$ for the difference of the
two thresholds, which can be negative. We seek upper and lower
bounds with the same additive error $d_{l,q}$ in every coordinate.
On the sample path fixed above, let
\[
 \bz^\pm=\btheta_m\pm\max_{l\le q\le T}
 \brk{\pm\be_q-d_{l,q}\mathbf1}_+ .
\]
The maximum, positive part and inequalities between arrays are
understood coordinatewise. By construction,
\[
 \bz^--d_{l,q}\mathbf1\le\btheta^{(q)}\le\bz^++d_{l,q}\mathbf1,
 \qquad l\le q\le T.
\]

It remains to bound the width of this interval. For the upper array,
fix $s\in\gS$ and write $x_i=[\bPhi_m(\bz^+)](s,i)$ and
$b_i=z^+(s,i)-x_i$.
Monotonicity of $\bPhi_m$ gives
\[
 0\le\bz^+-\btheta_m\le
 (\bz^+-\bPhi_m(\bz^+))_++\bPhi_m(\bz^+)-\btheta_m.
\]
Fix $i$ with $b_i>0$ and let $u_q=\theta^{(q)}(s,i)-x_i$.
Since $z^+(s,i)>x_i\ge\theta_m(s,i)$, we have
\[
 b_i=\max_{l\le q\le T}\brc{u_q-d_{l,q}} .
\]
Take $t$ attaining this maximum. Since $u_l-d_{l,l}\le-D_l\le0$,
we have $t>l$. Set $\varrho=b_i+d_{l,t}=u_t\le r$.
With $v$ chosen as above,
\[
 u_q\le b_i+d_{l,q}\le(1+\eta)\varrho,\qquad
 \btheta^{(q)}\le\bz^++d_{l,q}\mathbf1,\qquad v\le q\le t .
\]
If $n_l(t)=0$, then $v=l$ and $u_v\le D_l=d_{l,t}/2$.

For $v\le q<t$ with $u_q\ge\nu\varrho$ and every $s^\prime,j$, we have
\[
 \theta^{(q)}(s,i)-\gamma\theta^{(q)}(s^\prime,j)
 \ge x_i-\gamma z^+(s^\prime,j)+\eta\varrho .
\]
Since \eqref{geo:score} holds for every $\bz$ and $y$ on this path,
we may use the full score at $\bz^+$ with $y=x_i+\eta\varrho$.
As $\snorm{\bz^+-\btheta_m}\le r$ and $\eta\varrho\le r$,
the local bound on Bellman CDF increments gives
\[
 g=F_{s,\bz^+}(x_i+\eta\varrho)-\tau_i
 \ge\min\{\eta c_i\varrho,w_i/2\},\qquad
 c_i\ge cw_i,\qquad \frac1m\sum_{i=1}^m\frac1{c_i}\le C .
\]
Since $g\ge cw_i\varrho$ and $w_*\le w_i+g/2$, the coefficient
$g/(4w_*)$ in \eqref{geo:interval} is bounded below by $c\varrho$.
Applying \eqref{geo:peak} with $J=a(l)/w_i$ and $E=Ca(l)\ell/g$ gives
\[
 5\eta\varrho\le\frac{a(l)}{w_i}+\frac{Ca(l)\ell}{g}
 \le Ca(l)\ell\prn{\frac1{w_i}+\frac1{c_i\varrho}} .
\]
Consequently,
\[
 b_i\le\varrho\le C\prn{\sqrt{\frac{a(l)\ell}{c_i}}+\frac{a(l)\ell}{w_i}} .
\]
The maximizing time $t$ may depend on $i$, but all $c_i$ are
evaluated at the same array $\bz^+$. Since $(b_i)_+\le r$
and $w_i\ge\min\{i,m+1-i\}/(4m)$,
\[
 \frac1m\sum_{i=1}^m(b_i)_+^2
 \le\frac{Ca(l)\ell}{m}\sum_{i=1}^m\frac1{c_i}
 +\frac1m\sum_{i=1}^m\min\brc{r^2,\frac{C(a(l)\ell)^2}{w_i^2}}
 \le Ca(l)\ell.
\]
For all sufficiently large $m$, local contraction of $\bPhi_m$
toward $\btheta_m$ in $\ell_{m,2}$ now yields
\[
 (1-\sqrt\gamma)\ell_{m,2}(\bz^+-\btheta_m)
 \le\ell_{m,2}\prn{(\bz^+-\bPhi_m(\bz^+))_+}\le C\sqrt{a(l)\ell}.
\]
For the finitely many remaining $m$, contraction in the maximum
norm suffices. Applying the same argument to $\bz^-$ and using
$a(l)\le2a(T)$ gives the width bounds in the following lemma.

\Needspace{11\baselineskip}
\begin{lemma}\label{win:local}
Use the notation and constants of Lemma~\ref{win:entry}. Suppose
$a(u)\ell\le h_0$ and fix an integer $l\in[j_0,T]$. There exist
constants $c,C>0$ depending only on the MDP and the policy such
that the following holds with probability at least $1-\delta/4$.
If $D_l\le r/2$, then there exist arrays
$\bz^-\le\btheta_m\le\bz^+$ satisfying
\[
 \begin{aligned}
  \snorm{\bz^+-\bz^-}&\le C\sqrt{a(T)\ell} &&\text{under \textup{(P)}},\\
  \ell_{m,2}(\bz^+-\bz^-)&\le C\sqrt{a(T)\ell} &&\text{under \textup{(V)}}
 \end{aligned}
\]
and, for every $l\le t\le T$,
\[
 \bz^- - C D_l e^{-cA_{l,t}}\mathbf1
 \le \btheta^{(t)}
 \le \bz^+ + C D_l e^{-cA_{l,t}}\mathbf1 .
\]
\end{lemma}

On the event of Lemma~\ref{win:local}, if $D_l\le r/2$, then
for every $1\le p\le\infty$,
\begin{align*}
 \pnorm{\btheta^{(T)}-\btheta_m}
 &\le C D_l e^{-cA_{l,T}}+\pnorm{\bz^+-\bz^-}\\
 &\le C D_l e^{-cA_{l,T}}+C\sqrt{a(T)\ell}
 \begin{cases}
  1,&\text{under (P)},\\
  m^{(1/2-1/p)_+},&\text{under (V)},
 \end{cases}
\end{align*}
where we used $\bz^-\le\btheta_m\le\bz^+$ and
$\pnorm{\bz}\le\min\{\snorm{\bz},m^{(1/2-1/p)_+}\ell_{m,2}(\bz)\}$.

Apply Lemma~\ref{win:local} with $l=j_0$. If $A_{j_0,T}\ge G$,
apply Lemma~\ref{win:entry} and then Lemma~\ref{win:local} at the
deterministic time $l=t_*$ in Lemma~\ref{win:entry}. By a union
bound, the intersection of these events has probability at least
$1-\delta/2-2(\delta/4)=1-\delta$.

On this intersection, if $D_{j_0}\le r/2$, the preceding bound
applies with $l=j_0$.
If $D_{j_0}>r/2$ and $A_{j_0,T}\ge G$, then
we take $l=t_*$. Since $D_{t_*}\le r/2<D_{j_0}$ and
$A_{j_0,t_*}\le G+1$, we have
\[
 D_{t_*}e^{-cA_{t_*,T}}
 \le e^{c(G+1)}D_{j_0}e^{-cA_{j_0,T}}.
\]
If $D_{j_0}>r/2$ and $A_{j_0,T}<G$, then \eqref{geo:box} gives
$D_T\le2B\le (4B/r)e^{cG}D_{j_0}e^{-cA_{j_0,T}}$.
Thus in all cases we obtain the same bound with $l=j_0$ after
adjusting $C$.

This proves Theorem~\ref{gen:main} for $j_0=0$. If $j_0>0$, then
$j_0=u$ and $a(T)=\log^2(T+e^2)/(T+e^2)$, so the result follows from
\begin{align*}
 A_{u,T}&\ge(T-u)a(T)\ge c\log^2(T+e^2),\\
 D_u e^{-cA_{u,T}}&\le 2B\exp\brc{-c'\log^2(T+e^2)}
 \le C\sqrt{a(T)\ell}.
\end{align*}

\subsection{QTD with a Common Step Size}\label{sec:outline-lower}

To prove Theorem~\ref{sc:impossibility}, we consider two MDPs with
$\gS=\{s,v\}$, $\gA=\{a\}$ and
\[
 P(v\mid s,a)=P(v\mid v,a)=1.
\]
The initial values at $s$ do not affect the recursion at $v$.
We first use the fluctuations at $v$ to bound the common step sizes.
We then show that with these step sizes the smallest atom at $s$
retains too much of its initial error.

Under (P), take $\gamma=e^{-1}$ and uniform rewards on $[0,1]$ at
both states. Under (V), let $\gamma=1/2$ and set
\[
 u_j=8^{-j},\qquad \epsilon_j=\exp(-e^{j^2}),\qquad j\ge1.
\]
By \citet[Lemma~4.12]{modelbased}, we may fix reward densities
$p_{s,a}$ and $p_{v,a}$ satisfying
Assumptions~\ref{setup:density}--\ref{setup:boundary} such that,
for all sufficiently large $j$,
\[
\begin{aligned}
 c\epsilon_j\le p_{s,a}(r)&\le C\epsilon_j,
 &&u_j/4\le r\le u_j,\\
 p_{s,a}(r)&\le C\epsilon_j,
 &&0\le r\le u_j,\\
 cr(1-r)\le p_{v,a}(r)&\le Cr(1-r),
 &&0\le r\le1.
\end{aligned}
\]

Fix $p,\rho,C_1,b,K$ as in Theorem~\ref{sc:impossibility}. Take
$A>\max\{K+2,20\}$ and let
\[
 L=\lceil m^A\rceil,\qquad T_1=\lceil m^{3A+10}\rceil.
\]
In this proof, the constants $C,c>0$ may also depend on the fixed
$p,C_1,b,K$ and $A$. Since $\lfloor L/3\rfloor\ge(1+m)^K$ for
all sufficiently large $m$,
it suffices to prove \eqref{sc:failure} for some deterministic
$T\in[\lfloor L/3\rfloor,T_1]$ and some admissible initialization.
For a given $m\ge2$, suppose that a deterministic positive
nonincreasing sequence $(\alpha_t)_{t\ge0}$ satisfies
\begin{equation}\label{sc:hyp-accuracy}
 \PB\brc{E_{m,t}\le r_t}\ge0.9,\qquad
 E_{m,t}=\Wbar_p\prn{\Beta_{\btheta^{(t)}},\Beta_m},\qquad
 r_t=C_1\frac{m^\rho\log^b\prn{emt}}{\sqrt t},
\end{equation}
for every admissible initialization and every deterministic integer
$t\in[\lfloor L/3\rfloor,T_1]$. We will derive a contradiction along
a sequence of resolutions depending only on the model.

By the quantile representation of $W_1$, the error in the mean
of the atoms at $v$ satisfies
\[
 \abs{\frac1m\sum_{i=1}^m
       \brk{\theta^{(t)}(v,i)-\theta_m(v,i)}}
 \le W_1\prn{\eta_{\btheta^{(t)}}(v),\eta_m(v)}\le E_{m,t}.
\]
All $m$ updates at $v$ use the same reward. To quantify its effect
on the mean, fix $\lfloor L/3\rfloor\le j<l\le T_1$ and consider two
copies of \eqref{sc:scalar-update} with the same history through $j$
and independent rewards thereafter. By \eqref{sc:hyp-accuracy},
their means at $l$ differ by at most $2r_l$ with probability at
least $0.8$. In the proof of the next lemma, we show that for large
$m$ and sufficiently small $\sum_{q=j}^{l-2}\alpha_q$, the absolute
difference exceeds $c(\sum_{q=j}^{l-1}\alpha_q^2)^{1/2}$ with
probability greater than $0.2$. Since these events intersect with
positive probability,
\[
 \alpha_l\sum_{q=j}^{l-1}\alpha_q
 \le\sum_{q=j}^{l-1}\alpha_q^2\le C r_l^2.
\]
For $L\le t<T_1$, take $j=\lfloor t/2\rfloor$ and fix a sufficiently
small $h_0>0$. If $\sum_{q=j}^{t-1}\alpha_q\ge h_0$, let
\[
 l=\min\brc{j<k\le t:\sum_{q=j}^{k-1}\alpha_q\ge h_0}.
\]
Then $\sum_{q=j}^{l-2}\alpha_q<h_0$ and
$\alpha_t\le\alpha_l\le C r_l^2/h_0$. Otherwise,
$\alpha_t\le h_0/(t-j)$. Since $t/2<l\le t$ in the first case,
we obtain the following bound.

\begin{lemma}\label{sc:budget}
Under \eqref{sc:hyp-accuracy}, for all sufficiently large $m$,
\[
 \alpha_t\le C\frac{m^{2\rho}\log^{2b}(em)}{t},
 \qquad L\le t<T_1 .
\]
\end{lemma}

Summing the bound in Lemma~\ref{sc:budget} and its square gives
\begin{equation}\label{sc:sum-gains}
 \Lambda\coloneqq\sum_{t=L}^{T_1-1}\alpha_t
       \le C m^{2\rho}\log^{2b+1}(em),\qquad
 \sum_{t=L}^{T_1-1}\alpha_t^2
       \le C\frac{m^{4\rho}\log^{4b}(em)}{L}.
\end{equation}

We next consider the effect of \eqref{sc:sum-gains} at $s$.
Write $x_i=\theta_m(s,i)$ and
$\omega_m=\min\{x_1,x_2-x_1\}/32$. Given $\gF_t$, the expected
score at $y$ is
\[
 F_t(y)\coloneqq F_{s,\btheta^{(t)}}(y)
 =\frac1m\sum_{j=1}^m F_{s,a}\prn{y-\gamma\theta^{(t)}(v,j)}.
\]
Changing the value at a fixed index from $y$ to $y'$ changes
the conditional mean increment by $-\alpha_t[F_t(y')-F_t(y)]$.
Thus we need a bound on the slope of $F_t$ near $x_1$.

Under (P), for $y<y'$ the uniform reward distribution gives
\[
 \frac{F_t(y')-F_t(y)}{y'-y}
 \le\frac1m\abs{\brc{j:\gamma\theta^{(t)}(v,j)\le y'}}.
\]
It suffices to control the fraction of atoms near zero at $v$.
Under (V), we choose the first quantile level $1/(2m_j)$ close
to $F_{\eta^\pi(s)}(3u_j/4)$ so that $x_1$ lies in the interval
where $p_{s,a}\le C\epsilon_j$. Specifically, for all sufficiently
large $j$ we take
\[
 m_j=\left\lfloor\frac{1}{2F_{\eta^\pi(s)}(3u_j/4)}+\frac12\right\rfloor.
\]
Then $\theta_{m_j}(s,1)/u_j\to3/4$.

Besides controlling the slope, we need to relate the ordered atoms
in $W_p$ to the indices in \eqref{sc:scalar-update}. The following
lemma shows that if the minimum at $T_1$ is close to $x_1$, it is
attained by the same index as at $L$.

\begin{lemma}\label{sc:upstream}
Both models satisfy Assumptions~\ref{setup:density}--\ref{setup:boundary}
for all $m$. Each admits a strictly increasing sequence of resolutions
$(m_j)_{j\ge1}$ depending only on the model, with $m_j=j$ under \textup{(P)}.

Let $m=m_j$ for a sufficiently large $j$ and assume the step size
bound in Lemma~\ref{sc:budget}. Write
\[
 M_t=\min_{i\in[m]}\theta^{(t)}(s,i),\qquad
 I=\min\brc{i\in[m]:\theta^{(L)}(s,i)=M_L}.
\]
There exists a deterministic $d_m>0$ with $d_m\Lambda\le0.1$ and an event
$\mathcal E\in\gF_{T_1}$ with $\PB(\mathcal E)\ge0.9$ such that on $\mathcal E\cap\{E_{m,L}\le r_L\}$, the following hold.

\par\noindent\textup{(i)} For every $L\le t<T_1$ and $y,y'\le x_1+2\omega_m$,
\begin{equation}\label{sc:small-slope}
 |F_t(y)-F_t(y')|\le d_m|y-y'|.
\end{equation}
\par\noindent\textup{(ii)} If $M_{T_1}<x_1+\omega_m$, then
\begin{equation}\label{sc:terminal-label}
 M_{T_1}=\theta^{(T_1)}(s,I),\qquad
 \max_{L\le t\le T_1}\theta^{(t)}(s,I)\le x_1+2\omega_m .
\end{equation}
\end{lemma}

Take $m=m_j$ from Lemma~\ref{sc:upstream} with $j$ sufficiently
large. To isolate the effect of the initialization,
we now vary the initial row at $s$ and use the same observations
in both recursions. Since the rows at $v$ coincide, the sampled
targets at $s$ are identical. For two estimates $y,y'$ at time $t$,
the expected fraction of these targets between $y$ and $y'$ given
$\gF_t$ is $|F_t(y)-F_t(y')|$. Consequently, a small slope of $F_t$
limits how fast the two estimates can approach each other.

\begin{lemma}\label{sc:displacement}
Fix two admissible initializations $\btheta^{(0)}$ and ${\btheta'}^{(0)}$ satisfying
\[
 \theta^{(0)}(v,i)={\theta'}^{(0)}(v,i),\qquad i\in[m].
\]
Under synchronous sampling, generate $\btheta^{(t)}$ and ${\btheta'}^{(t)}$ from these two initializations by \eqref{sc:scalar-update} with the same deterministic step sizes $(\alpha_t)_{t\ge0}$. For each $u\in\{s,v\}$ and $0\le t<T_1$, both recursions use the same sample $(r^{(t+1,u)},v)$ at state $u$ and iteration $t+1$.

For any $\gF_L$-measurable index $I\in[m]$, write
\[
 y_t=\theta^{(t)}(s,I),\qquad
 y'_t={\theta'}^{(t)}(s,I),\qquad
 \Delta_t=y_t-y'_t,\qquad L\le t\le T_1.
\]
Then for every $d>0$,
\begin{equation}\label{sc:relative-change}
 \PB\brc{|\Delta_{T_1}|<\tfrac12|\Delta_L|,\quad
 |F_t(y_t)-F_t(y'_t)|\le d|\Delta_t|
 \text{ for all }L\le t<T_1}
 \le 2d\Lambda.
\end{equation}
\end{lemma}

We apply Lemma~\ref{sc:displacement} with $\btheta^{(0)}=\btheta_m$
and
\[
 {\theta'}^{(0)}(v,i)=\theta_m(v,i),\qquad
 {\theta'}^{(0)}(s,i)=\theta_m(s,i)+h,\qquad
 h=\frac{1}{8C_0m^2L},\qquad i\in[m].
\]
Let $I$ be the index in Lemma~\ref{sc:upstream} for the first
recursion. Since $I$ is determined at time $L$, we shift every
initial atom at $s$ by $h$.
By the $C_0$-Lipschitz continuity of $F_{s,\btheta_m}$ and
$F_{s,\btheta_m}(x_i)=\tau_i$,
\[
 \min\{x_1,x_2-x_1,B-x_m\}\ge\frac{1}{2C_0m}.
\]
Thus both initializations are admissible and $h<\omega_m$.
Moreover, our choice of $T_1$ gives
\[
 \frac{m^{1/p}r_{T_1}}{h}
 \le C m^{\rho+1/p-3-A/2}\log^b(em)<\frac14.
\]

Let $\mathcal A_L$ be the event that the scores in the two recursions
agree at every coordinate through iteration $L$. Until the first
disagreement the two rows at $s$ differ by $h$ at every index.
By \eqref{gen:score}, a first disagreement at iteration $t+1$
requires
\[
 0\le r^{(t+1,s)}+\gamma\theta^{(t)}(v,k)-\theta^{(t)}(s,i)<h
 \quad\text{for some }i,k\in[m].
\]
Since the conditional density of $r^{(t+1,s)}$ given $\gF_t$
is bounded by $C_0$, a union bound gives
\[
 \PB(\mathcal A_L^c)\le LC_0m^2h=\frac18.
\]
On $\mathcal A_L$, $\theta^{(L)}(s,i)+h={\theta'}^{(L)}(s,i)$
for every $i$. Thus both recursions have the same minimizing index
$I$ at $L$ and $|\Delta_L|=h$.

Let $\mathcal E,\mathcal E'$ be the events in Lemma~\ref{sc:upstream}
for the two recursions, and use primes for quantities in the second
recursion. By \eqref{sc:hyp-accuracy} and a union bound, the event
\[
 \mathcal G=\mathcal A_L\cap\mathcal E\cap\mathcal E'
 \cap\bigcap_{t\in\{L,T_1\}}\brc{E_{m,t}\le r_t,\ E'_{m,t}\le r_t}
\]
satisfies $\PB(\mathcal G)\ge 7/8-6(0.1)=11/40$.
On $\mathcal G$, the quantile representation of $W_p$ gives
\[
 \max\{|M_{T_1}-x_1|,|M'_{T_1}-x_1|\}
 \le m^{1/p}r_{T_1}<h/4<\omega_m.
\]
Applying \eqref{sc:terminal-label} to both recursions, we obtain
\[
 |\Delta_{T_1}|=|M_{T_1}-M'_{T_1}|<\frac h2=\frac{|\Delta_L|}{2},
 \qquad \max_{L\le t\le T_1}\max\{y_t,y'_t\}\le x_1+2\omega_m.
\]
Hence \eqref{sc:small-slope} gives
$|F_t(y_t)-F_t(y'_t)|\le d_m|\Delta_t|$ for every $L\le t<T_1$.
Since $I$ is $\gF_L$-measurable, \eqref{sc:relative-change} with
$d=d_m$ yields
\[
 \frac{11}{40}\le\PB(\mathcal G)\le 2d_m\Lambda\le\frac15,
\]
a contradiction. Thus \eqref{sc:hyp-accuracy} fails for some
admissible initialization and some deterministic
$T\in[\lfloor L/3\rfloor,T_1]$. This proves
Theorem~\ref{sc:impossibility}.

\subsection{Convergence under Markovian Sampling}\label{sec:outline-occupation}

For the proof of Theorem~\ref{mk:main}, let
$\gF_q=\sigma(\btheta^{(0)},S_0,(R_t,S_{t+1})_{0\le t<q})$.
On $\{S_q=s\}$, the conditional law of $(R_q,S_{q+1})$ given
$\gF_q$ is $\sum_a\pi(a\mid s)Q_{s,a}$. For each indicator $U$
used to establish \eqref{geo:score}, let $p_s(U)$ be its expectation
under this law. Since $S_q$ and $N_q(s)$ are $\gF_q$-measurable,
\[
 \E\left[\ind\{S_q=s\}a(N_q(s))\brc{U(R_q,S_{q+1})-p_s(U)}
 \,\middle|\,\gF_q\right]=0 .
\]
Thus the argument for \eqref{geo:score} applies with weights
$\ind\{S_q=s\}a(N_q(s))$. By \eqref{mk:algorithm}, their sum over $[l,t)$ is
\[
 G_{l,t}(s)\coloneqq\sum_{q=l}^{t-1}\ind\{S_q=s\}a(N_q(s))
 =\sum_{j=N_l(s)}^{N_t(s)-1}a(j).
\]
The time needed to reduce the contribution of the initial error
by a fixed factor now depends on $\min_s G_{l,t}(s)$. The following
lemma gives the error after $n$ successive intervals on which this
minimum is bounded below.
With $D_t$ and $\ell$ as in Lemma~\ref{win:entry}, let
\begin{equation}\label{app:sampling-radius}
 \mathcal R_p(\beta)=\sqrt{\beta\ell}
 \begin{cases}
  1,&\text{under \textup{(P)}},\\
  m^{\prn{\frac{1}{2}-\frac{1}{p}}_+},&\text{under \textup{(V)}},
 \end{cases}
 \qquad 0<\beta\le a(0).
\end{equation}

\begin{lemma}\label{mk:propagation}
Under the assumptions of Theorem~\ref{mk:main}, there exist
$g_0,C>0$ and $\lambda\in(0,1)$, depending only on the MDP and the
policy, with the following property. Fix deterministic integers
$0\le t_0<\cdots<t_n\le T$, $n\ge0$, and set
$\beta=\max_{s\in\gS}a(N_{t_0}(s))$.
On an event of probability at least $1-\delta/2$, if
\begin{equation}\label{mk:gainlower}
 \min_{s\in\gS}G_{t_{h-1},t_h}(s)\ge g_0,\qquad 1\le h\le n,
\end{equation}
then, for all $1\le p\le\infty$,
\[
 \pnorm{\btheta^{(T)}-\btheta_m}
 \le C\brk{D_{t_0}\lambda^n+\mathcal R_p(\beta)}.
\]
\end{lemma}

By the monotonicity of $a$,
\[
 G_{l,t}(s)\ge\brk{N_t(s)-N_l(s)}a(N_T(s)).
\]
Thus a lower bound on the number of visits during $[l,t)$ and an
upper bound on the total number of visits suffice to verify
\eqref{mk:gainlower}. Both follow from the next lemma.

\begin{lemma}\label{mk:visits}
Suppose Assumption~\ref{assump:recurrence} holds. For any initial
distribution, with probability at least $1-\delta/2$,
\begin{equation}\label{mk:countbounds}
 d^\pi(s)\prn{\frac{t-l}{2}-9\mathsf H\ell}\le N_t(s)-N_l(s)\le d^\pi(s)\prn{2(t-l)+9\mathsf H\ell}
\end{equation}
for every $s\in\gS$ and $0\le l<t\le T$.
\end{lemma}

Set $x=d_{\min}T$. On the event of Lemma~\ref{mk:visits}, for
$t-l\ge36\mathsf H\ell$, applying \eqref{mk:countbounds} to
$[l,t)$ and $[0,T)$ gives
\[
 N_t(s)-N_l(s)\ge\tfrac14 d^\pi(s)(t-l),\qquad
 N_T(s)\le3d^\pi(s)T,\qquad s\in\gS.
\]
Since $a(y)$ is nonincreasing and $ya(y)$ is nondecreasing,
\begin{align*}
 G_{l,t}(s)
 &\ge\tfrac14(t-l)d^\pi(s)a\prn{3d^\pi(s)T}\\*
 &\ge\tfrac1{12}(t-l)d^\pi(s)a\prn{d^\pi(s)T}
 \ge\tfrac1{12}(t-l)d_{\min}a(x).
\end{align*}
Take $g_0\ge3$ and $\lambda$ as in Lemma~\ref{mk:propagation}. Set
\[
 M=\left\lceil12g_0\max\brc{\mathsf H\ell,
              \frac1{d_{\min}a(x)}}\right\rceil
  =\left\lceil\frac{12g_0T}{b_T}\right\rceil,
\]
where the equality follows from \eqref{mk:decay}.
Since $M\ge36\mathsf H\ell$, we have
\[
 \min_{s\in\gS}G_{l,l+M}(s)\ge\frac M{12}d_{\min}a(x)\ge g_0,
 \qquad 0\le l\le T-M.
\]

To apply Lemma~\ref{mk:propagation}, take
\[
 t_0=\begin{cases}
  0,&a(x)=a(0),\\
  \lfloor T/2\rfloor,&a(x)<a(0),
 \end{cases}
 \qquad
 n=\left\lfloor\frac{T-t_0}{M}\right\rfloor,\qquad
 t_h=t_0+hM,\quad 1\le h\le n.
\]
Since $t_0\le T/2$ and $M\le12g_0T/b_T+1\le(12g_0+1)T/b_T$,
\[
 n\ge\frac{T-t_0}{M}-1\ge\frac{b_T}{2(12g_0+1)}-1,\qquad
 \lambda^n\le Ce^{-cb_T}.
\]
Thus the deterministic times $t_0,\ldots,t_n$ satisfy
\eqref{mk:gainlower} on the event of Lemma~\ref{mk:visits}.
By a union bound, the events of Lemmas~\ref{mk:propagation}
and~\ref{mk:visits} intersect with probability at least $1-\delta$.
On their intersection, applying Lemma~\ref{mk:propagation} with
$\beta=\max_s a(N_{t_0}(s))$ gives, for every $1\le p\le\infty$,
\begin{equation}\label{mk:block-count}
 \pnorm{\btheta^{(T)}-\btheta_m}
 \le C\brc{D_{t_0}\lambda^n+\mathcal R_p(\beta)}
 \le C\brc{D_{t_0}e^{-c b_T}+\mathcal R_p(\beta)}.
\end{equation}

If $a(x)=a(0)$, then $t_0=0$ and $\beta=a(x)$, which proves the
theorem. Suppose $a(x)<a(0)$. In this case
\[
 a(x)=\frac{\log^2(x+e^2)}{x+e^2}\ge\frac4{T+e^2}.
\]
If $t_0<36\mathsf H\ell$, then $T\le72\mathsf H\ell+1$ and
\eqref{geo:box} gives
\[
 \pnorm{\btheta^{(T)}-\btheta_m}\le2B
 \le C\sqrt{\ell/T}\le C\sqrt{a(x)\ell}.
\]
Otherwise, $t_0\ge T/3$ and \eqref{mk:countbounds} on $[0,t_0)$ gives
\[
 N_{t_0}(s)\ge\tfrac14 d^\pi(s)t_0\ge\frac{x}{12},
 \qquad \beta\le a(x/12)\le 12a(x).
\]
Since $x\ge d_{\min}$, we have $x a(x)\ge c\log^2(x+e^2)$.
By \eqref{mk:decay} and \eqref{geo:box},
\begin{align*}
 D_{t_0}e^{-c b_T}
 &\le 2B\brk{e^{-c x a(x)}+e^{-cT/(\mathsf H\ell)}}\\
 &\le C\prn{\frac1{\sqrt{x+e^2}}+\sqrt{\frac{\mathsf H\ell}{T}}}
 \le C\sqrt{a(x)\ell}.
\end{align*}
Substituting these bounds into \eqref{mk:block-count} proves
\eqref{mk:positive-bound} and \eqref{mk:vanishing-bound}.

\section{Conclusions}\label{disc:section}

In this paper, we have studied the statistical accuracy of the last
iterate of QTD for estimating the quantile Bellman fixed point.
We have proposed RD-QTD and established non-asymptotic convergence
rates under independent synchronous and Markovian sampling. Under
synchronous sampling, the dependence of the statistical error on the
sample size and the number of quantiles agrees, up to logarithmic
factors, with the local asymptotic minimax rates in Wasserstein
distance. The same choice of step sizes applies to all Wasserstein
orders. Under Markovian sampling, the effective sample size depends
on the stationary probability of the least frequently visited state.

For QTD with a common step size, we have constructed a fixed
two-state MDP in each of the two reward density regimes. For every
step size sequence in Theorem~\ref{sc:impossibility} and any prescribed
polynomial burn-in, the corresponding Wasserstein bound fails for
some initialization and some deterministic time beyond the burn-in.
Our proof uses the accuracy required at intermediate iterations to
bound the step sizes available for correcting the initial error.
It would be of interest to investigate whether a common step size
sequence chosen for a prescribed terminal time can attain the same
rates at that time.

\bibliography{ref}

@book{bdr2022,
  title={Distributional Reinforcement Learning},
  author={Bellemare, Marc G. and Dabney, Will and Rowland, Mark},
  series={Adaptive Computation and Machine Learning},
  publisher={The MIT Press},
  year={2023},
  doi={10.7551/mitpress/14207.001.0001}
}

@inproceedings{morimura2010,
  title={Nonparametric return distribution approximation for reinforcement learning},
  author={Morimura, Tetsuro and Sugiyama, Masashi and Kashima, Hisashi and Hachiya, Hirotaka and Tanaka, Toshiyuki},
  booktitle={Proceedings of the 27th International Conference on Machine Learning (ICML-10)},
  pages={799--806},
  year={2010}
}

@inproceedings{bellemare2017,
  title={A distributional perspective on reinforcement learning},
  author={Bellemare, Marc G and Dabney, Will and Munos, R{\'e}mi},
  booktitle={International conference on machine learning},
  pages={449--458},
  year={2017},
  organization={PMLR}
}

@article{dabney2018quantile,
  title={Distributional Reinforcement Learning with Quantile Regression},
  author={Dabney, Will and Rowland, Mark and Bellemare, Marc and Munos, R{\'e}mi},
  journal={Proceedings of the AAAI Conference on Artificial Intelligence},
  volume={32},
  number={1},
  pages={2892--2901},
  year={2018},
  doi={10.1609/aaai.v32i1.11791}
}

@inproceedings{dabney2018implicit,
  title={Implicit quantile networks for distributional reinforcement learning},
  author={Dabney, Will and Ostrovski, Georg and Silver, David and Munos, R{\'e}mi},
  booktitle={International conference on machine learning},
  pages={1096--1105},
  year={2018},
  organization={PMLR}
}

@inproceedings{rowland2018categorical,
  title={An analysis of categorical distributional reinforcement learning},
  author={Rowland, Mark and Bellemare, Marc and Dabney, Will and Munos, R{\'e}mi and Teh, Yee Whye},
  booktitle={International Conference on Artificial Intelligence and Statistics},
  pages={29--37},
  year={2018},
  organization={PMLR}
}

@inproceedings{rowland2023value,
  title={The statistical benefits of quantile temporal-difference learning for value estimation},
  author={Rowland, Mark and Tang, Yunhao and Lyle, Clare and Munos, R{\'e}mi and Bellemare, Marc G and Dabney, Will},
  booktitle={International Conference on Machine Learning},
  pages={29210--29231},
  year={2023},
  organization={PMLR}
}

@article{rowland2024,
  title={An analysis of quantile temporal-difference learning},
  author={Rowland, Mark and Munos, R{\'e}mi and Azar, Mohammad Gheshlaghi and Tang, Yunhao and Ostrovski, Georg and Harutyunyan, Anna and Tuyls, Karl and Bellemare, Marc G and Dabney, Will},
  journal={Journal of Machine Learning Research},
  volume={25},
  number={163},
  pages={1--47},
  year={2024}
}

@inproceedings{rowland2024minimax,
  title={Near-Minimax-Optimal Distributional Reinforcement Learning with a Generative Model},
  author={Rowland, Mark and Li, Kevin Wenliang and Munos, R{\'e}mi and Lyle, Clare and Tang, Yunhao and Dabney, Will},
  booktitle={Advances in Neural Information Processing Systems},
  volume={37},
  pages={132774--132823},
  year={2024}
}

@article{peng2024,
  title={Statistical efficiency of distributional temporal difference learning},
  author={Peng, Yang and Zhang, Liangyu and Zhang, Zhihua},
  journal={Advances in Neural Information Processing Systems},
  volume={37},
  pages={24724--24761},
  year={2024}
}

@article{zhang2025,
  title={Estimation and inference in distributional reinforcement learning},
  author={Zhang, Liangyu and Peng, Yang and Liang, Jiadong and Yang, Wenhao and Zhang, Zhihua},
  journal={The Annals of Statistics},
  volume={53},
  number={5},
  pages={1987--2011},
  year={2025},
  publisher={Institute of Mathematical Statistics}
}

@article{statistical,
  title={Statistical Efficiency and Inference of Quantile Distributional Reinforcement Learning},
  author={Cheng, Zijie and Peng, Yang and Zhang, Zhihua},
  journal={arXiv preprint arXiv:2607.08444},
  year={2026}
}

@article{online,
  title={Online Inference for Quantile Distributional Reinforcement Learning},
  author={Cheng, Zijie and Zhang, Zhihua},
  journal={arXiv preprint arXiv:2608.12973},
  year={2026}
}

@article{finitesample,
  title={A Finite-Sample Analysis of Quantile Temporal-Difference Learning},
  author={Cheng, Zijie and Li, Xiang and Peng, Yang and Zhang, Zhihua},
  journal={arXiv preprint arXiv:2608.27313},
  year={2026}
}

@article{modelbased,
  title={Near Minimax Rates for Quantile Distributional Reinforcement Learning},
  author={Cheng, Zijie and Zhang, Zhihua},
  journal={arXiv preprint arXiv:2610.29595},
  year={2026}
}

@article{wang2026qtd,
  author = {Wang, Lan},
  title = {A Finite Time Analysis of Quantile Temporal Difference Algorithm for Distributional Reinforcement Learning},
  journal = {Operations Research},
  year = {2026},
  doi = {10.1287/opre.2025.2572}
}

@book{sutton2018,
  title={Reinforcement learning: An introduction},
  author={Sutton, Richard S and Barto, Andrew G},
  year={2018},
  publisher={MIT press}
}

@article{yang2019fully,
  title={Fully parameterized quantile function for distributional reinforcement learning},
  author={Yang, Derek and Zhao, Li and Lin, Zichuan and Qin, Tao and Bian, Jiang and Liu, Tie-Yan},
  journal={Advances in neural information processing systems},
  volume={32},
  year={2019}
}

@inproceedings{peng2025linear,
  title={A Finite Sample Analysis of Distributional {TD} Learning with Linear Function Approximation},
  author={Peng, Yang and Jin, Kaicheng and Zhang, Liangyu and Zhang, Zhihua},
  booktitle={Advances in Neural Information Processing Systems},
  volume={38},
  year={2025},
  doi={10.52202/085713-5687}
}

@article{pananjady2021instance,
  title={Instance-Dependent {$\ell_\infty$}-Bounds for Policy Evaluation in Tabular Reinforcement Learning},
  author={Pananjady, Ashwin and Wainwright, Martin J.},
  journal={IEEE Transactions on Information Theory},
  volume={67},
  number={1},
  pages={566--585},
  year={2021},
  doi={10.1109/TIT.2020.3027316}
}

@article{khamaru2021is,
  title={Is Temporal Difference Learning Optimal? An Instance-Dependent Analysis},
  author={Khamaru, Koulik and Pananjady, Ashwin and Ruan, Feng and Wainwright, Martin J. and Jordan, Michael I.},
  journal={SIAM Journal on Mathematics of Data Science},
  volume={3},
  number={4},
  pages={1013--1040},
  year={2021},
  doi={10.1137/20M1331524}
}
\bibliographystyle{abbrvnat}
\clearpage
\appendix
\section{Proofs of the Supporting Lemmas}\label{app:supporting}

\subsection{Proofs of Lemmas~\ref{win:entry} and~\ref{win:local}}\label{app:upper-proofs}
For $q\ge0$, let
\[
 \gF_q\coloneqq
 \begin{cases}
 \sigma\left(\btheta^{(0)},(a^{(t,s)},r^{(t,s)},s^{\prime(t,s)})_{1\le t\le q,\,s\in\gS}\right),&\text{synchronous sampling},\\
 \sigma\!\left(\btheta^{(0)},S_0,(R_t,S_{t+1})_{0\le t<q}\right),&\text{Markovian sampling}.
 \end{cases}
\] 
Write $I_q(s)$ for the indicator of an update at $s$ and $\beta_q(s)$ for the current base step size, namely
\[
 (I_q(s),\beta_q(s))=
 \begin{cases}
 (1,a(q)),&\text{synchronous sampling},\\
 (\ind\{S_q=s\},a(N_q(s))),&\text{Markovian sampling}.
 \end{cases}
\]
Both $I_q(s)$ and $\beta_q(s)$ are $\gF_q$-measurable. Write $G_{l,t}(s)=\sum_{q=l}^{t-1}I_q(s)\beta_q(s)$. Under Markovian sampling, set $X^{(q+1)}(s,i)=0$ when $S_q\ne s$. Then both updates take the form
\[
 \theta^{(q+1)}(s,i)-\theta^{(q)}(s,i)=\frac{I_q(s)\beta_q(s)}{w_i}\brc{\tau_i-X^{(q+1)}(s,i)} .
\]

Choose $r>0$, depending only on the MDP and the policy, sufficiently small that Lemma~\ref{win:fixed-radius} applies and, under \textup{(V)}, Lemma~\ref{geo:secant} holds at radius $r$. Under \textup{(P)}, also require $2r\le r_{\mathrm P}$, where $r_{\mathrm P}$ is the radius in Lemma~\ref{win:positive}. For this choice of $r$, fix $h_0,g_0,n_0$ as in Lemma~\ref{win:fixed-radius}, with $g_0$ sufficiently large for Lemma~\ref{win:vanishing} to apply. Let $\lambda$ be as in Lemma~\ref{win:shell}.

\begin{proof}[Proof of Lemma~\ref{win:entry}]
Under synchronous sampling, $G_{v,t}(s)=A_{v,t}$ for every $s\in\gS$. For fixed integers $0\le v\le t\le T$, let $v=v_0<\cdots<v_n\le t$ be the unique sequence satisfying
\[
 A_{v_{j-1},v_j-1}<g_0\le A_{v_{j-1},v_j},
 \qquad 1\le j\le n,\qquad A_{v_n,t}<g_0.
\]
Since $a(q)\le1$, we have
\begin{align*}
 A_{v,t}&=\sum_{j=1}^n A_{v_{j-1},v_j}+A_{v_n,t}\\
 &=\sum_{j=1}^n\brk{A_{v_{j-1},v_j-1}+a(v_j-1)}+A_{v_n,t}\\
 &\le n(g_0+1)+g_0.
\end{align*}
Thus the maximal number $n_v(t)$ of successive intervals satisfying \eqref{win:block-gains} obeys
\begin{equation}\label{win:sync-block-count}
 n_v(t)\ge n\ge\frac{A_{v,t}}{g_0+1}-1 .
\end{equation}
Set $G=(n_0+1)(g_0+1)$. For the integer $t$ satisfying $A_{j_0,t-1}<G\le A_{j_0,t}$, we have
\[
 n_{j_0}(t)\ge\frac{G}{g_0+1}-1=n_0,\qquad
 a(j_0)\ell=a(u)\ell\le h_0 .
\]
Taking $t_0=j_0$ and $k=t$ in Lemmas~\ref{win:score} and \ref{win:fixed-radius}\textup{(i)} gives
\[
 \PB\brc{D_t\le r/2}\ge\PB(\mathcal E)\ge1-\delta/4 .
\]
\end{proof}

\begin{proof}[Proof of Lemma~\ref{win:local}]
For $l=T$, take $\bz^\pm=\btheta_m$. Suppose $l<T$ and take $t_0=l$ and $k=T$ in Lemma~\ref{win:score}. By the definition of $j_0$ and the monotonicity of $a$,
\[
 \beta\ell=a(l)\ell\le a(j_0)\ell=a(u)\ell\le h_0 .
\]
On $\mathcal E$, if $D_l\le r/2$, then Lemma~\ref{win:fixed-radius}\textup{(ii)} gives $\max_{l\le q\le T}D_q\le r$. Apply Lemma~\ref{win:vanishing} with $v=l$. Since $\beta=a(l)\le 2a(T)$, the width bounds follow from \eqref{win:local-width}. Moreover, by \eqref{win:sync-block-count}, for $l\le t\le T$,
\[
 d_{l,t}=2D_l\lambda^{n_l(t)}\le\frac{2D_l}{\lambda}\exp\prn{-\frac{\log(1/\lambda)}{g_0+1}A_{l,t}}.
\]
Substituting this bound into \eqref{win:local-bracket} and using $\PB(\mathcal E)\ge1-\delta/4$ completes the proof.
\end{proof}

\subsection{Proofs of Lemmas~\ref{sc:budget}--\ref{sc:displacement}}\label{app:lower-proofs}
\begin{proof}[Proof of Lemma~\ref{sc:budget}]
Let $c,e_0,h_0$ be as in Lemma~\ref{sc:downstream}. Fix an admissible initialization $\btheta^{(0)}$ and an integer $L\le t<T_1$. Set $j=\lfloor t/2\rfloor$. If $\sum_{k=j}^{t-1}\alpha_k<h_0$, then
\[
 \alpha_t\le\frac{1}{t-j}\sum_{k=j}^{t-1}\alpha_k\le\frac{2h_0}{t},
\]
as desired. Otherwise, let
\[
 l=\min\brc{j<n\le t:\sum_{k=j}^{n-1}\alpha_k\ge h_0}.
\]
Since the step sizes are deterministic, so is $l$. By the definitions of $j$ and $l$,
\[
 \lfloor L/3\rfloor\le j<l\le t<T_1,\qquad
 \sum_{k=j}^{l-2}\alpha_k<h_0\le\sum_{k=j}^{l-1}\alpha_k.
\]

Conditionally on $\gF_j$, let $({\btheta'}^{(q)})_{q=j}^l$ be an independent copy of $(\btheta^{(q)})_{q=j}^l$ and write $E'_{m,q}$ for the corresponding estimation error. Since
\begin{align*}
 \abs{\frac1m\sum_{i=1}^m\prn{\theta^{(l)}(v,i)-{\theta'}^{(l)}(v,i)}}&\le W_1\prn{\eta_{\btheta^{(l)}}(v),\eta_{{\btheta'}^{(l)}}(v)}\\
 &\le E_{m,l}+E'_{m,l},
\end{align*}
by \eqref{sc:hyp-accuracy} and a union bound,
\begin{equation}\label{sc:two-means}
 \PB\brc{\abs{\frac1m\sum_{i=1}^m\prn{\theta^{(l)}(v,i)-{\theta'}^{(l)}(v,i)}}>2r_l}\le 2\PB\brc{E_{m,l}>r_l}\le0.2.
\end{equation}
On $\{E_{m,j}\le r_j\}$, since $j\ge\lfloor L/3\rfloor$,
\[
 W_1\prn{\eta_{\btheta^{(j)}}(v),\eta_m(v)}\le E_{m,j}\le r_j\le Cm^{\rho-A/2}\log^b(em)\le e_0
\]
for all sufficiently large $m$. By Lemma~\ref{sc:downstream} and \eqref{sc:hyp-accuracy},
\begin{align*}
 &\PB\brc{\abs{\frac1m\sum_i\prn{\theta^{(l)}(v,i)-{\theta'}^{(l)}(v,i)}}>c\sqrt{\sum_{k=j}^{l-1}\alpha_k^2}}\\
 \ge&\E\brk{\ind_{\{E_{m,j}\le r_j\}}\PB\left\{\abs{\frac1m\sum_i\prn{\theta^{(l)}(v,i)-{\theta'}^{(l)}(v,i)}}>c\sqrt{\sum_{k=j}^{l-1}\alpha_k^2}\,\middle|\,\gF_j\right\}}\\
 \ge&0.8\,\PB\brc{E_{m,j}\le r_j}>0.2.
\end{align*}
Together with \eqref{sc:two-means}, this gives
\[
 \sum_{k=j}^{l-1}\alpha_k^2\le\frac{4r_l^2}{c^2}.
\]
Since $t/2<l\le t<T_1$ and $(\alpha_k)_{k\ge0}$ is nonincreasing,
\begin{align*}
 h_0\alpha_t&\le\alpha_t\sum_{k=j}^{l-1}\alpha_k\le\sum_{k=j}^{l-1}\alpha_k^2\le\frac{4r_l^2}{c^2}\\
 &\le C\frac{m^{2\rho}\log^{2b}(eml)}{l}\le C\frac{m^{2\rho}\log^{2b}(em)}{t}.
\end{align*}
This completes the proof.
\end{proof}

\begin{proof}[Proof of Lemma~\ref{sc:upstream}]
Lemma~\ref{sc:endpoints} verifies the model assumptions. Under \textup{(P)}, take $m_j=j$. Under \textup{(V)}, take the sequence in Lemma~\ref{sc:endpoints}. Fix a sufficiently large $j$ and set $m=m_j$. Let
\[
 \gE\coloneqq\brc{\max_{\substack{u\in\{s,v\},\,i\in[m]\\ L\le l\le T_1}}\abs{\sum_{k=L}^{l-1}\alpha_k\brk{F_{u,\btheta^{(k)}}(\theta^{(k)}(u,i))-X^{(k+1)}(u,i)}}\le m^{-3}}\in\gF_{T_1}.
\]
Since
\[
 \E\brk{X^{(k+1)}(u,i)\mid\gF_k}=F_{u,\btheta^{(k)}}(\theta^{(k)}(u,i)),
\]
by Azuma's inequality, a union bound and \eqref{sc:sum-gains},
\begin{align*}
 \PB(\mathcal E^c)&\le 4mT_1\exp\prn{-\frac{m^{-6}}{2\sum_{k=L}^{T_1-1}\alpha_k^2}}\\
 &\le 4mT_1\exp\prn{-\frac{cm^{A-6-4\rho}}{\log^{4b}(em)}}\le0.1.
\end{align*}

We work on $\mathcal E\cap\{E_{m,L}\le r_L\}$. We first show that for every $u\in\{s,v\}$, $i\in[m]$, $L<t\le T_1$ and $z<\max_{L\le k<t}\theta^{(k)}(u,i)$,
\begin{equation}\label{sc:last-crossing}
 \theta^{(t)}(u,i)>z-3m^{-3}-\Lambda\max_{L\le k<T_1}\brk{F_{u,\btheta^{(k)}}(z)-\tau_i}_+.
\end{equation}
Let
\[
 q=\max\brc{L\le k<t:\theta^{(k)}(u,i)>z}.
\]
By the definition of $q$ and Lemma~\ref{sc:budget},
\[
 \theta^{(q+1)}(u,i)>z-\alpha_L\ge z-Cm^{2\rho-A}\log^{2b}(em)\ge z-m^{-3},
\]
and $\theta^{(k)}(u,i)\le z$ for $q+1\le k<t$. By \eqref{sc:scalar-update}, the definition of $\mathcal E$ and the monotonicity of $F_{u,\btheta^{(k)}}$,
\begin{align*}
 \theta^{(t)}(u,i)&\ge\theta^{(q+1)}(u,i)+\sum_{k=q+1}^{t-1}\alpha_k\brk{\tau_i-F_{u,\btheta^{(k)}}(\theta^{(k)}(u,i))}-2m^{-3}\\
 &>z-3m^{-3}+\sum_{k=q+1}^{t-1}\alpha_k\brk{\tau_i-F_{u,\btheta^{(k)}}(z)}\\
 &\ge z-3m^{-3}-\Lambda\max_{L\le k<T_1}\brk{F_{u,\btheta^{(k)}}(z)-\tau_i}_+,
\end{align*}
which proves \eqref{sc:last-crossing}.

We next show that for every $L\leq t\leq T_1$, 
\[
 \min_{i\in[m]}\theta^{(t)}(v,i)\ge-B\alpha_L.
\]
By the quantile representation of $W_p$,
\begin{align*}
 \Wbar_\infty\prn{\Beta_{\btheta^{(L)}},\Beta_m}&\le m^{1/p}E_{m,L}\le m^{1/p}r_L\\
 &\le Cm^{\rho+1/p-A/2}\log^b(em)\le m^{-3}.
\end{align*}
Since $F_{v,\btheta_m}(0)=0$ and $F_{v,\btheta_m}$ is $C_0$-Lipschitz,
\[
 \min_i\theta^{(L)}(v,i)\ge\theta_m(v,1)-m^{-3}\ge\frac{1}{2C_0m}-m^{-3}>0.
\]
For $L\le t<T_1$, we have $X^{(t+1)}(v,i)=0$ whenever $\theta^{(t)}(v,i)\le\gamma\min_h\theta^{(t)}(v,h)$. Hence
\[
 \min_i\theta^{(t+1)}(v,i)\ge\min\brc{\min_i\theta^{(t)}(v,i),\gamma\min_i\theta^{(t)}(v,i)-\alpha_L}.
\]
The claim follows by induction.

We now prove \eqref{sc:small-slope} under \textup{(P)} with $d_m=m^{-1/2}$. Write $H_{v,m}=F_{\eta_m(v)}$ and let
\[
 H_t(y)=\frac1m\abs{\brc{i:\theta^{(t)}(v,i)\le y}},
 \qquad y_0=\frac{3x_1}{\gamma},\qquad y_1=\frac{2y_0}{\gamma}.
\]
For $L\le t<T_1$ and $y\le y'\le x_1+2\omega_m<\gamma y_0$, since the reward is uniformly distributed on $[0,1]$,
\begin{align*}
 F_t(y')-F_t(y)&=\frac1m\sum_{h=1}^m\int_y^{y'}\ind\brc{0\le z-\gamma\theta^{(t)}(v,h)\le1}\,\rd z\\
 &\le\frac1m\sum_{h=1}^m\ind\brc{\theta^{(t)}(v,h)\le y_0}(y'-y)\\
 &=H_t(y_0)(y'-y).
\end{align*}
Thus it suffices to show that
\[
 \max_{L\le t<T_1}H_t(y_0)\le m^{-1/2}.
\]

For $z\ge0$ and $L\le t<T_1$, by the uniform reward distribution,
\begin{align*}
 F_{v,\btheta^{(t)}}(z)&=\frac1m\sum_{h=1}^mF_{v,a}\prn{z-\gamma\theta^{(t)}(v,h)}\\
 &\le\frac1m\sum_{h=1}^m\ind\brc{\gamma\theta^{(t)}(v,h)\le z}\prn{z+\gamma B\alpha_L}\\
 &=\prn{z+\gamma B\alpha_L}H_t(z/\gamma).
\end{align*}
To apply \eqref{sc:last-crossing} with $z=2y_0$, we first bound $H_t(y_1)$, where $y_1=2y_0/\gamma$. By Lemma~\ref{sc:endpoints}, $m^{1/2}x_1\ge32m^{1/2}\omega_m\to\infty$ and
\[
 H_L(2y_1)\le H_{v,m}(2y_1+m^{-3})\le H_{v,m}(3y_1)\le m^{-1/2}.
\]
Since $F_{v,\btheta^{(t)}}(2y_1)\le2y_1+\gamma B\alpha_L\le3y_1$, for every $i$ with $\theta^{(L)}(v,i)>2y_1$ and $\tau_i\ge3y_1$, \eqref{sc:last-crossing} with $z=2y_1$ gives
\[
 \theta^{(t)}(v,i)>2y_1-3m^{-3}>y_1,\qquad L<t\le T_1.
\]
Consequently, for $L\le t\le T_1$,
\begin{align*}
 H_t(y_1)&\le H_L(2y_1)+\frac1m\abs{\brc{i:\tau_i<3y_1}}\\
 &\le m^{-1/2}+3y_1+\frac1m\le Cx_1.
\end{align*}
It follows that
\[
 \max_{L\le t<T_1}F_{v,\btheta^{(t)}}(2y_0)\le(2y_0+\gamma B\alpha_L)\max_{L\le t<T_1}H_t(y_1)\le Cx_1^2.
\]
Since $\rho=0$ and $\log^2(1/x_1)\ge c\log m$, \eqref{sc:sum-gains} gives
\[
 x_1\Lambda\le C\exp\prn{-c\sqrt{\log m}}\log^{2b+1}(em)\to0.
\]
Thus for every $i$ with $\theta^{(L)}(v,i)>2y_0$, \eqref{sc:last-crossing} with $z=2y_0$ gives
\[
 \theta^{(t)}(v,i)>2y_0-3m^{-3}-Cx_1^2\Lambda>y_0,
 \qquad L<t\le T_1.
\]
Hence
\[
 H_t(y_0)\le H_L(2y_0)\le H_L(2y_1)\le m^{-1/2},
 \qquad L\le t\le T_1.
\]

Under \textup{(V)}, take $u_j$ and $\epsilon_j$ from Lemma~\ref{sc:endpoints} and fix $L\le t<T_1$. Since $x_1/u_j\to3/4$, $\omega_m\le x_1/32$ and $\alpha_L\le m^{-3}=o(u_j)$, for every $y\le x_1+2\omega_m$ and $h\in[m]$,
\[
 y-\gamma\theta^{(t)}(v,h)\le x_1+2\omega_m+\gamma B\alpha_L\le\frac{17}{16}x_1+\gamma B\alpha_L<u_j.
\]
By Lemma~\ref{sc:endpoints}, for $y\le y'\le x_1+2\omega_m$,
\begin{align*}
 F_t(y')-F_t(y)&=\frac1m\sum_{h=1}^m\int_y^{y'}p_{s,a}\prn{z-\gamma\theta^{(t)}(v,h)}\,\rd z\\
 &\le(y'-y)\sup_{r\le u_j}p_{s,a}(r)\le C\epsilon_j(y'-y).
\end{align*}
This proves \eqref{sc:small-slope} with $d_m=C\epsilon_j$. 

Under \textup{(P)}, since $\rho=0$, by \eqref{sc:sum-gains} and $m^{1/4}\omega_m\to\infty$ from Lemma~\ref{sc:endpoints},
\[
 \frac{d_m\Lambda}{\omega_m}\le\frac{C\log^{2b+1}(em)}{m^{1/2}\omega_m}\le\frac{C\log^{2b+1}(em)}{m^{1/4}}\to0.
\]
Under \textup{(V)}, let $\varepsilon=(1-2\rho)/3>0$. By Lemma~\ref{sc:endpoints},
\[
 \log\prn{m_j^{1-\varepsilon}\epsilon_j}=-\varepsilon e^{j^2}+O(j^2)\longrightarrow-\infty,
 \qquad m_j^\varepsilon\omega_{m_j}\longrightarrow\infty.
\]
Hence, by \eqref{sc:sum-gains},
\begin{align*}
 \frac{d_m\Lambda}{\omega_m}&\le\frac{Cm_j^{2\rho}\epsilon_j\log^{2b+1}(em_j)}{\omega_{m_j}}\\
 &\le Cm_j^{2\rho-1+2\varepsilon}\log^{2b+1}(em_j)=\frac{C\log^{2b+1}(em_j)}{m_j^\varepsilon}\to0.
\end{align*}
Therefore in both cases, $d_m\Lambda\le0.1$ for all sufficiently large $j$.

To prove \eqref{sc:terminal-label}, suppose that $M_{T_1}<x_1+\omega_m$ and take any $i$ with $\theta^{(T_1)}(s,i)=M_{T_1}$.
If $\max_{L\le t<T_1}\theta^{(t)}(s,i)>x_1+2\omega_m$, then by \eqref{sc:last-crossing} with $z=x_1+2\omega_m$ and \eqref{sc:small-slope},
\begin{align*}
 \omega_m&<x_1+2\omega_m-M_{T_1}\\
 &\le 3m^{-3}+\Lambda\max_{L\le t<T_1}F_t(x_1+2\omega_m)\\
 &\le 3m^{-3}+d_m\Lambda\prn{x_1+2\omega_m+\gamma B\alpha_L}=o(\omega_m),
\end{align*}
a contradiction, where we used $F_t(-\gamma B\alpha_L)=0$ and $d_m\Lambda=o(\omega_m)$. Thus
\[
 \max_{L\le t\le T_1}\theta^{(t)}(s,i)\le x_1+2\omega_m.
\]
Since $x_2-x_1\ge32\omega_m$,
\[
 \min_{k\ne I}\theta^{(L)}(s,k)\ge x_2-m^{-3}>x_1+2\omega_m\ge\theta^{(L)}(s,i).
\]
Hence $i=I$, proving \eqref{sc:terminal-label}.
\end{proof}

\begin{proof}[Proof of Lemma~\ref{sc:displacement}]
By the definition, $F_{s,\btheta^{(t)}}=F_{s,{\btheta'}^{(t)}}=F_t$. For $L\le t<T_1$, since $\theta^{(t)}(v,h)={\theta'}^{(t)}(v,h)$ for every $h\in[m]$, by \eqref{gen:score} and \eqref{sc:scalar-update},
\begin{align*}
 \abs{\Delta_{t+1}-\Delta_t}&=\alpha_t\abs{X^{(t+1)}(s,I)-{X'}^{(t+1)}(s,I)}\\
 &=\frac{\alpha_t}{m}\sum_{h=1}^m\ind\brc{y_t\wedge y'_t\le r^{(t+1,s)}+\gamma\theta^{(t)}(v,h)<y_t\vee y'_t}.
\end{align*}
Since $I$ is $\gF_L$-measurable, both $y_t$ and $y'_t$ are $\gF_t$-measurable. Thus
\[
\E\brk{\abs{\Delta_{t+1}-\Delta_t}\mid\gF_t}=\alpha_t\abs{F_t(y_t)-F_t(y'_t)}.
\]
For $L\le t<T_1$, set
\[
 \mathcal B_t=\brc{|F_t(y_t)-F_t(y'_t)|\le d|\Delta_t|},
 \qquad
 Z_{t+1}=\ind_{\mathcal B_t}\frac{|\Delta_{t+1}-\Delta_t|}{|\Delta_t|}.
\]
We take $0/0=0$ since $\Delta_{t+1}=0$ whenever $\Delta_t=0$. As $\mathcal B_t\in\gF_t$,
\[
 \E[Z_{t+1}\mid\gF_t]=\ind_{\mathcal B_t}\alpha_t\frac{|F_t(y_t)-F_t(y'_t)|}{|\Delta_t|}\le d\alpha_t.
\]
On $\mathcal B_t$, the triangle inequality gives $|\Delta_{t+1}|\ge(1-Z_{t+1})|\Delta_t|$. Thus on $\bigcap_{t=L}^{T_1-1}\mathcal B_t$, if $\sum_{t=L}^{T_1-1} Z_{t+1}<1/2$, then
\begin{align*}
 |\Delta_{T_1}|&\ge|\Delta_L|\prod_{t=L}^{T_1-1}(1-Z_{t+1})\\
 &\ge|\Delta_L|\prn{1-\sum_{t=L}^{T_1-1}Z_{t+1}}\ge \frac12|\Delta_L|.
\end{align*}
By Markov's inequality, 
\[
 \PB\prn{\brc{|\Delta_{T_1}|<\tfrac12|\Delta_L|}
          \cap\bigcap_{t=L}^{T_1-1}\mathcal B_t}
 \le\PB\brc{\sum_{t=L}^{T_1-1}Z_{t+1}\ge\tfrac12}
 \le 2\sum_{t=L}^{T_1-1}\E Z_{t+1}\le 2d\Lambda,
\]
which completes the proof. 
\end{proof}

\subsection{Proofs of Lemmas~\ref{mk:propagation} and~\ref{mk:visits}}\label{app:markov-proof}
\begin{proof}[Proof of Lemma~\ref{mk:propagation}]
Take $r,h_0,g_0,n_0$ and $\lambda$ as in
Appendix~\ref{app:upper-proofs}. For $t_0=T$ the result follows
from $n=0$. If $\beta\ell>h_0$, then by \eqref{geo:box},
\[
 \pnorm{\btheta^{(T)}-\btheta_m}
 \le 2B\le \frac{2B}{\sqrt{h_0}}\mathcal R_p(\beta).
\]
If $D_{t_0}>r/2$ and $n<n_0$, then
\[
 \pnorm{\btheta^{(T)}-\btheta_m}
 \le 2B\le\frac{4B}{r}\lambda^{-n_0}D_{t_0}\lambda^n .
\]

For $t_0<T$, let $\mathcal E$ be the event of Lemma~\ref{win:score}
with $k=T$. On $\mathcal E$, suppose $\beta\ell\le h_0$ and
\eqref{mk:gainlower} holds. In the remaining cases, set
\[
 v=\begin{cases}
 t_0,&D_{t_0}\le r/2,\\
 t_{n_0},&D_{t_0}>r/2,\quad n\ge n_0 .
 \end{cases}
\]
For $v=t_0$, Lemma~\ref{win:fixed-radius}\textup{(ii)} gives
$\max_{v\le q\le T}D_q\le r$. For $v=t_{n_0}$, the first $n_0$
intervals satisfy \eqref{win:block-gains}. Hence by
Lemma~\ref{win:fixed-radius}\textup{(i)},
$\max_{v\le q\le T}D_q\le r/2<D_{t_0}$. In either case,
\[
 D_v\le D_{t_0},\qquad n_v(T)\ge n-n_0 .
\]
On $\mathcal E$, Lemma~\ref{win:vanishing} applies to every $v$
with $\max_{v\le q\le T}D_q\le r$. Thus, by
\eqref{win:local-width}, \eqref{win:local-bracket} and
$\pnorm{\bz}\le\min\brc{\snorm{\bz},m^{(1/2-1/p)_+}\ell_{m,2}(\bz)}$,
we obtain
\begin{align*}
 \pnorm{\btheta^{(T)}-\btheta_m}
 &\le 2D_v\lambda^{n_v(T)}+\pnorm{\bz^+-\bz^-}\\
 &\le 2\lambda^{-n_0}D_{t_0}\lambda^n+C\mathcal R_p(\beta).
\end{align*}
The conclusion follows since $\PB(\mathcal E)\ge1-\delta/4$ and
$n_0,\lambda$ depend only on the MDP and the policy.
\end{proof}

\begin{proof}[Proof of Lemma~\ref{mk:visits}]
Fix $s\in\gS$. For $y\in\gS$, let
\[
 h(y)=\E_y\brk{\inf\brc{q\ge0:S_q=s}},
 \qquad (P^\pi f)(y)=\sum_{z\in\gS}P^\pi(z\mid y)f(z)
\]
for any $f:\gS\to\RB$. By the Markov property,
\[
 (P^\pi h)(y)-h(y)=-1,\qquad y\ne s.
\]
Since $d^\pi$ is stationary,
\[
 0=\sum_{y\in\gS}d^\pi(y)\brk{(P^\pi h)(y)-h(y)}=d^\pi(s)\brk{(P^\pi h)(s)-h(s)}-1+d^\pi(s).
\]
Consequently,
\[
 (P^\pi h)(y)-h(y)=\frac{\ind\{y=s\}}{d^\pi(s)}-1,
 \qquad y\in\gS.
\]

Let $V_+=\mathsf H+h$ and $V_-=2\mathsf H-h$. By \eqref{mk:hitting}, $0\le h(y)\le\mathsf H-1$ and hence $\mathsf H\le V_\pm(y)\le2\mathsf H$. Thus
\begin{align*}
 1-\frac{(P^\pi V_+)(y)}{V_+(y)}&=\frac{1}{V_+(y)}-\frac{\ind\{y=s\}}{d^\pi(s)V_+(y)}\ge\frac1{\mathsf H}\prn{\frac12-\frac{\ind\{y=s\}}{d^\pi(s)}},\\
 1-\frac{(P^\pi V_-)(y)}{V_-(y)}&=\frac{\ind\{y=s\}}{d^\pi(s)V_-(y)}-\frac1{V_-(y)}\ge\frac1{\mathsf H}\prn{\frac{\ind\{y=s\}}{2d^\pi(s)}-1}.
\end{align*}

For $V\in\{V_+,V_-\}$, by the Markov property and $xe^{1-x}\le1$ for $x>0$,
\begin{align*}
 &\E\left[V(S_{q+1})\exp\prn{1-\frac{(P^\pi V)(S_q)}{V(S_q)}}\,\middle|\,\gF_q\right]\\
 =&(P^\pi V)(S_q)\exp\prn{1-\frac{(P^\pi V)(S_q)}{V(S_q)}}\le V(S_q).
\end{align*}
Iterating this inequality, for every $0\le l<t\le T$, we obtain
\begin{align*}
 &\E\exp\brc{\sum_{q=l}^{t-1}\prn{1-\frac{(P^\pi V)(S_q)}{V(S_q)}}}\\
 \le&\frac1{\mathsf H}\E\brk{V(S_t)\exp\brc{\sum_{q=l}^{t-1}\prn{1-\frac{(P^\pi V)(S_q)}{V(S_q)}}}}\\
 \le&\frac{\E V(S_l)}{\mathsf H}\le2.
\end{align*}
Taking $V=V_+$ and $V=V_-$, respectively, gives
\begin{align*}
 \E\exp\brk{\frac1{\mathsf H}\prn{\frac{t-l}{2}-\frac{N_t(s)-N_l(s)}{d^\pi(s)}}}&\le2,\\
 \E\exp\brk{\frac1{\mathsf H}\prn{\frac{N_t(s)-N_l(s)}{2d^\pi(s)}-(t-l)}}&\le2.
\end{align*}
By Markov's inequality,
\begin{align*}
 \PB\brc{N_t(s)-N_l(s)<d^\pi(s)\prn{\frac{t-l}{2}-9\mathsf H\ell}}&\le2e^{-9\ell},\\
 \PB\brc{N_t(s)-N_l(s)>d^\pi(s)\brk{2(t-l)+9\mathsf H\ell}}&\le2e^{-9\ell/2}.
\end{align*}
A union bound over $s,l,t$ gives \eqref{mk:countbounds} with probability at least
\[
 1-|\gS|T(T+1)\prn{e^{-9\ell}+e^{-9\ell/2}}\ge1-2|\gS|(T+1)^2e^{-2\ell}\ge1-\frac{\delta}{2},
\]
which completes the proof. 
\end{proof}

\section{Preliminary Technical Lemmas}\label{app:geometry-proof}\label{app:technical}
In this section, we suppose Assumption~\ref{setup:density} holds and present two technical lemmas for subsequent analysis. 
Let $F_s^\pi$ and $f_s^\pi$ be the CDF and density of $\eta^\pi(s)$, respectively, and let $H_{s,m}=F_{\eta_m(s)}$. By the definition of the Bellman operator, for every $\bz\in\RB^{\gS\times[m]}$,
\[
 F_{s,\bz}(y)=\frac1m\sum_{a,s^\prime}\pi(a\mid s)P(s^\prime\mid s,a)\sum_{j=1}^m F_{s,a}(y-\gamma z(s^\prime,j)).
\]
The same formula with $p_{s,a}$ in place of $F_{s,a}$ gives $f_{s,\bz}$.
\begin{lemma}\label{geo:basic}
For every $m\ge1$, $i<m$, $s\in\gS$, we have
\begin{align}
 \norm{F_{s,\btheta_m}-F_s^\pi}_\infty+\norm{H_{s,m}-F_s^\pi}_\infty&\le \frac{C}{m},\label{geo:CDFapprox}\\
 \theta_m(s,i+1)-\theta_m(s,i)&\ge \frac{1}{C_0m}.\label{geo:gaps}
\end{align}
Moreover,
\begin{equation}\label{geo:quadratic-tail}
 \max_s\max\brc{F_s^\pi(x),1-F_s^\pi(B-x)}\le C x^2,\qquad x>0 .
\end{equation}
In the two upper bounds, the constant $C>0$ only depends on the MDP and the policy and is independent of $m$.
\end{lemma}

\begin{proof}
For every $s\in\gS$, take $Z_{m,s}\sim\eta_m(s)$ and $Z_s\sim\eta^\pi(s)$. For every $y$, we have
\begin{align*}
    &\abs{F_{s,\btheta_m}(y)-F_s^\pi(y)}\\
    \leq&\sum_{a,s^\prime}\pi(a\mid s)P(s^\prime\mid s,a)\abs{\EB F_{s,a}(y-\gamma Z_{m,s^\prime})-\EB F_{s,a}(y-\gamma Z_{s^\prime})}\\
    \leq&\sum_{a,s^\prime}\pi(a\mid s)P(s^\prime\mid s,a)C_0\gamma W_1(\eta_m(s^\prime),\eta^\pi(s^\prime))\\
    \leq&C_0\gamma\Wbar_1(\bm\eta_m,\bm\eta^\pi)\leq\frac{C_0\gamma }{2m(1-\gamma)^2}
\end{align*}
where the second inequality follows from the $C_0$-Lipschitz continuity of $F_{s,a}$ and the last inequality follows from \citet[Proposition~19]{rowland2024}.

For any $\mu\in\sP$, by the definition of $\Pi_m$,
\[
 F_{\Pi_m\mu}(y)=\frac1m\abs{\{i:\tau_i\le F_\mu(y)\}}=\frac1m\left\lfloor mF_\mu(y)+\frac12\right\rfloor.
\]
Hence $\|F_{\Pi_m\mu}-F_\mu\|_\infty\le(2m)^{-1}$. Since $\Beta_m=\bPi_m\gT^\pi\Beta_m$, we have $\|H_{s,m}-F_{s,\btheta_m}\|_\infty\le(2m)^{-1}$. Together with the preceding bound, this proves \eqref{geo:CDFapprox}.

By the $C_0$-Lipschitz continuity of $F_{s,\btheta_m}$, we have
\[
\tau_{i+1}-\tau_i\leq C_0\prn{\theta_m(s,i+1)-\theta_m(s,i)}, 
\]
which proves \eqref{geo:gaps}.

Finally, by the distributional Bellman equation, for any $x\in[0,B]$,
\[
 f_s^\pi(x)=\sum_{a,s^\prime }\pi(a\mid s)P(s^\prime \mid s,a)\int_0^B p_{s,a}(x-\gamma y)f_{s^\prime }^\pi(y)\rd y.
\]
By \citet[Proposition~2.2]{statistical}, we know that $|f^\pi_{s^\prime}|\leq C_0$ and thus
\begin{align}
 f_s^\pi(x)&\le C_0^2\int_0^B\ind\{0\le x-\gamma y\le 1\}\rd y
 \notag\\
 &= C_0^2\left|\left[0,\frac{x}{\gamma}\right]\cap\left[\frac{x-1}{\gamma},B\right]\right|
 \notag\\
 &\le \frac{C_0^2}{\gamma}\min\{x,B-x\}.
 \label{geo:linear-density}
\end{align}
Integrating the above inequality gives \eqref{geo:quadratic-tail}.
\end{proof}



The following lemma establishes a lower bound on the increments of $F_{s,\bz}$ around its quantiles and a local contraction property of $\bPhi_m$.
\begin{lemma}\label{geo:secant}
Suppose that condition (V) of Assumption~\ref{setup:alternative} holds. There exist constants $r,c,C>0$ depending only on the MDP and the policy and independent of $m$ such that the following holds. For every $m\ge1$ and $s\in\gS$, there exist continuous functions $c_i(s,\cdot)$ on $\gB_r\coloneqq\{\bz:\|\bz-\btheta_m\|_\infty\le r\}$ such that
\[
 c_i(s,\bz)\ge cw_i,\qquad \frac1m\sum_{i=1}^m\frac1{c_i(s,\bz)}\le C,
\]
and for every $|v|\leq r$, $i\in[m]$,
\begin{equation}\label{geo:secant-bound}
 |F_{s,\bz}(q_i+v)-\tau_i|\ge\min\brc{c_i(s,\bz)|v|,\frac{w_i}{2}},
\end{equation}
where $q_i=[\bPhi_m(\bz)](s,i)$. Moreover, for all sufficiently large $m$ and every $\bz\in\gB_r$,
\begin{equation}\label{geo:p-contraction}
 \ell_{m,2}\prn{\bPhi_m(\bz)-\btheta_m}\le\sqrt{\gamma}\,\ell_{m,2}\prn{\bz-\btheta_m}.
\end{equation}
\end{lemma}

\begin{proof}
Fix $s$ and write $F=F_{s,\bz}$ and $f=f_{s,\bz}$. We first show that, for all sufficiently large $m$ and every $x\in\RB$, we have $f(x)\ge cF(x)(1-F(x))$, where $c$ only depends on the MDP and the policy. Fix $\zeta>0$ such that $\gamma(1+\zeta)<1$ and set
\[
 b_0=\frac12\min\left\{\kappa,\frac B2,\frac{\zeta}{8C_0}\right\}.
\]
Denote $u=(1-\gamma)b_0/4$ and take $0<r\le u$. Since $-r\le z(s^\prime,j)\le B+r$,
\begin{align*}
 x-\gamma z(s^\prime,j)&\le b_0+\gamma r<\kappa,&&x\le b_0,\\
 x-\gamma z(s^\prime,j)&\ge 1-b_0-\gamma r>1-\kappa,&&x\ge B-b_0.
\end{align*}
By the monotonicity in (V),
\begin{align*}
 F(x)&=\int_{-\gamma r}^x f(t)\rd t\le (b_0+\gamma r)f(x),&&-\gamma r\le x\le b_0,\\
 1-F(x)&=\int_x^{B+\gamma r} f(t)\rd t\le (b_0+\gamma r)f(x),&&B-b_0\le x\le B+\gamma r.
\end{align*}

Let $D=[b_0,B-b_0]$. For $x\in D$, if $|\theta_m(s^\prime,j)-x|\le u$, then $|z(s^\prime,j)-x|\le 2u$ and
\[
 2u\le (1-\gamma)x-2\gamma u\le x-\gamma z(s^\prime ,j)\le (1-\gamma)x+2\gamma u\le 1-2u.
\]
By Assumption~\ref{setup:density} and \eqref{geo:CDFapprox},
\begin{align*}
 f(x)
 &\ge c\min_{s^\prime }\frac1m\sum_{j=1}^m\ind\{|\theta_m(s^\prime,j)-x|\le u\}\\
 &\ge c\min_{s^\prime }\brc{H_{s^\prime ,m}(x+u)-H_{s^\prime ,m}(x-u)}\\
 &\ge c\min_{s^\prime }\int_{x-u}^{x+u} f_{s^\prime }^\pi(y)\,\rd y-\frac{C}{m}\\
 &\ge 2cu\min_{s^\prime }\min_{y\in[b_0-u,B-b_0+u]}f_{s^\prime }^\pi(y)-\frac{C}{m}.
\end{align*}
By \citet[Proposition~2.2]{statistical}, $\min_{y\in[b_0-u,B-b_0+u]}f_{s}^\pi(y)>0$ for every $s$. Thus, there exists $c_D>0$ such that for all $m>M$, $\inf_{x\in D} f(x)\ge c_D$, where $M$ only depends on the MDP including the policy. Combining the three parts gives $f(x)\ge cF(x)(1-F(x))$ for every $x\in\RB$.

Write $c_i=c_i(s,\bz)$. For $m>M$, set
\[
 c_i=\min\left\{c_D,f\left(F^{-1}\left(\frac{\tau_i}{2}\right)\right),f\left(F^{-1}\left(\frac{1+\tau_i}{2}\right)\right)\right\}.
\]
Since $f\ge cF(1-F)$, for every $t\in[\tau_i/2,(1+\tau_i)/2]$, we have
\[
 f(F^{-1}(t))\ge ct(1-t)\ge\frac c4w_i.
\]
Thus $c_i\ge cw_i$.
By the  $\gamma$-contraction property of $\gT^\pi$ under $\Wbar_\infty$, for every $t\in(0,1)$,
\[
 \abs{F_{s,\bz}^{-1}(t)-F_{s,\bz^\prime}^{-1}(t)}\le\gamma\snorm{\bz-\bz^\prime}.
\]
Hence $c_i$ is continuous in $\bz$ by the joint continuity of $(\bz,x)\mapsto f_{s,\bz}(x)$. If $|F(q_i+v)-\tau_i|\le w_i/2$, then for every $x$ between $q_i$ and $q_i+v$,
\[
 \frac{\tau_i}{2}\le\tau_i-\frac{w_i}{2}\le F(x)\le\tau_i+\frac{w_i}{2}\le\frac{1+\tau_i}{2}.
\]
By the monotonicity of $f$ on each tail and $\inf_D f\ge c_D$, $f(x)\ge c_i$. Thus $|F(q_i+v)-\tau_i|\ge c_i|v|$, which proves \eqref{geo:secant-bound}.

To bound the average of $1/c_i$, fix $n\ge1$ and let $y_j=F^{-1}((2j-1)/(2n))$ for $j\in[n]$. Let $x_0=-\gamma r$, $x_n=B+\gamma r$ and $x_j=F^{-1}(j/n)$ for $1\le j<n$. Since $f$ is monotone on each tail,
\begin{align*}
 \frac1{2n}&=\int_{x_{j-1}}^{y_j}f(x)\,\rd x\le (y_j-x_{j-1})f(y_j),&&y_j<b_0,\\
 \frac1{2n}&=\int_{y_j}^{x_j}f(x)\,\rd x\le (x_j-y_j)f(y_j),&&y_j>B-b_0.
\end{align*}
Consequently,
\begin{equation}\label{geo:tail-sum}
 \frac1n\sum_{j:y_j\notin D}\frac1{f(y_j)}\le 2\left[\sum_{j:y_j<b_0}(y_j-x_{j-1})+\sum_{j:y_j>B-b_0}(x_j-y_j)\right]\le 4(b_0+\gamma r).
\end{equation}
For $n=2m$, we have $F(y_i)=\tau_i/2$ and $F(y_{m+i})=(1+\tau_i)/2$. Hence
\begin{align*}
 \frac1m\sum_{i=1}^m\frac1{c_i}&=\frac1m\sum_{i=1}^m\max\brc{\frac1{c_D},\frac1{f(y_i)},\frac1{f(y_{m+i})}}\\
 &\le\frac1{c_D}+\frac1m\sum_{j=1}^{2m}\frac1{f(y_j)}\\
 &\le\frac1{c_D}+\frac2{c_D}+\frac1m\sum_{j:y_j\notin D}\frac1{f(y_j)}\\
 &\le\frac3{c_D}+8(b_0+\gamma r).
\end{align*}
For $m\leq M$, by~\citet[Lemma~A.2]{statistical}, $f_{s,\btheta_m}(\theta_m(s,i))>0$. By continuity of $\bPhi_m$ and $(\bz,x)\mapsto f_{s,\bz}(x)$, we may decrease $r$ so that $\inf_{|v|\le r} f(q_i+v)\ge c>0$ for all such $m,s,i$. Taking $c_i=c$ gives both bounds.

We next prove \eqref{geo:p-contraction}. Fix $\bz_0$ with $\|\bz_0-\btheta_m\|_\infty\le r$ and let $\bz=t\bz_0+(1-t)\btheta_m$, $0\le t\le1$. Since $f(q_i)>0$, implicit differentiation of $F(q_i)=\tau_i$ gives
\[
 \dot q_i=\gamma\sum_{a,s^\prime }\pi(a\mid s)P(s^\prime \mid s,a)\frac1m\sum_{j=1}^m\frac{p_{s,a}(q_i-\gamma z(s^\prime ,j))}{f(q_i)}\dot z(s^\prime ,j).
\]
For $a\in\gA$ and $b\in\RB$, write $g_{a,b}(x)=p_{s,a}(x-b)/f(x)$ whenever $f(x)>0$. By the definition of $f$,
\[
 \sum_{a,s^\prime ,j}\frac{\pi(a\mid s)P(s^\prime \mid s,a)}{m}g_{a,\gamma z(s^\prime ,j)}(q_i)=1.
\]
Applying Jensen's inequality and summing over $i$ gives
\begin{align*}
 \frac1m\sum_i|\dot q_i|^2&\le \gamma^2\sum_{a,s^\prime ,j}\frac{\pi(a\mid s)P(s^\prime \mid s,a)}{m}|\dot z(s^\prime ,j)|^2\left[\frac1m\sum_i g_{a,\gamma z(s^\prime ,j)}(q_i)\right]\\
 &\le \gamma^2\ell_{m,2}(\dot{\bz})^2\sup_{a,b}\frac1m\sum_i g_{a,b}(q_i).
\end{align*}
We claim that, for all sufficiently large $m$,
\begin{equation}\label{geo:column}
 \sup_{a,b}\frac1m\sum_i g_{a,b}(q_i)\le 1+\zeta.
\end{equation}

Take $n=m$ above, so that $y_i=q_i$, and write $I_i=[x_{i-1},x_i]$. Moreover, we define
\[
 \omega(\delta)\coloneqq\max_{s,a}\sup_{|x-y|\le\delta}|p_{s,a}(x)-p_{s,a}(y)|,
\]
which tends to $0$ as $\delta\downarrow0$. Then for $x,y\in D$, we have
\begin{align*}
 |g_{a,b}(x)-g_{a,b}(y)|&\le \frac{|p_{s,a}(x-b)-p_{s,a}(y-b)|}{c}+\frac{C_0}{c^2}|f(x)-f(y)|\\
 &\le C\omega(|x-y|).
\end{align*}
Moreover, for $I_i\subseteq D$ and $x\in I_i$, $|q_i-x|\leq (cm)^{-1}$. It follows that
\begin{align*}
 \left|\frac{g_{a,b}(q_i)}{m}-\int_{I_i}p_{s,a}(x-b)\,\rd x\right|&=\left|\int_{I_i}\bigl[g_{a,b}(q_i)-g_{a,b}(x)\bigr]\,\rd F(x)\right|\\
 &\le \frac1m\sup_{x\in I_i}|g_{a,b}(q_i)-g_{a,b}(x)|\\
 &\le \frac{C}{m}\omega\left(\frac1{cm}\right).
\end{align*}
The $I_i$'s have disjoint interiors, so $|\{i:q_i\in D,\ I_i\not\subseteq D\}|\le 2$. Using $g_{a,b}\le C_0/c$ on $D$, we obtain
\begin{align*}
 \frac1m\sum_{i:q_i\in D}g_{a,b}(q_i)&\le \int_D p_{s,a}(x-b)\rd x+C\omega\left(\frac1{cm}\right)+\frac{2C_0}{cm}\\
 &\le 1+\frac{\zeta}{2}
\end{align*}
for all sufficiently large $m$.

For $q_i\notin D$, applying \eqref{geo:tail-sum} with $n=m$ gives
\[
 \frac1m\sum_{i:q_i\notin D}g_{a,b}(q_i)\le \frac{C_0}{m}\sum_{i:q_i\notin D}\frac1{f(q_i)}\le 4C_0(b_0+\gamma r)<\frac{\zeta}{2}.
\]
This proves \eqref{geo:column}. By Jensen's inequality and $\dot{\bz}=\bz_0-\btheta_m$,
\begin{align*}
 \frac1m\sum_i\abs{[\bPhi_m(\bz_0)](s,i)-\theta_m(s,i)}^2&=\frac1m\sum_i\left|\int_0^1\dot q_i(t)\rd t\right|^2\\
 &\le\int_0^1\frac1m\sum_i|\dot q_i(t)|^2\rd t\\
 &\le\gamma^2(1+\zeta)\ell_{m,2}(\bz_0-\btheta_m)^2.
\end{align*}
Taking the maximum over $s$ and using $\gamma(1+\zeta)<1$ proves \eqref{geo:p-contraction}.
\end{proof}

\section{Technical Lemmas for Appendix~\ref{app:upper-proofs}}\label{app:score-proof}

Throughout this appendix, fix deterministic integers $0\le t_0<k\le T$. Write $\be_q=\btheta^{(q)}-\btheta_m$ and let $D_q,\ell$ be as in Lemma~\ref{win:entry}. With $I_q(s)$, $\beta_q(s)$ and $G_{l,t}(s)$ as in Appendix~\ref{app:upper-proofs}, we have
\[
 \beta_q(s)\le\beta\coloneqq\max_{s^\prime\in\gS}\beta_{t_0}(s^\prime)\le a(0),\qquad t_0\le q<k .
\]
For fixed $s\in\gS$, write
\[
 (r_q,s_q^\prime)=
 \begin{cases}
 (r^{(q+1,s)},s^{\prime(q+1,s)}),&\text{synchronous sampling},\\
 (R_q,S_{q+1}),&\text{Markovian sampling}.
 \end{cases}
\]
Let $(R,S^\prime)$ be an independent sample from $\sum_a\pi(a\mid s)Q_{s,a}$. We use $\E_s$ and $\PB_s$ for expectation and probability with respect to this sample.

\subsection{Score Concentration and a Deterministic Contraction Lemma}\label{app:concentration}
The following lemma establishes a uniform concentration bound for the scores defined below and uses it to control the change in each coordinate of the QTD iterates over a time interval.

\begin{lemma}\label{win:score}
For $\bz\in\RB^{\gS\times[m]}$, $y\in\RB$ and $K\in[m]$, let
\[
 Y^K(r,s^\prime)=\frac1m\sum_{j=1}^K\ind\{r+\gamma z(s^\prime,j)<y\},
 \qquad M=\frac Km,\qquad \mu=\E_s Y^K(R,S^\prime).
\]
In particular, $\E_sY^m(R,S^\prime)=F_{s,\bz}(y)$. There exists an event $\mathcal E\in\gF_k$ with $\PB(\mathcal E\mid\gF_{t_0})\ge1-\delta/4$ on which, for all such $\bz,y,K$, every $s\in\gS$ and all $t_0\le l<t\le k$,
\begin{equation}\label{win:uniform-score}
 \abs{\sum_{q=l}^{t-1}I_q(s)\beta_q(s)\brk{Y^K(r_q,s_q^\prime)-\mu}}\le C\brc{\sqrt{M\mu(1-\mu)\beta\ell G_{l,t}(s)}+M\beta\ell}.
\end{equation}
For $i\in[m]$ and $\sigma\in\{-1,1\}$, set
\[
 g=\sigma(\mu-\tau_i),\qquad \tau_*=\frac{\mu+\tau_i}{2},
 \qquad w_*=\tau_*(1-\tau_*).
\]
If $g>0$ and
\begin{equation}\label{win:comparison}
 \sigma X^{(q+1)}(s,i)\ge\sigma Y^K(r_q,s_q^\prime)-\frac g4,
 \qquad l\le q<t,\quad I_q(s)=1,
\end{equation}
then on $\mathcal E$,
\begin{equation}\label{win:score-bound}
 \sigma\brk{e_t(s,i)-e_l(s,i)}\le-\frac{g}{8w_*}G_{l,t}(s)+\frac{CM\beta\ell}{g}.
\end{equation}
\end{lemma}

\begin{proof}
Fix $s\in\gS$ and an indicator function $U$ on $[0,1]\times\gS$. Write $p_s(U)=\E_s U(R,S^\prime)$ and let
\[
 \xi_{q+1}=\frac{I_q(s)\beta_q(s)}{\beta}\brk{U(r_q,s_q^\prime)-p_s(U)},\qquad t_0\le q<k .
\]
Since $\beta$ is $\gF_{t_0}$-measurable and $I_q(s)$ and $\beta_q(s)$ are $\gF_q$-measurable, it is easy to verify that $\E[\xi_{q+1}\mid\gF_q]=0$ and $|\xi_{q+1}|\le1$. For $t_0\le l<t\le k$, write $Z_{l,t}^{(s)}(U)=\beta\sum_{q=l}^{t-1}\xi_{q+1}$.
Then
\[
 \sum_{q=l}^{t-1}\E[\xi_{q+1}^2\mid\gF_q]=p_s(U)(1-p_s(U))\sum_{q=l}^{t-1}\frac{I_q(s)\beta_q(s)^2}{\beta^2}\le p_s(U)\frac{G_{l,t}(s)}{\beta}.
\]
For each fixed $n\in[T]$, apply Freedman's inequality conditionally on $\gF_{t_0}$ and we have
\[
 \PB\left\{\abs{Z_{l,t}^{(s)}(U)}>C\beta\prn{\sqrt{np_s(U)\ell}+\ell},\ G_{l,t}(s)\le n\beta\,\middle|\,\gF_{t_0}\right\}\le 2e^{-8\ell}.
\]
Taking a union bound over $n\in[T]$ and then setting $n=1\vee\lceil G_{l,t}(s)/\beta\rceil$, we obtain
\begin{equation}\label{win:threshold}
 \abs{Z_{l,t}^{(s)}(U)}\le C\brk{\sqrt{p_s(U)\beta\ell G_{l,t}(s)}+\beta\ell}
\end{equation}
with conditional probability at least $1-2Te^{-8\ell}$ given $\gF_{t_0}$.

For $s^\prime\in\gS$ and $x\in\RB\cup\{-\infty,+\infty\}$, define
\[
 U_{s^\prime,x}^{(1)}(R,S^\prime)=\ind\{S^\prime=s^\prime,R<x\},\qquad
 U_{s^\prime,x}^{(2)}(R,S^\prime)=\ind\{S^\prime=s^\prime,R\ge x\}.
\]
Since each reward law has a density, for each $s\in\gS$ we can choose
\[
 -\infty=x_{-1}^{(s)}<x_0^{(s)}=0<\cdots<x_T^{(s)}=1<x_{T+1}^{(s)}=+\infty
\]
such that $\PB_s(R<x_j^{(s)})=j/T$ for $0\le j\le T$. Let $\mathcal E\in\gF_k$ be the event that \eqref{win:threshold} holds for all $s,s^\prime\in\gS$, $t_0\le l<t\le k$ and
\[
 U\in\brc{U_{s^\prime,x_j^{(s)}}^{(1)},U_{s^\prime,x_j^{(s)}}^{(2)}:-1\le j\le T+1}.
\]
By a union bound,
\[
 \PB(\mathcal E^c\mid\gF_{t_0})\le 4|\gS|^2(T+1)^2T(T+3)e^{-8\ell}\le\frac\delta4 .
\]

We work on $\gE$ for the remainder of the proof. Fix $s,s^\prime,l,t$ and write $Z=Z_{l,t}^{(s)}$, $G=G_{l,t}(s)$ and $x_j=x_j^{(s)}$. For $x\in\RB$ with $x_j\le x<x_{j+1}$, we have
\[
 U_{s^\prime,x_j}^{(1)}\le U_{s^\prime,x}^{(1)}\le U_{s^\prime,x_{j+1}}^{(1)},\qquad
 U_{s^\prime,x_{j+1}}^{(2)}\le U_{s^\prime,x}^{(2)}\le U_{s^\prime,x_j}^{(2)}.
\]
Writing either inequality as $U_-\le U\le U_+$, we obtain 
\[
 p_s(U_+)-p_s(U_-)\le\frac1T,\qquad
 Z(U_-)-\frac GT\le Z(U)\le Z(U_+)+\frac GT .
\]
Therefore, by \eqref{win:threshold} and $G/T\le\beta$, 
\begin{align*}
 \abs{Z(U)}&\le\max\{\abs{Z(U_-)},\abs{Z(U_+)}\}+\frac GT\\
 &\le C\brk{\sqrt{\prn{p_s(U)+\frac1T}\beta\ell G}+\beta\ell}+\frac GT\\
 &\le C^\prime\brk{\sqrt{p_s(U)\beta\ell G}+\beta\ell}.
\end{align*}
Thus \eqref{win:threshold} holds for every $x\in\RB$.

Fix $\bz,y,K$ as in the statement of the lemma. For $s^\prime\in\gS$ and $1\le j\le K$, write
\[
 p_{s^\prime, j}=\PB_s\brc{S^\prime=s^\prime,R<y-\gamma z(s^\prime,j)}.
\]
Since
\[
 Y^K(R,S^\prime)=\frac1m\sum_{s^\prime}\sum_{j=1}^KU_{s^\prime,y-\gamma z(s^\prime,j)}^{(1)}(R,S^\prime),
 \qquad
 \sum_{s^\prime}\sum_{j=1}^K p_{s^\prime, j}=m\mu,
\]
by \eqref{win:threshold} and the Cauchy--Schwarz inequality,
\begin{align*}
 &\abs{\sum_{q=l}^{t-1}I_q(s)\beta_q(s)\brk{Y^K(r_q,s_q^\prime)-\mu}}\\
 \leq&\frac Cm\sum_{s^\prime}\sum_{j=1}^K\prn{\sqrt{p_{s^\prime j}\beta\ell G_{l,t}(s)}+\beta\ell}\\
 \leq&C\brk{\sqrt{|\gS|M\mu\beta\ell G_{l,t}(s)}+|\gS|M\beta\ell}.
\end{align*}
Applying the same argument to
\[
 M-Y^K(R,S^\prime)=\frac1m\sum_{s^\prime}\sum_{j=1}^KU_{s^\prime,y-\gamma z(s^\prime,j)}^{(2)}(R,S^\prime)
\]
gives the same bound with $\mu$ replaced by $M-\mu$. Since $\min\{\mu,M-\mu\}\le2\mu(1-\mu)$, this proves \eqref{win:uniform-score}.

Suppose $g>0$ and \eqref{win:comparison} holds. For $0\le X\le1$, $(z-X)/[z(1-z)]$ is increasing in $z\in(0,1)$. Since $\sigma(\tau_*-\tau_i)=g/2$, at each update of $s$ in $[l,t)$,
\begin{align*}
 \frac{\sigma\brk{\tau_i-X^{(q+1)}(s,i)}}{w_i}&\le\frac{\sigma\brk{\tau_*-X^{(q+1)}(s,i)}}{w_*}\\
 &\le\frac{\sigma\brk{\tau_*-Y^K(r_q,s_q^\prime)}+g/4}{w_*}\\
 &=\frac{\sigma\brk{\mu-Y^K(r_q,s_q^\prime)}-g/4}{w_*}.
\end{align*}
Moreover, it is easy to check that
\[
 w_*\ge\frac12\min\{\tau_*,1-\tau_*\}\ge\frac g4,\qquad
 w_*\ge\frac12\brk{w_i+\mu(1-\mu)}. 
\]
Writing $G=G_{l,t}(s)$, by \eqref{win:uniform-score},
\begin{align*}
 \sigma\brk{e_t(s,i)-e_l(s,i)}&\le-\frac{gG}{4w_*}+\frac{\sigma}{w_*}\sum_{q=l}^{t-1}I_q(s)\beta_q(s)\brk{\mu-Y^K(r_q,s_q^\prime)}\\
 &\le-\frac{gG}{4w_*}+\frac{C}{w_*}\prn{\sqrt{Mw_*\beta\ell G}+M\beta\ell}\\
 &\le-\frac{gG}{8w_*}+\frac{CM\beta\ell}{g},
\end{align*}
where the last inequality follows from $w_*\ge g/4$ and
\[
 C\sqrt{Mw_*\beta\ell G}
 \le\frac{gG}{8}+\frac{C^\prime Mw_*\beta\ell}{g}.
\]
This proves \eqref{win:score-bound}.
\end{proof}

Set
\[
 \eta=\frac{1-\gamma}{12},\qquad \nu=\frac{1+\gamma}{2},
 \qquad \lambda=(1+\eta)^{-1}.
\]
The following lemma establishes an upper bound on the last term of a sequence, given bounds on its one-step increments and on its cumulative change over intervals on which the sequence remains above a threshold.

\begin{lemma}\label{win:shell}
Fix $s\in\gS$, $t_0\le v<t\le k$ and $\varrho>0$. Let $(u_q)_{q=v}^t$ be a sequence of real numbers. Suppose that $u_{q+1}-u_q\le J$ for $v\le q<t$ and that
\begin{equation}\label{win:shell-hypothesis}
 u_t-u_l\le-c_1\varrho G_{l,t}(s)+E,\qquad
 v\le l<t,\quad\min_{l\le q<t}u_q\ge\nu\varrho ,
\end{equation}
where $J,E\ge0$ and $c_1>0$. Then
\[
 u_t\le\max\brc{\nu\varrho+J,\ u_v-c_1\varrho G_{v,t}(s)}+E .
\]
In particular, if $u_v\le(1+\eta)\varrho$ and either $u_v\le(1+\eta)\varrho/2$ or $c_1G_{v,t}(s)\ge1$, then
\begin{equation}\label{win:attainment}
 u_t\le(1-5\eta)\varrho+J+E .
\end{equation}
\end{lemma}

\begin{proof}
If $\min_{v\le q<t}u_q\ge\nu\varrho$, take $l=v$ in \eqref{win:shell-hypothesis}. Otherwise, let $q_0=\max\{v\le q<t:u_q<\nu\varrho\}$. Then
\[
 u_{q_0+1}\le u_{q_0}+J\le\nu\varrho+J.
\]
If $q_0+1<t$, we have $\min_{q_0+1\le q<t}u_q\ge\nu\varrho$. Taking $l=q_0+1$ in \eqref{win:shell-hypothesis} gives $u_t-u_{q_0+1}\le E$. The first bound follows since $E\ge0$. For \eqref{win:attainment}, use $\max\{\nu,(1+\eta)/2,\eta\}\le1-5\eta$.
\end{proof}

\subsection{Entrance into and Stability of a Neighborhood}\label{app:fixed-radius}
For $g_0>0$ and integers $t_0\le v\le t\le k$, let $n_v(t)$ be the largest $n\ge0$ for which there exist $v=v_0<\cdots<v_n\le t$ satisfying
\begin{equation}\label{win:block-gains}
 \min_{s\in\gS}G_{v_{j-1},v_j}(s)\ge g_0,\qquad 1\le j\le n .
\end{equation}
Write $d_{v,t}=2D_v\lambda^{n_v(t)}$. For $v<t$, take a sequence attaining $n=n_v(t)$ and put $v^\prime=v_{n-1}$ if $n\ge1$ and $v^\prime=v$ otherwise. Since $n_v(q)\ge n-1$ for $v^\prime\le q\le t$, we have
\begin{equation}\label{win:last-block}
 d_{v,q}\le(1+\eta)d_{v,t},\quad v^\prime\le q\le t,\qquad
 \begin{cases}
 \min_s G_{v^\prime,t}(s)\ge g_0,& n\ge1,\\
 D_{v^\prime}=d_{v,t}/2,& n=0 .
 \end{cases}
\end{equation}
The following lemma gives sufficient conditions for the iterates to enter and remain in a neighborhood of $\btheta_m$.

\begin{lemma}\label{win:fixed-radius}
For every sufficiently small $r>0$, there exist $h_0,g_0>0$ and an integer $n_0\ge1$, depending only on $r$, the MDP and the policy, such that on the event $\mathcal E$ of Lemma~\ref{win:score}, if $\beta\ell\le h_0$, then
\begin{enumerate}[label=\textup{(\roman*)}]
 \item $D_q\le r/2$ for every $t_0\le q\le k$ with $n_{t_0}(q)\ge n_0$.
 \item If $D_{t_0}\le r/2$, then $D_q\le r$ for all $t_0\le q\le k$.
\end{enumerate}
\end{lemma}

\begin{proof}
Write $\Delta_i(1)=1-\tau_i$ and $\Delta_i(-1)=\tau_i$. By the update formula in Appendix~\ref{app:upper-proofs},
\begin{equation}\label{win:signed-jump}
 \sigma\brk{e_{q+1}(s,i)-e_q(s,i)}\le\frac{\beta}{\Delta_i(\sigma)},\qquad \sigma\in\{-1,1\}.
\end{equation}
For an integer $0\le b<m/2$, let
\[
 D_q^{(b)}=\max_{\substack{s\in\gS,\,i\in[m],\,\sigma\in\{-1,1\}\\ \Delta_i(\sigma)>b/m}}\sigma e_q(s,i), 
\]
and set $L=4(\eta r)^{-1}$, $b_*=\abs{\brc{i:\tau_i<L\beta}}$. In particular, $D_q^{(0)}=D_q$. Fix $b\in\{b_*,0\}$ and $t_0\le v\le t\le k$.
We first show that on $\mathcal E\cap\{\beta\ell\le h_0\}$, the bound
\begin{equation}\label{win:jump-condition}
 \sigma\brk{e_{q+1}(s,i)-e_q(s,i)}\le\frac{\eta r}{4},\qquad
 v\le q<t,\quad s\in\gS,\quad \Delta_i(\sigma)>\frac bm,
\end{equation}
implies
\begin{equation}\label{win:fixed-bracket}
 D_q^{(b)}\le\max\brc{\frac r2,d_{v,q}},\qquad v\le q\le t .
\end{equation}

Let
\[
 \xi=\min\left\{r^2,\frac14,
 \inf_{\substack{m\ge1,\,s\in\gS,\,i\in[m]\\|w|=\eta r,\,\theta_m(s,i)+w\in[0,B]}}\abs{F_{s,\btheta_m}(\theta_m(s,i)+w)-\tau_i}\right\}.
\]
For $|w|=\eta r$ and $\theta_m(s,i)+w\in[0,B]$, \eqref{geo:CDFapprox} and $F_{s,\btheta_m}(\theta_m(s,i))=\tau_i$ give
\begin{align*}
 &\abs{F_{s,\btheta_m}(\theta_m(s,i)+w)-\tau_i}\\
 \ge&\abs{F_s^\pi(\theta_m(s,i)+w)-F_s^\pi(\theta_m(s,i))}-\frac{2C}{m}\\
 \ge&\min_{s^\prime\in\gS}\min_{0\le y\le B-\eta r}\brc{F_{s^\prime}^\pi(y+\eta r)-F_{s^\prime}^\pi(y)}-\frac{2C}{m}\\
 \ge& c_r>0
\end{align*}
for all sufficiently large $m$, since each $F_{s^\prime}^\pi$ is continuous and strictly increasing on $[0,B]$ by \citet[Proposition~2.2]{statistical}.
For the finitely many remaining $m$, by
\citet[Lemma~B.1]{statistical},
\[
 \abs{F_{s,\btheta_m}(\theta_m(s,i)+w)-\tau_i}\ge cw_i\eta r>0.
\]
Thus $\xi>0$.

With $C$ as in \eqref{win:score-bound}, take $g_0$ sufficiently large and $h_0$ sufficiently small that
\[
 \frac{2B}{g_0}\le\min\brc{\frac{\xi}{2},\frac{1}{2L+1}},
 \qquad 2Lh_0\le\frac{\xi}{4},\qquad \frac{Ch_0}{\xi}\le\frac{\eta r}{4}.
\]
For the remainder of the proof, we work on the event $\mathcal E\cap\{\beta\ell\le h_0\}$, where $\gE$ is defined in Lemma~\ref{win:score}. Since $\tau_i\ge i/(2m)$ and $2m\beta\le1$, we have
\[
 b_*\le 2mL\beta\le L,\qquad \frac bm\le\frac{b_*}m\le 2Lh_0\le\frac{\xi}{4}.
\]
Suppose \eqref{win:jump-condition} holds and \eqref{win:fixed-bracket} fails. Let
\[
 t_*=\min\brc{q\in[v,t]:D_q^{(b)}>\max\brc{\frac r2,d_{v,q}}} .
\]
Since $d_{v,v}=2D_v$, we have $t_*>v$. Take $s,i,\sigma$ attaining $D_{t_*}^{(b)}$ and write $\varrho=\max\{r/2,d_{v,t_*}\}$, $u_q=\sigma e_q(s,i)$. Choose $v^\prime$ as in \eqref{win:last-block} for $[v,t_*]$. Then
\[
 \frac r2\le\varrho<u_{t_*}\le 2B,\qquad
 D_q^{(b)}\le\max\brc{\frac r2,d_{v,q}}\le(1+\eta)\varrho,\quad v^\prime\le q<t_* .
\]

To verify \eqref{win:shell-hypothesis}, fix $v^\prime\le l<t_*$ with $\min_{l\le q<t_*}u_q\ge\nu\varrho$. In Lemma~\ref{win:score}, take $K=m$, $\bz=\btheta_m$ and $y=\theta_m(s,i)+\sigma\eta r$. For $l\le q<t_*$, every $s^\prime$ and every $j$ with $\Delta_j(\sigma)>b/m$,
\[
 \sigma\brk{e_q(s,i)-\gamma e_q(s^\prime,j)}\ge\brk{\nu-\gamma(1+\eta)}\varrho\ge\eta r .
\]
Thus at each update of $s$,
\begin{equation}\label{win:loss}
 \sigma\brk{X^{(q+1)}(s,i)-Y^m(r_q,s_q^\prime)}\ge-\frac1m\abs{\brc{j:\Delta_j(\sigma)\le\frac bm}}=-\frac bm .
\end{equation}
If $y\in[0,B]$, then
\[
 g=\abs{F_{s,\btheta_m}(y)-\tau_i}\ge\xi,\qquad \frac bm\le\frac{\xi}{4}\le\frac g4 .
\]
Thus \eqref{win:loss} gives \eqref{win:comparison}. By \eqref{win:score-bound} and $w_*\le1/4$,
\[
 u_{t_*}-u_l\le-\frac{\xi}{2}G_{l,t_*}(s)+\frac{C\beta\ell}{\xi}.
\]
If $y\notin[0,B]$, then $Y^m=\ind\{\sigma=1\}$. Since $m\Delta_i(\sigma)\in\{j-1/2:j\in[m]\}$ and $m\Delta_i(\sigma)>b$,
\[
 \sigma\brk{Y^m(r_q,s_q^\prime)-\tau_i}=\Delta_i(\sigma)\ge\frac{b+1/2}{m}.
\]
By \eqref{win:loss} and $w_i\le\Delta_i(\sigma)$,
\begin{align*}
 u_{t_*}-u_l&\le-\frac{\Delta_i(\sigma)-b/m}{w_i}G_{l,t_*}(s)\\
 &\le-\prn{1-\frac{b}{m\Delta_i(\sigma)}}G_{l,t_*}(s)\le-\frac{1}{2b+1}G_{l,t_*}(s).
\end{align*}
By the choice of $g_0$ and $h_0$, in both cases
\[
 u_{t_*}-u_l\le-\frac{\varrho}{g_0}G_{l,t_*}(s)+\frac{\eta r}{4}.
\]
By \eqref{win:last-block}, either $G_{v^\prime,t_*}(s)\ge g_0$ or $u_{v^\prime}\le D_v=d_{v,t_*}/2\le\varrho/2$. Applying Lemma~\ref{win:shell} on $[v^\prime,t_*]$ with $c_1=1/g_0$ and $J=E=\eta r/4$ gives
\[
 u_{t_*}\le(1-5\eta)\varrho+\frac{\eta r}{2}<\varrho,
\]
a contradiction. This proves that \eqref{win:jump-condition} implies \eqref{win:fixed-bracket}.

For $b=b_*$, \eqref{win:jump-condition} follows from \eqref{win:signed-jump} since $\Delta_i(\sigma)\ge L\beta$ whenever $\Delta_i(\sigma)>b_*/m$. To apply \eqref{win:fixed-bracket} with $b=0$, we show that for every $t_0\le q<k$ with $D_q^{(b_*)}\le r$,
\begin{equation}\label{win:Or2}
 \snorm{\be_{q+1}-\be_q}\le\frac{\eta r}{4} .
\end{equation}
For $1-\tau_i\le b_*/m<\xi$, the definition of $\xi$ gives $\theta_m(s,i)>B-\eta r$. Since $\tau_i>b_*/m$, we have
\[
 \theta^{(q)}(s,i)\ge\theta_m(s,i)-r>B-\eta r-r>B-2r .
\]
At each update of $s$, since $\beta_q(s)/w_i\le1$ and $r_q\le1$,
\begin{align*}
 e_{q+1}(s,i)-e_q(s,i)&\le1-X^{(q+1)}(s,i)\\
 &\le\frac1m\abs{\brc{j:\theta^{(q)}(s_q^\prime,j)>B-\frac{2r}{\gamma}}}\\
 &\le\frac{b_*}m+\frac1m\abs{\brc{j:\theta_m(s_q^\prime,j)>B-\frac{2r}{\gamma}-r}}\\
 &\le\frac{b_*}m+1-H_{s_q^\prime,m}\prn{B-\frac{3r}{\gamma}}.
\end{align*}
The third inequality uses $e_q(s_q^\prime,j)\le r$ whenever $1-\tau_j>b_*/m$. Since $b_*\ge1$ and $1/m\le b_*/m\le\xi/4\le r^2/4$ in this case, \eqref{geo:CDFapprox} and \eqref{geo:quadratic-tail} give
\[
 e_{q+1}(s,i)-e_q(s,i)\le\frac{b_*}{m}+Cr^2+\frac Cm\le C^\prime r^2\le\frac{\eta r}{4}
\]
for sufficiently small $r$, where $C^\prime$ is independent of $r$. For $\tau_i\le b_*/m$, the same argument at the lower endpoint gives $e_q(s,i)-e_{q+1}(s,i)\le\eta r/4$. This proves \eqref{win:Or2}.

To prove \textup{(i)}, fix $N$ with $4B\lambda^N\le r/2$ and set $n_0=2N$. If $n_{t_0}(q)\ge 2N$, then by definition there exists an integer
$t_0<v<q$ such that $n_{t_0}(v)\ge N$, $n_v(q)\ge N$. By \eqref{win:fixed-bracket} with $b=b_*$,
\[
 D_t^{(b_*)}\le\max\brc{\frac r2,2D_{t_0}\lambda^N}=\frac r2,\qquad v\le t\le q.
\]
Thus \eqref{win:Or2} holds on $[v,q)$. Since $n_v(q)\ge N$, \eqref{win:fixed-bracket} with $b=0$ gives
\[
 D_q\le\max\brc{\frac r2,2D_v\lambda^N}=\frac r2 .
\]

To prove \textup{(ii)}, suppose $D_{t_0}\le r/2$. Since $d_{t_0,q}\le2D_{t_0}\le r$, \eqref{win:fixed-bracket} with $b=b_*$ gives
\[
 D_q^{(b_*)}\le\max\brc{\frac r2,d_{t_0,q}}\le r,\qquad t_0\le q\le k .
\]
Thus \eqref{win:Or2} gives \eqref{win:jump-condition} with $b=0$ on $[t_0,k)$. Applying \eqref{win:fixed-bracket} again gives
\[
 D_q\le\max\brc{\frac r2,d_{t_0,q}}\le r,\qquad t_0\le q\le k,
\]
which completes the proof. 
\end{proof}

\subsection{Local Convergence}\label{app:local-ranks}
Under \textup{(P)}, the following lemma allows us to obtain local error bounds of the same order for all quantile levels.
\begin{lemma}\label{win:positive}
Suppose that condition \textup{(P)} of Assumption~\ref{setup:alternative} holds. Fix $s\in\gS$ and $i\in[m]$ with $x=\theta_m(s,i)\le B/2$. For $v\in\RB$, let
\[
 N(v)=\max_{s^\prime:\,P^\pi(s^\prime\mid s)>0}
 \abs{\brc{j:\gamma\theta_m(s^\prime,j)<v}}.
\]
There exist constants $r_{\mathrm P},c,C>0$ depending only on the MDP and the policy such that the following hold for every $0<\varrho\le r_{\mathrm P}$.
\begin{enumerate}[label=\textup{(\roman*)}]
\item $\displaystyle \frac{N(x+(1+\gamma)\varrho)}m\le C\sqrt{w_i}+\frac{\eta\varrho}{16}$.
\item For each $\sigma\in\{-1,1\}$, take $\bz=\btheta_m$ and $y=x+\sigma\eta\varrho$ in Lemma~\ref{win:score}. There exists $K\in[m]$ such that
\[
 \sigma Y^m(R,S^\prime)\ge\sigma Y^K(R,S^\prime)\quad\text{a.s.},\qquad
 \sigma\brk{\E_sY^K(R,S^\prime)-\tau_i}\ge c\varrho\frac Km.
\]
\end{enumerate}
\end{lemma}

\begin{proof}
Set
\[
 \epsilon=\frac{\eta}{16},\qquad
 r_{\mathrm P}=\frac{\epsilon\gamma^3}{4C_0^2}.
\]
Since $C_0\ge1$, we have $C_0r_{\mathrm P}\le1/2$ and $(1+\eta)r_{\mathrm P}<1$.

We first prove \textup{(i)}. Since $0<\tau_i=F_{s,\btheta_m}(x)\le N(x)/m$, we have $N(x)\ge1$. Suppose $x\le r_{\mathrm P}$. Since $\tau_i\le C_0r_{\mathrm P}\le1/2$, we have $\tau_i\le2w_i$.
For any $s^\prime$ attaining the maximum in $N(x)$,
\eqref{geo:gaps} gives
\[
 x-\gamma\theta_m(s^\prime,j)
 \ge\gamma\brk{\theta_m(s^\prime,N(x))-\theta_m(s^\prime,j)}
 \ge\frac{\gamma(N(x)-j)}{C_0m},\qquad 1\le j\le N(x).
\]
By (P) and $x\le r_{\mathrm P}<1$,
\begin{align*}
 \tau_i
 &\ge\frac{c_0P^\pi(s^\prime\mid s)}{m}
 \sum_{j=1}^{N(x)}\brk{x-\gamma\theta_m(s^\prime,j)}\\
 &\ge\frac{c_0\gamma P^\pi(s^\prime\mid s)}{C_0m^2}
 \sum_{j=1}^{N(x)}(N(x)-j)
 \ge c\,\frac{N(x)(N(x)-1)}{m^2}.
\end{align*}
Since $w_i\ge1/(4m)$, it follows that
\[
 \frac{N(x)}m\le\frac1m+C\sqrt{\tau_i}\le C\sqrt{w_i}.
\]

Let $J=[x/\gamma,(x+(1+\gamma)\varrho)/\gamma]$. Then
\[
 \frac{N(x+(1+\gamma)\varrho)}m\le\frac{N(x)}m+\max_{s^\prime\in\gS}\eta_m(s^\prime)(J).
\]
By \eqref{geo:CDFapprox} and \eqref{geo:linear-density},
\begin{align*}
 \eta_m(s^\prime)(J)&\le\frac Cm+\frac{C_0^2}{\gamma}\int_{x/\gamma}^{(x+(1+\gamma)\varrho)/\gamma}y\,\rd y\\
 &=\frac Cm+\frac{C_0^2(1+\gamma)\varrho}{2\gamma^3}\brk{2x+(1+\gamma)\varrho}\\
 &\le\frac Cm+\frac{4C_0^2}{\gamma^3}r_{\mathrm P}\varrho=\frac Cm+\epsilon \varrho.
\end{align*}
Since $1/m\le4w_i$, this proves \textup{(i)} for $x\le r_{\mathrm P}$.

For $r_{\mathrm P}<x\le B/2$, since $w_i\ge1/(4m)$, by \eqref{geo:CDFapprox} and \citet[Proposition~2.2]{statistical},
\begin{align*}
 (2+4C)w_i&\ge\min\{\tau_i,1-\tau_i\}+\frac Cm\\
 &\ge\min_{s^\prime\in\gS}\min\brc{F_{s^\prime}^\pi(r_{\mathrm P}),1-F_{s^\prime}^\pi(B-r_{\mathrm P})}\ge c>0.
\end{align*}
Thus $N(x+(1+\gamma)\varrho)/m\le1\le C\sqrt{w_i}$.

We next prove \textup{(ii)}. Take
\[
 K=\begin{cases}
  1\vee N(x\wedge y),&x\le r_{\mathrm P},\\
  m,&r_{\mathrm P}<x\le B/2.
 \end{cases}
\]
For a single draw $(R,S^\prime)$ from $s$, write
\[
 Y_v^K=\frac1m\sum_{j=1}^K\ind\brc{R+\gamma\theta_m(S^\prime,j)<v},\qquad v\in\RB.
\]
Since $K\ge N(x\wedge y)$, $\gamma\theta_m(S^\prime,j)\ge x\wedge y$ for $j>K$ almost surely. Thus $Y_{x\wedge y}^K=Y_{x\wedge y}^m$ since $R\ge0$, and
\[
 \begin{aligned}
 Y_x^K&=Y_x^m,\qquad &Y_y^K&\le Y_y^m,&&\sigma=1,\\
 Y_x^K&\le Y_x^m,\qquad &Y_y^K&=Y_y^m,&&\sigma=-1.
 \end{aligned}
\]
In particular, $\sigma Y^m(R,S^\prime)=\sigma Y_y^m\ge\sigma Y_y^K=\sigma Y^K(R,S^\prime)$. Since $\E_sY_x^m=F_{s,\btheta_m}(x)=\tau_i$,
\[
 g\coloneqq\sigma\brk{\E_sY_y^K-\tau_i}\ge \sigma\E_s\brk{Y_y^K-Y_x^K}=\E_s\brk{Y_{x\vee y}^K-Y_{x\wedge y}^K}.
\]

Suppose $x\le r_{\mathrm P}$. If $N(x\wedge y)>0$, take $s^\prime$ attaining the maximum in $N(x\wedge y)$. For every $1\le j\le K$,
\[
 0<(x\wedge y)-\gamma\theta_m(s^\prime,j)<(x\vee y)-\gamma\theta_m(s^\prime,j)\le(1+\eta)r_{\mathrm P}<1.
\]
By (P),
\begin{align*}
 g&\ge\frac1m\sum_a\pi(a\mid s)P(s^\prime\mid s,a)\sum_{j=1}^K\int_{x\wedge y}^{x\vee y}p_{s,a}(v-\gamma\theta_m(s^\prime,j))\,\rd v\\
 &\ge c_0P^\pi(s^\prime\mid s)\eta \varrho\frac Km\ge c\varrho\frac Km.
\end{align*}
If $N(x\wedge y)=0$, then $y<x$ since $F_{s,\btheta_m}(x)=\tau_i>0$. In this case $K=1$, $\E_sY_y^K=0$ and
\[
 g=\tau_i\ge\frac1{2m}\ge\frac{\varrho K}{2m}.
\]

For $r_{\mathrm P}<x\le B/2$, we have $K=m$ and $w_i\ge c>0$ as shown above. By \citet[Lemma~B.1]{statistical},
\[
 g=\abs{F_{s,\btheta_m}(y)-\tau_i}\ge cw_i\eta\varrho\ge c\varrho,
\]
which completes the proof. 
\end{proof}

The following lemma allows us to derive local convergence rates for RD-QTD under both \textup{(P)} and \textup{(V)}. Recall that $d_{v,q}=2D_v\lambda^{n_v(q)}$, where $n_v(q)$ is the largest integer $n\ge0$ for which there exist $v=v_0<\cdots<v_n\le q$ satisfying \eqref{win:block-gains}.

\begin{lemma}\label{win:vanishing}
Under \textup{(P)}, let $0<2r\le r_{\mathrm P}$, and under \textup{(V)}, take $r$ as in Lemma~\ref{geo:secant}.
Take $g_0$ sufficiently large in \eqref{win:block-gains}.
On the event $\mathcal E$ of Lemma~\ref{win:score}, for every integer
$t_0\le v\le k$ with $\max_{v\le q\le k}D_q\le r$, there exist
arrays $\bz^-\le\btheta_m\le\bz^+$ satisfying
\begin{equation}\label{win:local-width}
 \begin{aligned}
  \snorm{\bz^+-\bz^-}&\le C\sqrt{\beta\ell} &&\text{under \textup{(P)}},\\
  \ell_{m,2}(\bz^+-\bz^-)&\le C\sqrt{\beta\ell} &&\text{under \textup{(V)}}
 \end{aligned}
\end{equation}
and
\begin{equation}\label{win:local-bracket}
 \bz^- -d_{v,q}\mathbf1\le\btheta^{(q)}\le\bz^++d_{v,q}\mathbf1,
 \qquad v\le q\le k .
\end{equation}
\end{lemma}

\begin{proof}
Fix a sample path in $\mathcal E$ and an integer $t_0\le v\le k$ such that $\max_{v\le q\le k}D_q\le r$. Under \textup{(P)}, we first show that
\[
 L\coloneqq\max_{v\le q\le k}(D_q-d_{v,q})_+\le C\sqrt{\beta\ell} .
\]
Suppose $L>0$ and take $t,s,i,\sigma$ such that
\[
 \sigma e_t(s,i)=D_t=L+d_{v,t}\eqqcolon\varrho .
\]
Since $d_{v,v}=2D_v$, we have $v<t\le k$. Take $v^\prime$ as in
\eqref{win:last-block} for $[v,t]$. Then
\begin{equation}\label{win:local-P}
 D_q\le L+d_{v,q}\le L+(1+\eta)d_{v,t}
 \le(1+\eta)\varrho,\qquad v^\prime\le q\le t .
\end{equation}

We apply Lemma~\ref{win:shell} to $u_q=\sigma e_q(s,i)$ on $[v^\prime,t]$ with $c_1=1/g_0$. By \eqref{win:local-P} and \eqref{win:last-block}, $u_{v^\prime}\le(1+\eta)\varrho$ and
\[
 \begin{cases}
 c_1G_{v^\prime,t}(s)\ge c_1g_0=1,& n_v(t)\ge1,\\
 \displaystyle u_{v^\prime}\le D_v=\frac{d_{v,t}}2\le\frac{\varrho}{2},& n_v(t)=0.
 \end{cases}
\]
Thus, for any $J,E\ge0$ such that
\[
u_{q+1}-u_q\le J,\qquad v^\prime\le q<t
\]
and
\[
u_t-u_l\le-\frac{\varrho}{g_0}G_{l,t}(s)+E,\qquad v^\prime\le l<t,\quad\min_{l\le q<t}u_q\ge\nu\varrho,
\]
\eqref{win:attainment} gives
\[
 \varrho=u_t\le(1-5\eta)\varrho+J+E.
\]
It therefore suffices to show that we may take
\[
 J=C\sqrt{\beta}+\frac{\eta\varrho}{4},\qquad
 E=\frac{C\beta\ell}{\varrho}.
\]

Taking $x_n\downarrow x$ in \eqref{win:threshold} gives the same bound
with $R<x$ and $R\ge x$ replaced by $R\le x$ and $R>x$, respectively.
Since $\{1-R<x\}=\{R>1-x\}$, \eqref{win:threshold} also holds
for the reflected rewards on $\mathcal E$.
Ties in the updates have probability zero, so it suffices by
reflection to consider $x=\theta_m(s,i)\le B/2$.

At each update of $s$ in $[v^\prime,t)$, by $r_q\ge0$ and
\eqref{win:local-P},
\begin{align*}
 X^{(q+1)}(s,i)&\le\frac1m\abs{\brc{j:\gamma\theta_m(s_q^\prime,j)<x+(1+\gamma)(1+\eta)\varrho}}\\
 &\le\frac{N(x+(1+\gamma)(1+\eta)\varrho)}m .
\end{align*}
Since $\tau_i\le N(x)/m$ and $(1+\eta)\varrho\le2r\le r_{\mathrm P}$, by Lemma~\ref{win:positive}\textup{(i)} and $\beta_q(s)\le\min\{\beta,w_i\}$,
\begin{align}
 \abs{u_{q+1}-u_q}&\le\frac{\beta_q(s)}{w_i}\frac{N(x+(1+\gamma)(1+\eta)\varrho)}m\notag\\*
 &\le\frac{\beta_q(s)}{w_i}\brk{C\sqrt{w_i}+\frac{\eta(1+\eta)\varrho}{16}}\notag\\*
 &\le C\sqrt{\beta}+\frac{\eta\varrho}{4}.
 \label{win:local-jump}
\end{align}

We next verify \eqref{win:shell-hypothesis} with $E=C\beta\ell/\varrho$. Fix $v^\prime\le l<t$ with $\min_{l\le q<t}u_q\ge\nu\varrho$. In Lemma~\ref{win:score}, take $\bz=\btheta_m$, $y=x+\sigma\eta\varrho$ and $K$ as in the proof of Lemma~\ref{win:positive}\textup{(ii)}. For every $l\le q<t$, $s^\prime\in\gS$ and $j\in[m]$, by \eqref{win:local-P},
\begin{align*}
 &\sigma\brk{\theta^{(q)}(s,i)-\gamma\theta^{(q)}(s^\prime,j)-\prn{y-\gamma\theta_m(s^\prime,j)}}\\
 =&\sigma\brk{e_q(s,i)-\gamma e_q(s^\prime,j)}-\eta\varrho\\
 \ge&\brk{\nu-\gamma(1+\eta)-\eta}\varrho>0.
\end{align*}
Thus at each update of $s$ in $[l,t)$,
\begin{align*}
 \sigma X^{(q+1)}(s,i)&=\frac{\sigma}{m}\sum_{j=1}^m\ind\brc{r_q<\theta^{(q)}(s,i)-\gamma\theta^{(q)}(s_q^\prime,j)}\\
 &\ge\frac{\sigma}{m}\sum_{j=1}^m\ind\brc{r_q<y-\gamma\theta_m(s_q^\prime,j)}\\
 &=\sigma Y^m(r_q,s_q^\prime)\ge\sigma Y^K(r_q,s_q^\prime),
\end{align*}
where the last inequality is an equality for $\sigma=-1$ since
$K\ge N(y)$ in this case. By Lemma~\ref{win:positive}\textup{(ii)},
\[
 g\ge c\varrho M,\qquad w_*\le\tau_*\le\mu+\frac g2\le M+\frac g2 .
\]
Since $\varrho\le r_{\mathrm P}<1$,
\[
 \frac{g}{8w_*}\ge\frac{g}{8M+4g}\ge c\varrho,\qquad
 \frac{M}{g}\le\frac{C}{\varrho}.
\]
Thus, by \eqref{win:score-bound},
\begin{equation}\label{win:local-P-drift}
 u_t-u_l\le-c\varrho G_{l,t}(s)+\frac{C\beta\ell}{\varrho}
 \le-\frac{\varrho}{g_0}G_{l,t}(s)+\frac{C\beta\ell}{\varrho}
\end{equation}
for sufficiently large $g_0$.

Combining \eqref{win:local-jump} and \eqref{win:local-P-drift} with \eqref{win:attainment}, we obtain
\[
 5\eta\varrho\le C\sqrt{\beta}+\frac{\eta\varrho}{4}+\frac{C\beta\ell}{\varrho}.
\]
It follows that $L\le\varrho\le C\sqrt{\beta\ell}$ since $\ell\ge1$.
Hence $\bz^\pm=\btheta_m\pm C\sqrt{\beta\ell}\mathbf1$ satisfy
\eqref{win:local-width} and \eqref{win:local-bracket}.

Under \textup{(V)}, define
\begin{equation}\label{win:envelope}
 \bz^\sigma=\btheta_m+\sigma\max_{v\le q\le k}\brk{\sigma\be_q-d_{v,q}\mathbf1}_+,
 \qquad \sigma\in\{-1,1\},
\end{equation}
where the maximum and positive part are taken coordinatewise. These arrays are $\gF_k$-measurable and satisfy \eqref{win:local-bracket} and we have $0\le\sigma(\bz^\sigma-\btheta_m)\le r\mathbf1$. By the monotonicity of $\bPhi_m$,
\begin{equation}\label{win:residual}
 0\le\sigma(\bz^\sigma-\btheta_m)
 \le\brk{\sigma\prn{\bz^\sigma-\bPhi_m(\bz^\sigma)}}_+
     +\sigma\prn{\bPhi_m(\bz^\sigma)-\btheta_m}.
\end{equation}
For all sufficiently large $m$, by \eqref{win:residual} and
\eqref{geo:p-contraction},
\begin{align*}
 \ell_{m,2}(\bz^\sigma-\btheta_m)
 &\le\ell_{m,2}\prn{\brk{\sigma\prn{\bz^\sigma-\bPhi_m(\bz^\sigma)}}_+}
    +\ell_{m,2}\prn{\bPhi_m(\bz^\sigma)-\btheta_m}\\
 &\le\ell_{m,2}\prn{\brk{\sigma\prn{\bz^\sigma-\bPhi_m(\bz^\sigma)}}_+}
    +\sqrt\gamma\,\ell_{m,2}(\bz^\sigma-\btheta_m).
\end{align*}
For the finitely many remaining $m$, by \eqref{win:residual}
and the $\gamma$-contraction of $\bPhi_m$ in the maximum norm,
\begin{align*}
 (1-\gamma)\ell_{m,2}(\bz^\sigma-\btheta_m)
 &\le(1-\gamma)\snorm{\bz^\sigma-\btheta_m}\\
 &\le\snorm{\brk{\sigma\prn{\bz^\sigma-\bPhi_m(\bz^\sigma)}}_+}\\
 &\le\sqrt m\,\ell_{m,2}
 \prn{\brk{\sigma\prn{\bz^\sigma-\bPhi_m(\bz^\sigma)}}_+}.
\end{align*}

Fix $\sigma\in\{-1,1\}$ and $s\in\gS$ and write
\[
 x_i=[\bPhi_m(\bz^\sigma)](s,i),\qquad
 b_i=\sigma\brk{z^\sigma(s,i)-x_i},\qquad i\in[m].
\]
To prove \eqref{win:local-width}, it therefore suffices to show that
\[
 \frac1m\sum_{i=1}^m(b_i)_+^2\le C\beta\ell .
\]

Fix $i$ with $b_i>0$ and let $u_q=\sigma[\theta^{(q)}(s,i)-x_i]$. Since $\sigma(x_i-\theta_m(s,i))\ge0$, we have $\sigma\brk{z^\sigma(s,i)-\theta_m(s,i)}\ge b_i>0$. Thus, by \eqref{win:envelope},
\begin{align*}
 b_i&=\sigma\brk{z^\sigma(s,i)-\theta_m(s,i)}-\sigma\brk{x_i-\theta_m(s,i)}\\
 &=\max_{v\le q\le k}\brc{u_q-d_{v,q}} .
\end{align*}
Take $t$ attaining this maximum. Since $u_v-d_{v,v}\le-D_v\le0$, we have $t>v$. Set
\[
 \varrho\coloneqq b_i+d_{v,t}=u_t\le\sigma e_t(s,i)\le r .
\]
Take $v^\prime$ as in \eqref{win:last-block} for $[v,t]$.
By \eqref{win:local-bracket} and \eqref{win:last-block},
for $v^\prime\le q\le t$,
\begin{align*}
 u_q&\le b_i+d_{v,q}\le(1+\eta)\varrho,\\
 \sigma(\btheta^{(q)}-\bz^\sigma)
 &\le d_{v,q}\mathbf1\le(1+\eta)\varrho\mathbf1 .
\end{align*}

As under \textup{(P)}, we apply Lemma~\ref{win:shell} to $u_q$
on $[v^\prime,t]$ with $c_1=1/g_0$. We have
$u_{v^\prime}\le(1+\eta)\varrho$ and, by \eqref{win:last-block},
\[
 \begin{cases}
 c_1G_{v^\prime,t}(s)\ge c_1g_0=1,& n_v(t)\ge1,\\
 \displaystyle u_{v^\prime}\le D_v=\frac{d_{v,t}}2
 \le\frac{\varrho}{2},& n_v(t)=0.
 \end{cases}
\]
By the update formula, for $v^\prime\le q<t$, $u_{q+1}-u_q\le\beta/w_i$. Thus, for any $E\ge0$ such that
\[
 u_t-u_l\le-\frac{\varrho}{g_0}G_{l,t}(s)+E,\qquad
 v^\prime\le l<t,\quad\min_{l\le q<t}u_q\ge\nu\varrho,
\]
\eqref{win:attainment} gives
\[
 \varrho=u_t\le(1-5\eta)\varrho+\frac{\beta}{w_i}+E.
\]
With $c_i=c_i(s,\bz^\sigma)$ as in Lemma~\ref{geo:secant}, we next show that we may take
\[
 E=C\beta\ell\prn{\frac1{w_i}+\frac1{c_i\varrho}}.
\]

Fix $v^\prime\le l<t$ with $\min_{l\le q<t}u_q\ge\nu\varrho$. Since \eqref{win:uniform-score} holds on $\mathcal E$ for all $\bz,y,K,l,t$, we may take $\bz=\bz^\sigma$, $y=x_i+\sigma\eta\varrho$ and $K=m$ in Lemma~\ref{win:score}. Here $\mu=\E_s Y^m(R,S^\prime)=F_{s,\bz^\sigma}(y)$, where $\E_s$ integrates over $(R,S^\prime)$ with $\bz^\sigma$ and $y$ fixed. For every $l\le q<t$, $s^\prime\in\gS$ and $j\in[m]$,
\begin{align*}
 &\sigma\brk{\theta^{(q)}(s,i)-\gamma\theta^{(q)}(s^\prime,j)-\prn{y-\gamma z^\sigma(s^\prime,j)}}\\
 =&u_q-\gamma\sigma\brk{\theta^{(q)}(s^\prime,j)-z^\sigma(s^\prime,j)}-\eta\varrho\\
 \ge&\brk{\nu-\gamma(1+\eta)-\eta}\varrho>0.
\end{align*}
Thus at each update of $s$ in $[l,t)$,
\begin{align*}
 \sigma X^{(q+1)}(s,i)&=\frac{\sigma}{m}\sum_{j=1}^m\ind\brc{r_q<\theta^{(q)}(s,i)-\gamma\theta^{(q)}(s_q^\prime,j)}\\
 &\ge\frac{\sigma}{m}\sum_{j=1}^m\ind\brc{r_q<y-\gamma z^\sigma(s_q^\prime,j)}\\
 &=\sigma Y^m(r_q,s_q^\prime).
\end{align*}
Since $\eta\varrho\le r$, by \eqref{geo:secant-bound} and $c_i\ge cw_i$,
\[
g=\abs{F_{s,\bz^\sigma}(x_i+\sigma\eta\varrho)-\tau_i}\ge\min\brc{\eta c_i\varrho,\frac{w_i}{2}}\ge cw_i\varrho .
\]
Since $w_*\le w_i+g/2$,
\[
 \frac{g}{8w_*}\ge\frac{g}{8w_i+4g}\ge c\varrho,\qquad
 \frac1g\le C\prn{\frac1{w_i}+\frac1{c_i\varrho}} .
\]
Thus, by \eqref{win:score-bound},
\begin{align*}
 u_t-u_l&\le-c\varrho G_{l,t}(s)+\frac{C\beta\ell}{g}\\
 &\le-\frac{\varrho}{g_0}G_{l,t}(s)+C\beta\ell\prn{\frac1{w_i}+\frac1{c_i\varrho}}
\end{align*}
for sufficiently large $g_0$.

Applying \eqref{win:attainment} and using $\ell\ge1$, we obtain
\[
 5\eta\varrho\le\frac{\beta}{w_i}+E\le C\beta\ell\prn{\frac1{w_i}+\frac1{c_i\varrho}} .
\]
Consequently,
\[
 0<b_i\le\varrho\le C\prn{\sqrt{\frac{\beta\ell}{c_i}}+\frac{\beta\ell}{w_i}} .
\]

Since $(b_i)_+\le r$ and $w_i\ge\min\{i,m+1-i\}/(4m)$, by Lemma~\ref{geo:secant},
\begin{align*}
 \frac1m\sum_{i=1}^m(b_i)_+^2
 &\le\frac{C\beta\ell}{m}\sum_{i=1}^m\frac1{c_i(s,\bz^\sigma)}
    +\frac1m\sum_{i=1}^m\min\brc{r^2,\frac{C(\beta\ell)^2}{w_i^2}}\\
 &\le C\beta\ell+\frac2m\sum_{i=1}^m
       \min\brc{r^2,\frac{C(m\beta\ell)^2}{i^2}}\\
 &\le C\beta\ell+2\int_0^\infty\min\brc{r^2,\frac{C(\beta\ell)^2}{y^2}}\,\rd y
 \le C^\prime\beta\ell .
\end{align*}
This proves \eqref{win:local-width} and completes the proof.
\end{proof}
\section{Technical Lemmas for Appendix~\ref{app:lower-proofs}}\label{app:fixed-examples}
We use the two models specified in Section~\ref{sec:outline-lower}. The following lemma establishes the bounds near the lower endpoint and the lower bound on $\omega_m$ needed in Lemma~\ref{sc:upstream}.
\begin{lemma}\label{sc:endpoints}
In each regime there is a fixed one-action model with transitions $s\to v$, $v\to v$ satisfying Assumptions~\ref{setup:density}--\ref{setup:boundary} at every resolution. Use $x_i,\omega_m$ from Section~\ref{sec:outline-lower} and the CDF $H_{v,m}$ of $\eta_m(v)$.
In \textup{(P)}, take uniform rewards at both states and $\gamma=e^{-1}$. Then $x_1\to0$, $\log^2(1/x_1)\ge c\log m$ and, for every fixed $D,\varepsilon>0$ and all sufficiently large $m$,
\[
 H_{v,m}(Dx_1)\le m^{-1+\varepsilon}.
\]
In \textup{(V)}, take the model of \citet[Theorem~3.5]{modelbased}, with $\gamma=1/2$. For $u_j=8^{-j}$ and $\epsilon_j=\exp(-e^{j^2})$, there exists a strictly increasing sequence of positive integers $(m_j)_{j\ge1}$ such that, with $m=m_j$,
\[
 \sup_{r\le u_j}p_{s,a}(r)\le C\epsilon_j,\qquad
 \log m_j=e^{j^2}+O(j^2),\qquad \frac{x_1}{u_j}\longrightarrow\frac34.
\]
In both cases $m^\varepsilon \omega_m\to\infty$ for every $\varepsilon>0$, along the indicated resolutions.
\end{lemma}

\begin{proof}
We first derive a lower bound on $\omega_m$ for both models. For $u>x_1$, let
\[
 M=H_{v,m}\prn{\frac{u}{\gamma}}\sup_{0\le r\le u}p_{s,a}(r).
\]
Since $p_{s,a}$ is supported on $[0,1]$, for $y\in[0,u]$,
\begin{align*}
 f_{s,\btheta_m}(y)&=\frac1m\sum_{h=1}^mp_{s,a}\prn{y-\gamma\theta_m(v,h)}\\
 &\le\frac1m\sum_{h=1}^m\ind\brc{\gamma\theta_m(v,h)\le u}\sup_{0\le r\le u}p_{s,a}(r)=M.
\end{align*} 
By the fixed point equation,
\[
 \frac{1}{2m}=F_{s,\btheta_m}(x_1)=\int_0^{x_1}f_{s,\btheta_m}(y)\,\rd y\le Mx_1.
\]
If $x_2\le u$, then
\[
 \frac1m=F_{s,\btheta_m}(x_2)-F_{s,\btheta_m}(x_1) =\int_{x_1}^{x_2}f_{s,\btheta_m}(y)\,\rd y\le M(x_2-x_1).
\]
Otherwise, $x_2-x_1>u-x_1$. Hence
\[
 32\omega_m=\min\{x_1,x_2-x_1\}\ge\min\brc{\frac{1}{2mM},u-x_1}.
\]

We first consider \textup{(P)}. Since both rows of $\btheta_m$
coincide with the fixed point of the one-state model with uniform
rewards and $\gamma=e^{-1}$, Assumption~\ref{setup:boundary}
follows from \citet[Lemma~4.11]{modelbased}.

We show that
\begin{equation}\label{sc:small-deviation}
 -\log F_v^\pi(y)\sim\frac12\log^2\prn{\frac1y},
 \qquad y\downarrow0.
\end{equation}
Let $(U_k)_{k\ge0}$ be independent uniform random variables on
$[0,1]$ and set
\[
 n=\left\lfloor\log\prn{\frac1y}\right\rfloor,\qquad
 J=\left\lceil\log\prn{\frac{2B}y}\right\rceil.
\]
Since
\[
 \sum_{k=J}^\infty\gamma^kU_k\le B\gamma^J\le\frac y2,
 \qquad
 \frac{y}{2J\gamma^{J-1}}\le\frac BJ\le1
\]
for sufficiently small $y>0$, we have
\begin{align*}
 \prod_{k=0}^{J-1}\frac{y}{2J\gamma^k}&=\PB\brc{\gamma^kU_k\le\frac{y}{2J},\ 0\le k<J}\\
 &\le\PB\brc{\sum_{k=0}^\infty\gamma^kU_k\le y}=F_v^\pi(y)\\
 &\le\PB\brc{\gamma^kU_k\le y,\ 0\le k<n}=\prod_{k=0}^{n-1}\frac{y}{\gamma^k}.
\end{align*}
Taking logarithms gives
\[
 n\log\prn{\frac1y}-\frac{n(n-1)}2\le-\log F_v^\pi(y)\le J\log\prn{\frac{2J}{y}}-\frac{J(J-1)}2.
\]
Since $n,J=\log(1/y)+O(1)$ as $y\downarrow0$, this proves \eqref{sc:small-deviation}.

By \eqref{geo:CDFapprox},
\[
 F_v^\pi(x_1)=F_s^\pi(x_1)\le F_{s,\btheta_m}(x_1)+\frac Cm=\frac1{2m}+\frac Cm.
\]
Thus $x_1\to0$ by \citet[Proposition~2.2]{statistical}, and \eqref{sc:small-deviation} gives
\[
 \brk{\frac12+o(1)}\log^2\prn{\frac1{x_1}}=-\log F_v^\pi(x_1)\ge\log m-C.
\]
In particular, $\log^2(1/x_1)\ge c\log m$. Moreover, for every fixed $D>0$, by \eqref{sc:small-deviation},
\[
 \frac{\log F_v^\pi(Dx_1)}{\log F_v^\pi(x_1)}\sim\frac{\log^2(1/(Dx_1))}{\log^2(1/x_1)}\to 1.
\]
Since $F_v^\pi(x_1)\le C/m$, by \eqref{geo:CDFapprox}, for every $\varepsilon>0$ and all sufficiently large $m$,
\[
 H_{v,m}(Dx_1)\le F_v^\pi(Dx_1)+\frac Cm\le m^{-1+\varepsilon/2}+\frac Cm\le m^{-1+\varepsilon}.
\]

Taking $u=2x_1$, we have
\[
 M=H_{v,m}\prn{\frac{2x_1}{\gamma}}\le m^{-1+\varepsilon/2}.
\]
Hence
\[
 x_1\ge\frac{1}{2mM}\ge\frac12m^{-\varepsilon/2},\qquad
 32\omega_m\ge\min\brc{\frac{1}{2mM},x_1}\ge\frac12m^{-\varepsilon/2}.
\]
Thus $m^\varepsilon\omega_m\to\infty$.

We next consider \textup{(V)}. By construction, the model in Section~\ref{sec:outline-lower} satisfies Assumptions~\ref{setup:density}--\ref{setup:boundary} for every $m\ge1$ and
\[
 \sup_{r\le u_j}p_{s,a}(r)\le C\epsilon_j.
\]
Recall the choice of $m_j$ in Section~\ref{sec:outline-lower}. For all sufficiently large $j$, we have
\[
 a_j\coloneqq F_s^\pi\prn{\frac{3u_j}{4}},\qquad
 m_j=\left\lfloor\frac{1}{2a_j}+\frac12\right\rfloor.
\]
By \citet[Lemma~E.2]{modelbased},
\[
 c\epsilon_j u_j e^{-Cj^2}\le a_j\le C\epsilon_j u_j,
 \qquad \frac{u_j}{2}\le x_1\le u_j,
\]
where $x_1=\theta_{m_j}(s,1)$. Since $m_j\asymp a_j^{-1}$,
\[
 \log m_j=-\log\epsilon_j-\log u_j+O(j^2)=e^{j^2}+O(j^2).
\]
Thus there exists $j_0$ such that $j\le m_j<m_{j+1}$ for all $j\ge j_0$.
Set $m_j=j$ for $j<j_0$.

To show that $x_1/u_j\to3/4$, we use the following two bounds from the proof of \citet[Lemma~E.2]{modelbased},
\[
 \sup_{y\le u_j}\abs{F_{s,\btheta_{m_j}}(y)-F_s^\pi(y)}\le\frac{C\epsilon_j}{m_j},\qquad
 \inf_{u_j/2\le y\le u_j}f_s^\pi(y)\ge c\epsilon_j e^{-Cj^2}.
\]
By the definition of $m_j$,
\[
 \abs{\frac{1}{2m_j}-a_j}=\frac{a_j}{m_j}\abs{m_j-\frac{1}{2a_j}}\le\frac{a_j}{2m_j}\le Ca_j^2.
\]
It follows that
\begin{align*}
 c\epsilon_j e^{-Cj^2}\abs{x_1-\frac{3u_j}{4}}&\le\abs{F_s^\pi(x_1)-F_s^\pi\prn{\frac{3u_j}{4}}}\\
 &\le\abs{F_s^\pi(x_1)-F_{s,\btheta_{m_j}}(x_1)}+\abs{\frac{1}{2m_j}-a_j}\\
 &\le C\prn{\frac{\epsilon_j}{m_j}+a_j^2}\le C\epsilon_j^2u_j.
\end{align*}
Consequently,
\[
 \abs{\frac{x_1}{u_j}-\frac34}\le C\epsilon_j e^{Cj^2}\longrightarrow0.
\]

Taking $u=u_j$, we have
\[
 M\le\sup_{0\le r\le u_j}p_{s,a}(r)\le C\epsilon_j.
\]
Hence, for all sufficiently large $j$,
\begin{align*}
 32\omega_{m_j}&\ge\min\brc{\frac{1}{2m_jM},u_j-x_1}\\
 &\ge\min\brc{\frac{1}{2Cm_j\epsilon_j},\frac{u_j}{8}}\ge ce^{-Cj^2},
\end{align*}
where the last inequality follows from $\log(m_j\epsilon_j)=O(j^2)$ and $u_j=8^{-j}$. Since $\log m_j\sim e^{j^2}$, we obtain $m_j^\varepsilon\omega_{m_j}\to\infty$ for every $\varepsilon>0$.
\end{proof}

\phantomsection\label{app:lower-details}
To prove Lemma~\ref{sc:budget}, we use the following bound on the difference between the averages of the $m$ atoms at $v$ in two runs with independent rewards.
\begin{lemma}\label{sc:downstream}
For each model in Lemma~\ref{sc:endpoints}, there exist constants $c,e_0,h_0>0$ depending only on the model such that the following holds for all sufficiently large $m$.
Fix a deterministic positive nonincreasing sequence of step sizes $(\alpha_t)_{t\ge0}$. Take two copies of the recursion at $v$ with the same history through $j$ and independent rewards on a deterministic interval $[j,l)$, $j<l$. Write $z_t=(\theta^{(t)}(v,i))_{i=1}^m$ and $z'_t=({\theta'}^{(t)}(v,i))_{i=1}^m$ for the rows at $v$ in the two copies, respectively. For a row $z$, let $\eta_z=m^{-1}\sum_i\delta_{z_i}$. Put
\[
 H=\sum_{t=j}^{l-2}\alpha_t,\qquad\sigma^2=\sum_{t=j}^{l-1}\alpha_t^2 .
\]
If $H\le h_0$, then on $\{W_1(\eta_{z_j},\eta_m(v))\le e_0\}$,
\[
 \PB\left\{\abs{\frac1m\sum_{i=1}^m\prn{z_{l,i}-z'_{l,i}}}>c\sigma\,\middle|\,\gF_j\right\}\ge0.8.
\]
\end{lemma}

\begin{proof}
Let $r_t(v)$ and $r'_t(v)$ denote the rewards sampled at $v$ in the two runs at iteration $t+1$, respectively. Since $z_j=z'_j$, by \eqref{sc:scalar-update}, for every $i\in[m]$,
\[
 z_{l,i}-z'_{l,i}=-\sum_{t=j}^{l-1}\alpha_t\brk{X^{(t+1)}(v,i)-{X'}^{(t+1)}(v,i)}.
\]
For $z\in\RB^m$ and $r\in[0,1]$, define
\[
 g_z(r)=\frac1{m^2}\sum_{i,h=1}^m\ind\brc{r+\gamma z_h<z_i}.
\]
Since $P(v\mid v,a)=1$, by \eqref{gen:score},
\[
 \frac1m\sum_{i=1}^m X^{(t+1)}(v,i)=g_{z_t}(r_t(v)),
 \qquad
 \frac1m\sum_{i=1}^m {X'}^{(t+1)}(v,i)=g_{z'_t}(r'_t(v)).
\]
Consequently,
\[
 \frac1m\sum_{i=1}^m(z_{l,i}-z'_{l,i})=-\sum_{t=j}^{l-1}\alpha_t\brk{g_{z_t}(r_t(v))-g_{z'_t}(r'_t(v))}.
\]

For independent $Z,\widetilde Z$ with common distribution $\eta_z$, we have $g_z(r)=\PB\{Z-\gamma\widetilde Z>r\}$. Replacing $\eta_z$ by $\eta^\pi(v)$, define $g_\infty(r)=\PB\{Z^\pi-\gamma\widetilde Z^\pi>r\}$, where $Z^\pi,\widetilde Z^\pi$ are independent with common distribution $\eta^\pi(v)$. 
Put $Y_{t+1}=g_\infty(r_t(v))-g_\infty(r'_t(v))$ and write
\[
 \frac1m\sum_i\prn{z_{l,i}-z'_{l,i}}=-\sum_{t=j}^{l-1}\alpha_tY_{t+1}+\mathcal R .
\]
For $j\le t<l$, let
\[
 \mathcal G_t=\gF_j\vee\sigma\prn{(r_k(v),r'_k(v))_{j\le k<t}}
\]
and write
\[
 \xi_{t+1}=\brk{g_\infty(r_t(v))-g_{z_t}(r_t(v))}-\brk{g_\infty(r'_t(v))-g_{z'_t}(r'_t(v))}.
\]
Then
\begin{align*}
 \mathcal R&=\sum_{t=j}^{l-1}\alpha_t\xi_{t+1}\\
 &=\sum_{t=j}^{l-1}\alpha_t\brk{\xi_{t+1}-\E[\xi_{t+1}\mid\mathcal G_t]}+\sum_{t=j}^{l-1}\alpha_t\E[\xi_{t+1}\mid\mathcal G_t].
\end{align*}

To bound the first term in the decomposition of $\mathcal R$, we estimate $\E\abs{g_z(R)-g_\infty(R)}^2$ for a fixed $z\in\RB^m$ and $R\sim\gP_R(\cdot\mid v,a)$. For any $u,u'\in\RB$,
\[
 \PB\brc{\ind\{R<u\}\ne\ind\{R<u'\}}=\abs{F_{v,a}(u)-F_{v,a}(u')}\le C_0|u-u'|.
\]
Let $(Z_1,Z_1^\pi)$ and $(Z_2,Z_2^\pi)$ be two independent copies of an optimal coupling of $\eta_z$ and $\eta^\pi(v)$ in $W_1$, independent of $R$. Then for every $r\in[0,1]$,
\[
 g_z(r)=\PB\brc{r<Z_1-\gamma Z_2},\qquad
 g_\infty(r)=\PB\brc{r<Z_1^\pi-\gamma Z_2^\pi}.
\]
Since $0\le g_z,g_\infty\le1$, we have
\begin{align}
 \E\abs{g_z(R)-g_\infty(R)}^2\le&\E\abs{g_z(R)-g_\infty(R)}\notag\\
 \le&\PB\brc{\ind\{R<Z_1-\gamma Z_2\}\ne\ind\{R<Z_1^\pi-\gamma Z_2^\pi\}}\notag\\
 =&\E\abs{F_{v,a}(Z_1-\gamma Z_2)-F_{v,a}(Z_1^\pi-\gamma Z_2^\pi)}\notag\\
 \le&C_0\E\brk{\abs{Z_1-Z_1^\pi} +\gamma\abs{Z_2-Z_2^\pi}}\notag\\
 =&C_0(1+\gamma)W_1\prn{\eta_z,\eta^\pi(v)}\notag\\
 \le&C\brk{W_1\prn{\eta_z,\eta_m(v)}+\frac1m},\label{sc:score-stability}
\end{align}
where the last inequality follows from the triangle inequality and \citet[Proposition~19]{rowland2024}.

For a scalar random variable $U$, write $\|U\|_{2\mid j}=[\E(|U|^2\mid\gF_j)]^{1/2}$. On $\{W_1(\eta_{z_j},\eta_m(v))\le e_0\}$, the update formula and $z_j=z'_j$ give, for $j\le t<l$,
\[
 \max_{z\in\{z_t,z'_t\}}W_1(\eta_z,\eta_m(v))\le W_1(\eta_{z_j},\eta_m(v))+\sum_{k=j}^{t-1}\alpha_k\le e_0+H.
\]
By \eqref{sc:score-stability},
\begin{align*}
 \Var(\xi_{t+1}\mid\mathcal G_t)&\le\E[\xi_{t+1}^2\mid\mathcal G_t]\\
 &\le4\max_{z\in\{z_t,z'_t\}}\E_R\abs{g_z(R)-g_\infty(R)}^2\\
 &\le C\prn{e_0+H+\frac1m}.
\end{align*}
Since $\mathcal G_j=\gF_j$, by the orthogonality of martingale differences,
\begin{align*}
 &\norm{\sum_{t=j}^{l-1}\alpha_t\brk{\xi_{t+1}-\E[\xi_{t+1}\mid\mathcal G_t]}}_{2\mid j}^2\\
 =&\sum_{t=j}^{l-1}\alpha_t^2\E\brk{\Var(\xi_{t+1}\mid\mathcal G_t)\mid\gF_j}\\
 \le&C\sigma^2\prn{e_0+H+\frac1m}.
\end{align*}

We next bound the second term in the decomposition of $\mathcal R$.
For $z\in\RB^m$, write
\[
 \psi_i(z)=\tau_i-\frac1m\sum_{h=1}^m F_{v,a}(z_i-\gamma z_h),
 \qquad
 \norm{z}_{m,2}=\prn{\frac1m\sum_{i=1}^m z_i^2}^{1/2}.
\]
Then
\[
 \E[\xi_{t+1}\mid\mathcal G_t]=\frac1m\sum_{i=1}^m\brk{\psi_i(z_t)-\psi_i(z'_t)}.
\]
Since $F_{v,a}$ is $C_0$-Lipschitz, we have
\begin{align*}
 \norm{\psi(z)-\psi(z')}_{m,2}&\le C_0\brk{\frac1m\sum_{i=1}^m\prn{\abs{z_i-z'_i}+\frac{\gamma}{m}\sum_{h=1}^m\abs{z_h-z'_h}}^2}^{1/2}\\
 &\le C_0\prn{\norm{z-z'}_{m,2}+\frac{\gamma}{m}\sum_{h=1}^m\abs{z_h-z'_h}}\\
 &\le C_0(1+\gamma)\norm{z-z'}_{m,2}.
\end{align*}
For a random vector $U$, write $\|U\|_{2\mid j}=(\E[\|U\|_{m,2}^2\mid\gF_j])^{1/2}$. By \eqref{sc:scalar-update}, for $j\le t<l$ and $i\in[m]$, 
\begin{align*}
 \E[z_{t+1}-z'_{t+1}\mid\mathcal G_t]&=z_t-z'_t+\alpha_t\brk{\psi(z_t)-\psi(z'_t)},\\
 \Var(z_{t+1,i}-z'_{t+1,i}\mid\mathcal G_t)&=\alpha_t^2\Var\prn{X^{(t+1)}(v,i)-{X'}^{(t+1)}(v,i)\mid\mathcal G_t}\le\alpha_t^2.
\end{align*}
Thus, by the Lipschitz continuity of $\psi$,
\begin{align*}
 &\E\brk{\norm{z_{t+1}-z'_{t+1}}_{m,2}^2\mid\mathcal G_t}\\
 =&\norm{\E[z_{t+1}-z'_{t+1}\mid\mathcal G_t]}_{m,2}^2+\frac1m\sum_{i=1}^m\Var(z_{t+1,i}-z'_{t+1,i}\mid\mathcal G_t)\\
 \le&(1+C\alpha_t)^2\norm{z_t-z'_t}_{m,2}^2+\alpha_t^2.
\end{align*}
Taking conditional expectations given $\gF_j$ and iterating the preceding inequality, since $z_j=z'_j$, for $j\le k<l$,
\begin{align*}
 \norm{z_k-z'_k}_{2\mid j}^2&\le\sum_{t=j}^{k-1}\alpha_t^2\prod_{u=t+1}^{k-1}(1+C\alpha_u)^2\\
 &\le\exp\prn{2C\sum_{u=j}^{l-2}\alpha_u}\sum_{t=j}^{l-1}\alpha_t^2=e^{2CH}\sigma^2.
\end{align*}
Since $(\alpha_t)_{t\ge0}$ is nonincreasing,
\begin{align*}
 &\norm{\sum_{t=j}^{l-1}\frac{\alpha_t}m
   \sum_i\prn{\psi_i(z_t)-\psi_i(z'_t)}}_{2\mid j}\\
 \le& C\sum_{t=j+1}^{l-1}\alpha_t\norm{z_t-z'_t}_{2\mid j}\\
 \le& Ce^{CH}\sigma\sum_{t=j+1}^{l-1}\alpha_t\\
 \le& Ce^{CH}\sigma\sum_{t=j}^{l-2}\alpha_t
 =CH e^{CH}\sigma.
\end{align*}
Combining the two estimates gives
\[
 \|\mathcal R\|_{2\mid j}\le C\sigma\prn{\sqrt{e_0+H+m^{-1}}+H e^{CH}}.
\]

We next show that there exists a constant $c>0$ such that
\begin{equation}\label{sc:small-ball}
 \PB\brc{\abs{\sum_{t=j}^{l-1}\alpha_tY_{t+1}}\le2c\sigma}\le0.1.
\end{equation}
For $0\le x<y\le1$, by \citet[Proposition~2.2]{statistical},
\begin{align*}
 g_\infty(x)-g_\infty(y)&=\PB\brc{x<Z^\pi-\gamma\widetilde Z^\pi\le y}\\
 &\ge\PB\brc{\frac{x+y}{2}<Z^\pi<y}\PB\brc{0<\widetilde Z^\pi<\frac{y-x}{2\gamma}}>0.
\end{align*}
Thus $g_\infty$ is strictly decreasing on $[0,1]$. Since $r_t(v)$ and $r'_t(v)$ are independent and have a common density, for every $x\in\RB$,
\[
 \PB\brc{Y_{t+1}=x}=\E\brk{\PB\prn{g_\infty(r_t(v))=x+g_\infty(r'_t(v))\mid r'_t(v)}}=0.
\]
Hence $(Y_{t+1})_{t=j}^{l-1}$ are i.i.d. with a continuous CDF, independent of $\gF_j$, and satisfy
\[
 \E Y_{t+1}=0,\qquad
 \Var(Y_{t+1})=2\Var(g_\infty(R))>0,\qquad
 |Y_{t+1}|\le1.
\]

Fix $\lambda>0$ and let $G\sim\mathcal N(0,\Var(Y_{j+1}))$. If $\alpha_j\le\lambda\sigma$, by the Berry--Esseen inequality and the monotonicity of the step sizes,
\begin{align*}
 \PB\brc{\abs{\sum_{t=j}^{l-1}\alpha_tY_{t+1}}\le2c\sigma}
 &\le\PB\brc{|G|\le2c}
 +\frac{C}{\sigma^3}\sum_{t=j}^{l-1}\alpha_t^3\\
 &\le Cc+\frac{C\alpha_j}{\sigma^3}
 \sum_{t=j}^{l-1}\alpha_t^2\\
 &\le C(c+\lambda).
\end{align*}
If $\alpha_j>\lambda\sigma$, conditioning on
$\sum_{t=j+1}^{l-1}\alpha_tY_{t+1}$ gives
\begin{align*}
 \PB\brc{\abs{\sum_{t=j}^{l-1}\alpha_tY_{t+1}}\le2c\sigma}
 &\le\sup_{u\in\RB}
 \PB\brc{\abs{\alpha_jY_{j+1}+u}\le2c\sigma}\\
 &\le\sup_{y\in\RB}
 \PB\brc{Y_{j+1}\in\brk{y,y+\frac{4c}{\lambda}}}.
\end{align*}
By the uniform continuity of the CDF of $Y_{j+1}$, the last
supremum tends to zero as $c\downarrow0$ for every fixed
$\lambda>0$. Taking $\lambda$ sufficiently small and then $c$
sufficiently small proves \eqref{sc:small-ball}.

Finally, on $\{W_1(\eta_{z_j},\eta_m(v))\le e_0\}$, by
\eqref{sc:small-ball} and the conditional Markov inequality,
\begin{align*}
 &\PB\left\{\abs{\frac1m\sum_{i=1}^m(z_{l,i}-z'_{l,i})}
 >c\sigma\,\middle|\,\gF_j\right\}\\
 \ge{}&1-\PB\brc{\abs{\sum_{t=j}^{l-1}\alpha_tY_{t+1}}
 \le2c\sigma}
 -\PB\prn{|\mathcal R|>c\sigma\mid\gF_j}\\
 \ge{}&0.9-\frac{\|\mathcal R\|_{2\mid j}^2}{c^2\sigma^2}\\
 \ge{}&0.9-\frac{C}{c^2}
 \prn{\sqrt{e_0+h_0+m^{-1}}+h_0e^{Ch_0}}^2\\
 \ge{}&0.8,
\end{align*}
where the last inequality holds for sufficiently small $e_0,h_0$
and sufficiently large $m$.
\end{proof}

\end{document}